\documentclass[10pt,twocolumn,letterpaper]{article}

\usepackage[pagenumbers]{mtpreprint}%

\newcommand{\ours}{\textit{motion tube}}
\newcommand{\Ours}{\textit{Motion tube}}

\DeclareRobustCommand{\projectpage}{\href{https://vcai.mpi-inf.mpg.de/projects/MotionTube/}{project page}}
\newcommand{\pmark}{(\checkmark)}

\usepackage{multirow}%
\usepackage{algorithm}%
\usepackage{algpseudocode}%
\usepackage[normalem]{ulem}

\definecolor{mtpreprintblue}{rgb}{0.21,0.49,0.74}
\usepackage[pagebackref,breaklinks,colorlinks,allcolors=mtpreprintblue]{hyperref}

\title{Motion Tubes: Spatiotemporal Control for Steering Speech-driven Human Video}

\author{
Yifang Pan$^{1,2}$ \quad
Rishabh Dabral$^{2}$ \quad
Karan Singh$^{1}$ \quad
Christian Theobalt$^{2}$  \\
$^{1}$University of Toronto \quad $^{2}$Max Planck Institute for Informatics \\
{\tt\small evan.pan@mail.utoronto.ca} \quad
{\tt\small karan@dgp.toronto.edu} \quad
{\tt\small \{rdabral, theobalt\}@mpi-inf.mpg.de}
}

\begin{document}
\twocolumn[{%
\renewcommand\twocolumn[1][]{#1}%
\maketitle
\begin{center}
    \centering
    \captionsetup{type=figure}
    \includegraphics[width=\textwidth]{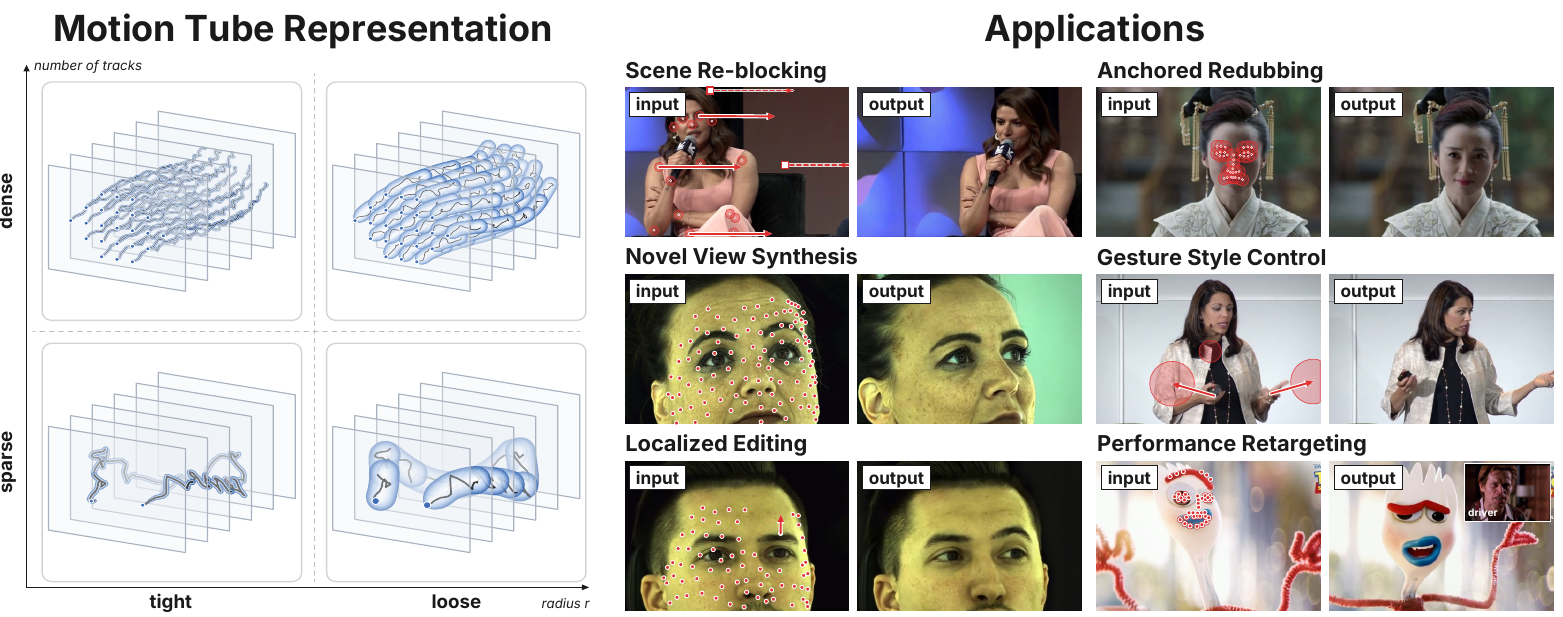}
    \captionof{figure}{A \ours{} is an input representation that defines a pixel trajectory and a radius (extent by which the pixel can deviate in generated video). \textit{Left:} tubes vary along two axes: spatial density (sparse to dense), and radius (tight to loose). \textit{Right:} a single motion-tube-conditioned model addresses a range of video applications: reference image and input \ours{}s are shown, alongside a generated frame (see \projectpage{} for videos).}
    \label{fig:teaser}
\end{center}%
}]

\begin{abstract}
\Ours{}s are a novel input representation for controlling speech-driven video generated from a reference image.
A \ours{} defined by a 2D trajectory and radius, constrains the motion of a reference image pixel in  generated video to remain within the tube.
Increasing tube radius allows generated video to deviate from the tube trajectory, to produce richer, speech correlated motion detail.
To train such a model, we synthesize \ours{} inputs by fitting smooth curves with bounded error to detailed motion trajectories in a video corpus.
We adapt a pretrained audio-video foundation model to a joint image+audio+tube driven motion generator, using lightweight training and in-context conditioning.
To evaluate, we curate the Speak and Steer Bench dataset to measure control adherence and motion quality across real and synthetic (counterfactual) trajectories.
Quantitative evaluation and a user study show \ours{}s to achieve both natural motion and trajectory adherence.
\Ours{}s enable diverse applications, from reblocking, retargeting, to redubbing.
Project page: \url{https://vcai.mpi-inf.mpg.de/projects/MotionTube/}
\end{abstract}

\section{Introduction}
\label{sec:intro}

Video diffusion models are rapidly gaining traction across a range of applications, from low-level rendering of coarse 2D/3D spatiotemporal input to high-level storytelling. Spatiotemporal control of video models is thus an increasingly important line of research.
The control input is often coarse, including blocked-out 3D scenes \cite{bhat2026loosecontrolvideo, kim2025videofrom3d, gomeznogales2026coarse, cai2024generative}, rough layouts drawn as boxes \cite{wang2024boximator, bhat2024loosecontrol}, user keyframe sketches \cite{guo2024sparsectrl}, and crude motion such as drags or cut-and-drag animation \cite{geng2025motionprompting, singer2026timetomove}.
Coarse input lets animators and directors convey their intent in generated video.
It also lets video models realistically render scenes driven procedurally by game \cite{zhang2026matrixgame} and crowd engines \cite{gomeznogales2026coarse}, and by simulators for self-driving cars and other real-world settings \cite{nvidia2025cosmostransfer, chen2026driving}.
In both cases, the input provides motion intent at a high level, and the video model prior attempts to both match the input and fill in unspecified aspects with realistic motion detail.

Point tracks, which define desired pixel trajectories over time, are a flexible input representation for motion in video \cite{wang2025ati, geng2025motionprompting, namekata2026gwtt, zhang2025tora, chu2025wanmove, zhang2025flextraj}.
Depending on the pixels it controls, point tracks can specify the detailed expression/motion of the face, head, hands, and body.
Sparse point tracks can work like 2D/3D end-effectors, reflecting a well-established user interface for direct animator control.
By lifting pixels to 3D, point tracks can also author 3D control, such as object rotation (\cref{fig:benchmark_figure}), object deformation, and camera control (as in novel view synthesis in \cref{fig:teaser}).

Existing approaches, however, treat point track trajectories as precise spatiotemporal constraints to a video model. Coarse point track input thus typically results in contrived motion that is devoid of the fine motion detail of a human performance. Even detailed point track input, for example when re-targeting motion from one performance to another, can result in spatiotemporally mismatched motion.
Such spatiotemporal mismatches between precise point track input and the output video are exceedingly problematic in speech-driven human video \cite{lin2025omnihuman, kong2025multitalk, gao2025wans2v, tu2025stableavatar}.
Speech-linked human motion is fast, detailed and strongly correlated to prosody. Facial expressions, head movements, and hand gestures are tied to the cadence and emphasis of syllables at the time scale of a few hundred milliseconds \cite{loehr2007aspects, hadar1983kinematics, pouw2020quantification}. Coarse or re-targeted point track trajectories lack the motion detail and temporal alignment to match a given speech signal. \emph{Mismatched} point track input thus, if followed precisely, result in irreconcilable conflicts with motion that is plausible for given speech audio.

We address this problem using \ours{}s, a novel spatiotemporal control input that allows motion to deviate from a precise point track.
A \ours{} couples a point track trajectory with a radius bounding how far the generated motion may deviate from the trajectory, forming a space-time tube around it.
Standard point tracks are radius-zero tubes.
While a small tube radius enforces precise adherence, a larger radius leaves a video model prior room to add plausible motion detail to reconcile given speech audio spatially with coarse or temporally misaligned control input.

Training a tube-conditioned model requires input trajectories that deviate from the real motion by a known, bounded amount, which real videos do not provide.
We generate such inputs by fitting B\'ezier curves to tracked points within an error bound, then setting the radius to the residual.
Each tube thus splits motion into a coarse trajectory, given to the model, and a bounded residual error, which the model must recover.
The residual carries the fine motion detail that a trajectory approximated by a few cubic curve segments cannot capture. In video with human speech, this includes most speech correlated and paralingual motion \cite{liu2022angie}.
We adapt a pretrained audio-video foundation model to \ours{} conditioning with an efficient training scheme, using only 6000 training steps.
The same scheme also adapts a video model without audio input.

To evaluate control under mismatch, we construct \textbf{Speak and Steer Bench} (SSB), a new dataset, which pairs speaking videos with a diverse set of synthetic \emph{counterfactual} trajectories that deliberately depart from the speaker's motion, along with real trajectories as a sanity check for faithful reconstruction.
Existing point-track models are trained to adhere closely, so on counterfactual trajectories they lose realism, reproducing only what the tracks encode.
The only audio-conditioned baseline, AVControl~\cite{benyosef2026avcontrol}, instead loses adherence once speech is added, reflecting the tension between mismatched trajectories and audio.
Our model achieves the best adherence among all methods at minimal tube radii, and at larger radii adds plausible secondary motion, rated as more natural by participants in a perceptual study.
While the focus of \ours{}s and its evaluation is speech-centric, \ours{}s conceptually add flexibility to point track based video control independent of speech, especially for physically complex motions (see \cref{fig:beyond_speech}).

The flexible mix of precise adherence and added motion detail together supports a diverse range of applications from reblocking, retargeting, to redubbing. (\cref{fig:teaser}). Our contributions are threefold:
\begin{itemize}
    \item \Ours{}s, a spatiotemporal control that combines point tracks with a per-trajectory radius. The radius facilitates the reconciliation of coarse or mismatched motion trajectories with speech and video motion priors.
    \item A training strategy that synthesizes \ours{}s from tracked video by bounded-error curve fitting. We evaluate our trained model via ablations, comparison to prior art, and a variety of compelling applications.
    \item Speak and Steer Bench dataset, which evaluates trajectory adherence and realism under both matching and mismatched trajectories.
\end{itemize}

\section{Related Work}

\paragraph{Speech-Conditioned Video Generation}
Large-scale pretraining of diffusion transformers \cite{peebles2023dit} on paired text-video data has given video foundation models \cite{yang2024cogvideox, kong2024hunyuanvideo, hacohen2024ltxvideo, wang2025wan, seedvision2025seedance, hacohen2026ltx2} a strong prior on human motion.
Speech-driven animation methods, which earlier relied on image diffusion priors \cite{tian2024emo, xu2024hallo, chen2025echomimic, meng2025echomimicv2}, now largely fine-tune video models with audio conditioning \cite{gao2025wans2v, kong2025multitalk, yang2025infinitetalk, gan2025omniavatar, chen2025hunyuanvideoavatar, lin2025omnihuman, tu2025stableavatar}.
Joint audio-video models such as LTX-2 \cite{hacohen2026ltx2} and Ovi \cite{low2025ovi} go one step further, learning the audio-visual correspondence during pretraining itself, making speech-conditioned generation native.
We focus on steering such foundation models with \ours{}s.

\paragraph{Trajectory-Conditioned Video Generation}
Point tracks are a general form of spatiotemporal control that define the trajectories of selected pixels over time.
Prior work uses them to control object motion \cite{yin2023dragnuwa, wang2024motionctrl, zhang2025tora}, camera motion and video-to-video generation \cite{namekata2026gwtt, wang2025ati, geng2025motionprompting, chu2025wanmove, zhang2025flextraj}.
Recent point-track models have largely converged on one recipe, fine-tuning a pretrained video model with conditional flow matching \cite{lipman2023flow}.
What a model learns is then set largely by its training trajectories, which are extracted from real videos using optical flow \cite{yin2023dragnuwa, zhang2025tora} or point trackers \cite{wang2025ati, geng2025motionprompting, chu2025wanmove, namekata2026gwtt, benyosef2026avcontrol}, or taken from a mix of tracked real and synthetic videos \cite{namekata2026gwtt, zhang2025flextraj}.
In all cases the trajectories match the target motion, so these models learn to treat them as exact constraints.
As a result, realistic output requires trajectories from a matching source.
We instead train on \ours{}s which deliberately deviate from true motion by a bounded amount, given to the model as a radius.
Our model thus learns to follow a trajectory only as tightly as its radius demands, drawing on its prior to fill in plausible motion that is absent from the input. Box- and entity-based methods \cite{jain2024peekaboo, ma2024trailblazer, wu2024draganything, li2025magicmotion} move whole regions, which similarly allows deviation from a trajectory.
For human motion, however, region-level control is too coarse, limited to well-segmented regions such as body parts \cite{zhang2025vhoi} or the whole body \cite{meric2026comogen, wang2024boximator}.

\section{Method}
\label{sec:method}
Our goal is to enable artistic control for video generation by letting a user specify motion trajectories for pixels in the first frame and making a video generative model follow them through the rest of the video.
The key to enabling such control is to identify the correct representation that transfers the intended user control to the prior of the video generation model.
To this end, we first define \ours (\cref{sec:disk_formulation}) as a control representation. We then propose an IAT2V (Image+Audio+Tube to Video) human video generator $V = G(C_{I}, C_{A}, C_{Tr})$, in which the initial frame $C_{I}$ specifies the person's appearance, and the motion is jointly conditioned on audio $C_{A}$ and an arbitrary number of tubes $C_{Tr}$. We then describe how we generate \ours{} annotations (\cref{sec:disk_generation}), architecture and training (\cref{sec:in_context}), and implementation (\cref{sec:implementations}).

\subsection{Motion Tube Formulation}
\label{sec:disk_formulation}
Motion Tubes are based on the rather familiar concept of point-tracks,
$p_{i} = \{(x_{i}^{f}, y_{i}^{f})\}_{f=0}^{F-1}$, which define how a pixel $(x_{i}^{0}, y_{i}^{0})$ from the initial frame $C_{I} \in \mathbb{R}^{H \times W \times 3}$ moves through the $F$ frames $f = 0, \dots, F-1$ of the video $V$.
Despite being frequently used for controlling video generation~\cite{namekata2026gwtt, geng2025motionprompting}, we observe that they are prohibitively rigid in allowing the video model's own prior to take over in case of a poorly authored control (see Speak and Steer Bench examples on the \projectpage{}).
Therefore, we generalize the concept of a point-track and propose \ours{} that extends a point track with the inclusion of a per-trajectory radius $r_{i}^{f}$:
\begin{equation}
    d_{i} = \{(x_{i}^{f}, y_{i}^{f}, r_{i}^{f})\}_{f=0}^{F-1}
\end{equation}
A \ours{} $d_{i}$ anchors the pixel $(x_{i}^{0}, y_{i}^{0})$ of $C_{I}$, but only requires its generated position $(\hat{x}_{i}^{f}, \hat{y}_{i}^{f})$ to satisfy:
\begin{equation}
    \label{eq:dt-constrain}
    \lVert (\hat{x}_{i}^{f}, \hat{y}_{i}^{f}) - (x_{i}^{f}, y_{i}^{f}) \rVert_{2} \le r_{i}^{f}, \quad f = 0, \dots, F-1.
\end{equation}
Thus a point track is a special case of a \ours{} with $r_{i} = 0$.
Within each tube, the model is free to add dynamics driven by speech. Larger $r_{i}$ invites more dynamics; we show qualitative examples of such dynamics in \cref{fig:disk_track_generation}b.
We keep the radius of each tube constant across frames, except at the two ends of the window, where it is fixed to zero:
\begin{equation}
    r_{i}^{f} =
    \begin{cases}
        0, & f \in \{0, F-1\}, \\
        r_{i}, & 0 < f < F-1.
    \end{cases}
\end{equation}
The first frame is exact since the model must know exactly which pixel of $C_{I}$ a \ours{} drives.
The last frame is exact so that consecutive chunks can be chained: the last frame of one chunk becomes the first frame of the next, which must again be exact.

\subsection{Generating Motion Tube Annotations}
\label{sec:disk_generation}
\begin{figure}[t]
\includegraphics[width=\linewidth]{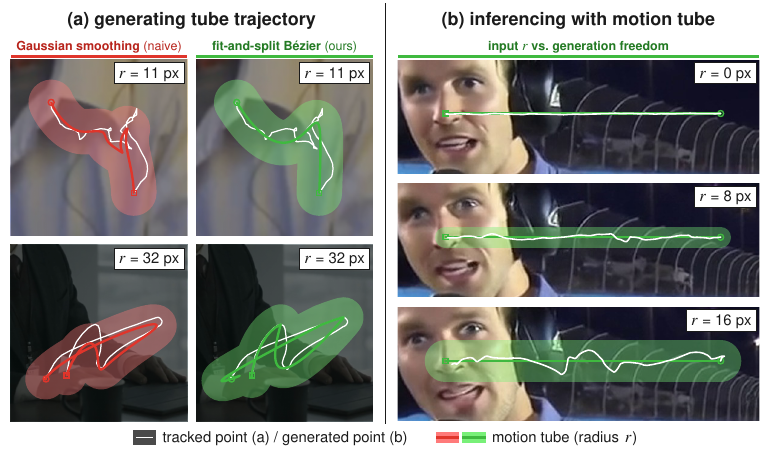}
    \caption{(a) Coarse trajectories obtained with naive Gaussian smoothing (left) vs.\ the proposed B\'ezier fitting (right).
    (b) Qualitative example of generated motion from a straight trajectory.}
    \label{fig:disk_track_generation}
\end{figure}
Training an IAT2V generator that respects \cref{eq:dt-constrain} requires paired \ours{} annotations whose trajectories intentionally deviate from the true motion by a bounded amount.
We derive such tubes from raw point tracks $p_{i}$ of the target video, extracted with CoTracker3 \cite{karaev2025cotracker3}.
At a high level, we obtain each \ours{} $d_{i}$ by smoothing a point track $p_{i}$ under an error budget $\epsilon$ into a coarse trajectory $\bar{p}_{i}$ that serves as tube centres $(x_{i}^{f}, y_{i}^{f})$, and setting $r_{i} = \max_{f} \lVert p_{i}^{f} - \bar{p}_{i}^{f} \rVert_{2}$ over visible frames, so that the real motion satisfies \cref{eq:dt-constrain}.
We require the coarse trajectory $\bar{p}_{i}$ to satisfy two properties:

\textit{(i) Coarse trend only:} We require $\bar{p}_{i}$ to follow the trend of $p_{i}$ without reproducing it.
This is necessary because if $\bar{p}_{i}$ matched the raw track, every tube would collapse to a point track, and the model would not learn to add dynamics of its own.
We therefore restrict $\bar{p}_{i}$ to the set $\mathcal{B}$ of piecewise cubic B\'ezier curves in time whose segment endpoints lie on raw samples, including $\bar{p}_{i}^{0} = p_{i}^{0}$ and $\bar{p}_{i}^{F-1} = p_{i}^{F-1}$, and prefer as few segments $S_{i}$ as possible.

\textit{(ii) Bounded:} We require the real point to stay within the error budget of the coarse trajectory,
\begin{equation}
    \label{eq:dt-budget}
    \lVert p_{i}^{f} - \bar{p}_{i}^{f} \rVert_{2} \le \epsilon, \quad f \in \mathcal{V}_{i},
\end{equation}
where $\mathcal{V}_{i}$ is the set of frames in which track $i$ is visible, so that the radius $r_{i}$ never exceeds $\epsilon$.
Requirements (i) and (ii) together define
\begin{equation}
    \label{eq:dt-fit}
    \min_{\bar{p}_{i} \in \mathcal{B}} S_{i} \quad \text{s.t.} \quad \max_{f \in \mathcal{V}_{i}} \lVert p_{i}^{f} - \bar{p}_{i}^{f} \rVert_{2} \le \epsilon.
\end{equation}

We acknowledge that na\"ive Gaussian smoothing with pinned endpoints can also satisfy \cref{eq:dt-budget}, but as the kernel widens it converges to the chord between the endpoints, biasing the curve away from the original trajectory. We show such bias in \cref{fig:disk_track_generation}a.
Our ablation (\cref{sec:ablation}) further shows that training with Gaussian-smoothed trajectories harms control adherence at large tube radii.

Our method instead approximately solves \cref{eq:dt-fit} with a recursive fit-and-split scheme \cite{schneider1990fitting}, which adds segments greedily (\cref{alg:fit-and-split}).
Starting from the whole trajectory, we fit each segment $[a, b]$ with a cubic B\'ezier curve parameterized by the normalized frame index $t_{f} = (f - a) / (b - a)$:
\begin{equation}
    \label{eq:dt-bezier}
    \bar{p}_{i}^{f} = \sum_{k=0}^{3} \binom{3}{k} (1 - t_{f})^{3-k} \, t_{f}^{k} \, c_{k}, \quad f = a, \dots, b.
\end{equation}
Its outer control points $(c_{0}, c_{3})$ are pinned to raw samples and its inner ones $(c_{1}, c_{2})$ are fit by least squares (lines 4--5), and a segment is split at its worst visible frame until the budget holds (lines 6--8).
\begin{algorithm}[t]
    \caption{Fit-and-split B\'ezier fitting of one raw track.}
    \label{alg:fit-and-split}
    \begin{algorithmic}[1]
        \Require raw track $p_{i}$, error budget $\epsilon$
        \Ensure coarse trajectory $\bar{p}_{i} \in \mathcal{B}$ satisfying \cref{eq:dt-budget}, tube radius $r_{i} \le \epsilon$
        \State $Q \gets \{[0, F-1]\}$, \ $r_{i} \gets 0$ \Comment{segments to fit}
        \While{$Q \neq \emptyset$}
            \State remove a segment $[a, b]$ from $Q$
            \State $c_{0} \gets p_{i}^{a}$, \ $c_{3} \gets p_{i}^{b}$
            \State $c_{1}, c_{2} \gets \operatorname*{arg\,min} \sum_{f=a}^{b} \lVert p_{i}^{f} - \bar{p}_{i}^{f} \rVert_{2}^{2}$ \Comment{\cref{eq:dt-bezier}}
            \State $f^{\star} \gets \operatorname*{arg\,max}_{f \in \mathcal{V}_{i} \cap [a, b]} \lVert p_{i}^{f} - \bar{p}_{i}^{f} \rVert_{2}$
            \If{$\lVert p_{i}^{f^{\star}} - \bar{p}_{i}^{f^{\star}} \rVert_{2} > \epsilon$}
                \State add $[a, f^{\star}]$ and $[f^{\star}, b]$ to $Q$ \Comment{split}
            \Else
                \State keep $\bar{p}_{i}^{a}, \dots, \bar{p}_{i}^{b}$ \Comment{accept}
                \State $r_{i} \gets \max(r_{i}, \lVert p_{i}^{f^{\star}} - \bar{p}_{i}^{f^{\star}} \rVert_{2})$ \Comment{tube radius}
            \EndIf
        \EndWhile
        \State \Return $\bar{p}_{i}, r_{i}$
    \end{algorithmic}
\end{algorithm}
The resulting curve satisfies the constraints of \cref{eq:dt-fit} by construction and keeps the trajectory coarse.
The size of the residual (tube radius) depends jointly on the error budget and each tracked point's original trajectory, therefore yielding a diverse distribution of radii even with a fixed error budget (see \cref{appsec:residual_distribution} for distribution).

\subsection{Architecture Choices}
\label{sec:in_context}
\begin{figure*}[t]
    \centering
    \includegraphics[width=\textwidth]{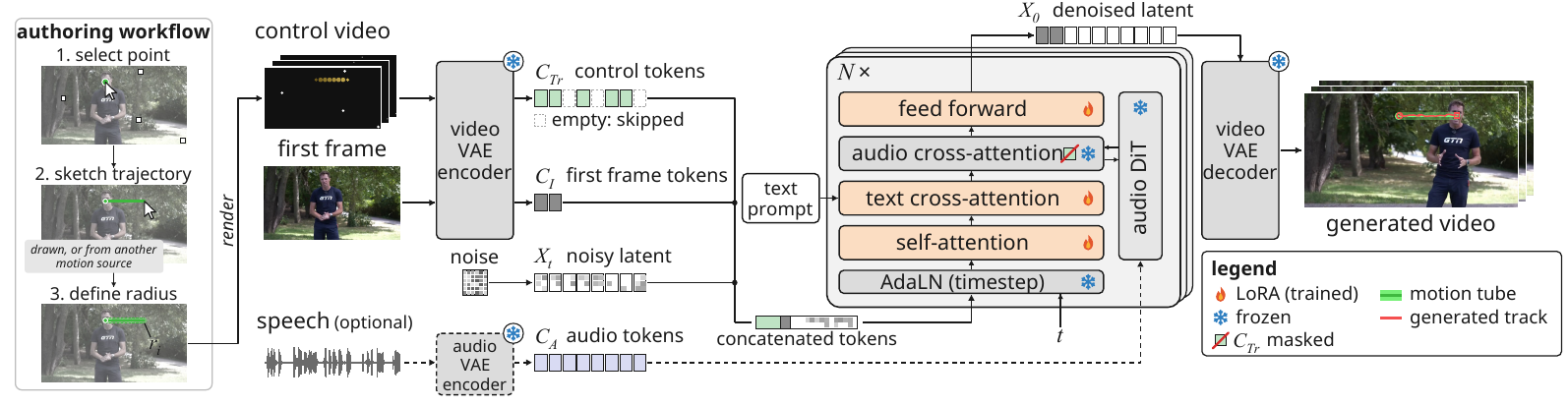}
    \caption{\textbf{Left:} authoring a \ours{} for a single point. \textbf{Right:} authored \ours{}s are rendered as disks of radius $r_{i}$ into a control video, encoded by the frozen VAE, and concatenated along the sequence dimension with the first-frame and noisy latent tokens as inputs. A LoRA-tuned audio-video DiT iteratively denoises the target and is trained with a flow-matching objective.}
    \label{fig:architecture_figure}
\end{figure*}

\begin{figure}[]
    \centering
    \includegraphics[width=\linewidth]{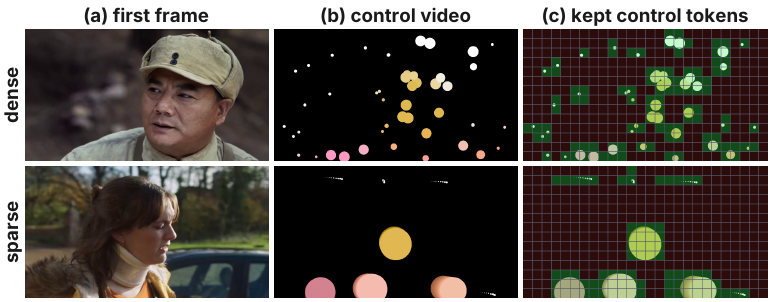}
    \caption{\textbf{Control tokens.} (a) Initial frame $C_{I}$, (b) rendered \ours{}s, (c) token skipping, kept tokens in green.}
    \label{fig:control_tokens}
\end{figure}

\paragraph{Control Tokens}
We follow the in-context conditioning of IC-LoRA \cite{huang2024iclora}, also adopted by AVControl \cite{benyosef2026avcontrol}: \ours{}s enter the model as a rendered video (the same size as the target video), appearing as colour disks on a black background (see \cref{fig:control_tokens}b), with colouring based on blending the 3 closest body parts (see \cref{appsec:appendix_colour}).
We encode and patchify the \ours{} video into control tokens $C_{Tr}$, which enter the model alongside the noisy latent tokens $X_{t}$, concatenated along the sequence dimension (\cref{fig:architecture_figure}).
$C_{Tr}$ and $X_{t}$ share 3D RoPE positions, establishing correspondence between tubes and target tokens.
During diffusion steps, $C_{Tr}$ are kept clean, assigned timestep zero, and excluded from the loss.
To prevent $C_{Tr}$ from being corrupted by the audio condition $C_{A}$, we use attention masks to block attention between $C_{Tr}$ and the audio stream in both directions (\cref{fig:architecture_figure}).

\paragraph{Token Skipping}
Since most control tokens contain no tube, we only feed non-empty control tokens to the video DiT (as shown in \cref{fig:control_tokens}c).
This is valid as the matching RoPE positions still convey the kept tokens' spatiotemporal coordinates.
Skipping empty tokens increases inference speed by up to $1.73\times$ (\cref{appsec:Inference speed}) without degrading control adherence or generation quality (see ablation \cref{sec:ablation}).

\paragraph{Training}
\label{sec:training}
We train with the standard flow-matching objective \cite{lipman2023flow, liu2023rectified}.
Given clean video latents $X_{0}$ and Gaussian noise $\varepsilon$, we form $X_{t} = (1 - t)\,X_{0} + t\,\varepsilon$ and train the model $v_{\theta}$ to predict the velocity $\varepsilon - X_{0}$ from $X_{t}$, $t$, and the conditions $C = \{C_{I}, C_{A}, C_{Tr}\}$:
\begin{equation}
\mathcal{L} = \mathbb{E}_{X_{0}, \varepsilon, t}\big[\lVert v_{\theta}(X_{t}, t, C) - (\varepsilon - X_{0}) \rVert_{2}^{2}\big].
\label{eq:flow_matching}
\end{equation}
The reference image $C_{I}$ enters as the clean first latent frame, which, like the control tokens, is excluded from the loss.
During training, we sample dense trajectories (32--200), sparse trajectories (1--4 on person and 0--4 in background), and no trajectories at 20\%, 70\%, and 10\% of samples respectively, the latter enabling classifier-free guidance on the trajectory condition.
For dense and sparse samples, 30\% use raw trajectories ($r_{i} = 0$), so that a zero radius retains its meaning of exact adherence, and the remaining 70\% use \ours{}s with $\epsilon = 64$\,px for sparse and $\epsilon = 16$\,px for dense trajectories. The model thus sees a wide spectrum of spatial density and input mismatch.

\subsection{Implementation}
\label{sec:implementations}
We fine-tune two pretrained video foundation models with rank-32 LoRA \cite{hu2022lora}: the joint audio-video model LTX-2.3 \cite{hacohen2026ltx2}, and Wan 5B \cite{wang2025wan}, which has no audio input, to show that our method does not depend on a specific foundation model.
We train both models on $832 \times 448$ windows at 24\,fps, with 113 frames (4.7\,s) for LTX-2.3 and 121 frames (5\,s) for Wan 5B, matching their native windows.
We train on 48000 samples drawn from two sources: OpenHumanVid \cite{li2025openhumanvid} for speech and Kinetics-700 \cite{carreira2019kinetics700} for dynamic videos, as speech videos lack large motion.
We optimize both models with AdamW at a learning rate of $2 \times 10^{-4}$ with a batch size of 8 on 4 $\times$ H100 GPUs for only 6000 steps, which takes roughly 20 hours for LTX-2.3 and 36 hours for Wan 5B.
We believe this small data and compute budget is possible in part because the \ours{} is presented as a rendered video rather than through a new control pathway. The model is thus trained to reuse its existing understanding of spatiotemporal correspondence.
Details on data filtering, training, and inference are in \cref{appsec:implementation_details}.

\section{Speak and Steer Bench}
\label{sec:bench}
\begin{figure*}[t]
  \centering
  \includegraphics[width=\textwidth]{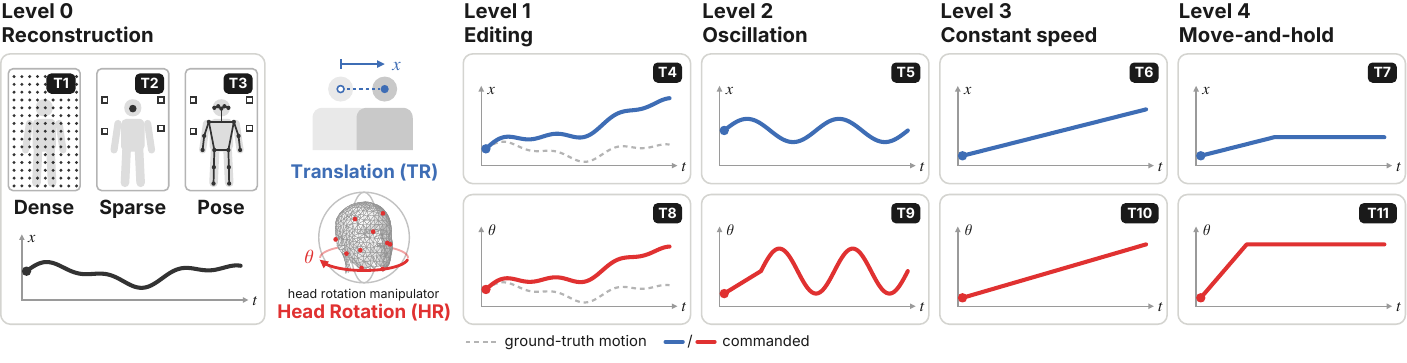}
  \caption{\textbf{SSB tasks.}
  The 11 trajectory-input tasks (T1--T11), grouped into five levels: Reconstruction (Level~0), Editing, Oscillation, Constant speed, and Move-and-hold (Levels~1--4).
  Level~0 reconstructs the ground-truth motion from Dense, Sparse, or Pose input; Levels~1--4 command a horizontal translation (top) or a head rotation using 10 well-separated visible vertices on a fitted head mesh (bottom).
  Plots show the commanded position or yaw over time.}
  \label{fig:benchmark_figure}
\end{figure*}

Prior track-conditioned models are mainly evaluated on reconstruction, where the input trajectories are tracked from the target video itself \cite{namekata2026gwtt, chu2025wanmove, zhang2025tora, zhang2025flextraj}. We introduce the Speak and Steer Bench dataset (SSB) to test whether a model can instead follow \emph{counterfactual} trajectories, which describe motion the speaker never performed.

SSB consists of 100 single-speaker clips, evenly split between half- and full-body shots. Clips are drawn from unseen samples of the OpenHumanVid \cite{li2025openhumanvid} and OmniHuman \cite{zhu2026omnihuman} datasets, and manually screened for lip-sync quality and speaker visibility (\cref{appsec:bench_details}).
Each clip provides the audio $C_{A}$ and first frame $C_{I}$, while we define the trajectories $C_{Tr}$.

$C_{Tr}$ are defined as 11 tasks grouped into five levels (\cref{fig:benchmark_figure}).
Level~0 (Reconstruction) replays the clip's own motion as dense trajectories (T1), sparse trajectories (T2), or pose keypoints (T3).
Levels~1--4 are counterfactual, each with its own temporal profile: Editing (Level~1) adds a gradually increasing offset to the recorded motion, while Oscillation, Constant speed, and Move-and-hold (Levels~2--4) replace it with authored profiles.
Each profile is applied either as a translation (TR) of a single head or torso keypoint (T4--T7), or as a head rotation (HR; T8--T11).
For head rotation, we define a \emph{head rotation manipulator} by fitting a 3D mesh to the first frame and rotating it, taking the trajectories of 10 of its vertices as control (see \cref{fig:benchmark_figure}).
Baselines receive inputs as point tracks, and our model as \ours{}s with radius $r$, where $r = 0$ matches the baseline input.

\subsection{Metrics}
\label{sec:bench_metrics}
Counterfactual tasks have no ground truth, so we evaluate them along three axes: control adherence, visual quality, and lip sync.
For adherence, we track the generated video with CoTracker3 \cite{karaev2025cotracker3} around each control point, and compare the commanded trajectory with the best matching track (\cref{appsec:bench_details}).
We report the endpoint error (EPE, in pixels) between the two, and ACC@0.01 and ACC@0.05 \cite{wang2025ati}, the fractions of generated points within 1\% and 5\% of the image diagonal.
For \ours{}s, these metrics are measured against the tube centre.
We measure visual quality with FID \cite{heusel2017fid} and FVD \cite{unterthiner2018fvd} against real clips, and lip sync with SyncNet confidence (Sync-C) and distance (Sync-D) \cite{chung2016syncnet}.

We note that FID and FVD measure distance to real clips. On the translation tasks, which alter the framing, they therefore reward generations that ignore the control at equal visual quality (verified in \cref{appsec:metrics_caveats}). They nonetheless remain informative for comparing models with similar adherence and for catching severe quality loss.

\section{Evaluation}
\subsection{Baselines}
\label{sec:baselines}
We evaluate both variants of our model (LTX-2.3 and Wan 5B) on SSB against the Image-and-Trajectory-to-Video (IT2V) models ATI \cite{wang2025ati}, GWTT \cite{namekata2026gwtt}, FlexTraj \cite{zhang2025flextraj}, and Wan-Move \cite{chu2025wanmove}, and against AVControl \cite{benyosef2026avcontrol}, the only Image-Audio-and-Trajectory-to-Video (IAT2V) model.
All models receive the same input trajectories on every task except dense reconstruction.
There, each model receives 200 trajectories, except ATI, which receives 40, as ATI's quality degrades significantly with more trajectories (also reported in \cite{namekata2026gwtt}).
We evaluate our model and AVControl both with and without audio, isolating the effect of speech conditioning. Additional baseline details are in \cref{appsec:baselines}.
We show comparisons with task-specific models like Wan-Animate \cite{cheng2025WanAnimateUnified}, MagicMotion \cite{li2025magicmotion}, and Wan-S2V (pose) \cite{gao2025wans2v} in \cref{appsec:full-quantitative-results}.

\subsection{Quantitative Results}
\label{sec:quantitative_counterfactual}
\begin{table}[t]
\centering
\caption{Reconstruction results (dense, sparse, and pose control). Ours is evaluated at tube radius $r=0$\,px (\textbf{Best}, \underline{second best}).}
\label{tab:recon_fair}
\resizebox{\linewidth}{!}{%
\setlength{\fboxsep}{0pt}%
\setlength{\tabcolsep}{3pt}\renewcommand{\arraystretch}{0.9}%
\providecommand{\graycell}[3]{\hspace{-\tabcolsep}\colorbox{gray!15}{\hspace{\tabcolsep}\makebox[\wd#1][#2]{\vrule height 0.9\ht\strutbox depth 0.9\dp\strutbox width 0pt #3}\hspace{\tabcolsep}}\hspace{-\tabcolsep}}%
\ifdefined\reconfairgwA\else\newsavebox{\reconfairgwA}\fi\sbox{\reconfairgwA}{\begin{tabular}{@{}l@{}}Method\\ATI\\FlexTraj\\Wan-Move\\GWTT\\AVControl\\Ours (LTX)\\Ours (Wan)\\AVControl\\Ours (LTX)\end{tabular}}%
\ifdefined\reconfairgwB\else\newsavebox{\reconfairgwB}\fi\sbox{\reconfairgwB}{\begin{tabular}{@{}l@{}}Foundation\\model\\Wan2.1 14B\\Wan2.2 5B\\Wan2.1 14B\\Wan2.2 14B\\LTX-2.3 22B\\LTX-2.3 22B\\Wan2.2 5B\\LTX-2.3 22B\\LTX-2.3 22B\end{tabular}}%
\ifdefined\reconfairgwC\else\newsavebox{\reconfairgwC}\fi\sbox{\reconfairgwC}{\begin{tabular}{@{}c@{}}EPE $\downarrow$\\8.6\\7.0\\9.9\\6.4\\8.6\\\underline{5.8}\\\textbf{5.7}\\8.7\\\textbf{5.7}\end{tabular}}%
\ifdefined\reconfairgwD\else\newsavebox{\reconfairgwD}\fi\sbox{\reconfairgwD}{\begin{tabular}{@{}c@{}}ACC $\uparrow$\\@0.01\\0.754\\0.796\\0.690\\\underline{0.838}\\0.736\\0.837\\\textbf{0.849}\\0.728\\0.836\end{tabular}}%
\ifdefined\reconfairgwE\else\newsavebox{\reconfairgwE}\fi\sbox{\reconfairgwE}{\begin{tabular}{@{}c@{}}ACC $\uparrow$\\@0.05\\0.971\\\textbf{0.975}\\0.971\\0.972\\0.970\\\underline{0.973}\\\underline{0.973}\\0.971\\\textbf{0.975}\end{tabular}}%
\ifdefined\reconfairgwF\else\newsavebox{\reconfairgwF}\fi\sbox{\reconfairgwF}{\begin{tabular}{@{}c@{}}FVD $\downarrow$\\187.1\\156.5\\148.2\\167.4\\160.7\\\underline{138.8}\\180.8\\140.4\\\textbf{126.1}\end{tabular}}%
\ifdefined\reconfairgwG\else\newsavebox{\reconfairgwG}\fi\sbox{\reconfairgwG}{\begin{tabular}{@{}c@{}}FID $\downarrow$\\32.7\\34.2\\30.5\\\textbf{27.1}\\34.6\\29.0\\32.6\\32.3\\\underline{27.5}\end{tabular}}%
\ifdefined\reconfairgwH\else\newsavebox{\reconfairgwH}\fi\sbox{\reconfairgwH}{\begin{tabular}{@{}c@{}}Sync-C $\uparrow$\\--\\--\\--\\--\\--\\--\\--\\\textbf{4.853}\\\underline{4.764}\end{tabular}}%
\ifdefined\reconfairgwI\else\newsavebox{\reconfairgwI}\fi\sbox{\reconfairgwI}{\begin{tabular}{@{}c@{}}Sync-D $\downarrow$\\--\\--\\--\\--\\--\\--\\--\\\textbf{9.075}\\\underline{9.124}\end{tabular}}%
\begin{tabular}{llccc|cc|cc}
\toprule
Method & \begin{tabular}[b]{@{}l@{}}Foundation\\model\end{tabular} & EPE $\downarrow$ & \begin{tabular}[b]{@{}c@{}}ACC $\uparrow$\\@0.01\end{tabular} & \begin{tabular}[b]{@{}c@{}}ACC $\uparrow$\\@0.05\end{tabular} & FVD $\downarrow$ & FID $\downarrow$ & Sync-C $\uparrow$ & Sync-D $\downarrow$ \\
\midrule
\multicolumn{9}{l}{\textit{IT2V (no audio input)}} \\
ATI & Wan2.1 14B & 8.6 & 0.754 & 0.971 & 187.1 & 32.7 & -- & -- \\
FlexTraj & Wan2.2 5B & 7.0 & 0.796 & \textbf{0.975} & 156.5 & 34.2 & -- & -- \\
Wan-Move & Wan2.1 14B & 9.9 & 0.690 & 0.971 & 148.2 & 30.5 & -- & -- \\
GWTT & Wan2.2 14B & 6.4 & \underline{0.838} & 0.972 & 167.4 & \textbf{27.1} & -- & -- \\
AVControl & LTX-2.3 22B & 8.6 & 0.736 & 0.970 & 160.7 & 34.6 & -- & -- \\
\graycell{\reconfairgwA}{l}{Ours (LTX)} & \graycell{\reconfairgwB}{l}{LTX-2.3 22B} & \graycell{\reconfairgwC}{c}{\underline{5.8}} & \graycell{\reconfairgwD}{c}{0.837} & \graycell{\reconfairgwE}{c}{\underline{0.973}} & \graycell{\reconfairgwF}{c}{\underline{138.8}} & \graycell{\reconfairgwG}{c}{29.0} & \graycell{\reconfairgwH}{c}{--} & \graycell{\reconfairgwI}{c}{--} \\
\graycell{\reconfairgwA}{l}{Ours (Wan)} & \graycell{\reconfairgwB}{l}{Wan2.2 5B} & \graycell{\reconfairgwC}{c}{\textbf{5.7}} & \graycell{\reconfairgwD}{c}{\textbf{0.849}} & \graycell{\reconfairgwE}{c}{\underline{0.973}} & \graycell{\reconfairgwF}{c}{180.8} & \graycell{\reconfairgwG}{c}{32.6} & \graycell{\reconfairgwH}{c}{--} & \graycell{\reconfairgwI}{c}{--} \\
\midrule
\multicolumn{9}{l}{\textit{IAT2V (audio-driven)}} \\
AVControl & LTX-2.3 22B & 8.7 & 0.728 & 0.971 & 140.4 & 32.3 & \textbf{4.853} & \textbf{9.075} \\
\graycell{\reconfairgwA}{l}{Ours (LTX)} & \graycell{\reconfairgwB}{l}{LTX-2.3 22B} & \graycell{\reconfairgwC}{c}{\textbf{5.7}} & \graycell{\reconfairgwD}{c}{0.836} & \graycell{\reconfairgwE}{c}{\textbf{0.975}} & \graycell{\reconfairgwF}{c}{\textbf{126.1}} & \graycell{\reconfairgwG}{c}{\underline{27.5}} & \graycell{\reconfairgwH}{c}{\underline{4.764}} & \graycell{\reconfairgwI}{c}{\underline{9.124}} \\
\bottomrule
\end{tabular}}
\end{table}

\begin{table}[t]
\centering
\caption{Counterfactual control, aggregated over 8 tasks (Levels~1--4 of translation and head rotation). (\textbf{Best}, \underline{second best}).}
\label{tab:counterfactual}
\resizebox{\linewidth}{!}{%
\setlength{\fboxsep}{0pt}%
\setlength{\tabcolsep}{3pt}\renewcommand{\arraystretch}{0.9}%
\providecommand{\graycell}[3]{\hspace{-\tabcolsep}\colorbox{gray!15}{\hspace{\tabcolsep}\makebox[\wd#1][#2]{\vrule height 0.9\ht\strutbox depth 0.9\dp\strutbox width 0pt #3}\hspace{\tabcolsep}}\hspace{-\tabcolsep}}%
\ifdefined\tabcounterfactualgwA\else\newsavebox{\tabcounterfactualgwA}\fi\sbox{\tabcounterfactualgwA}{\begin{tabular}{@{}l@{}}Method\\ATI\\FlexTraj\\Wan-Move\\GWTT\\AVControl\\Ours (LTX)\\\\\\Ours (Wan)\\\\\\AVControl\\Ours (LTX)\\\\\end{tabular}}%
\ifdefined\tabcounterfactualgwB\else\newsavebox{\tabcounterfactualgwB}\fi\sbox{\tabcounterfactualgwB}{\begin{tabular}{@{}l@{}}Foundation\\model\\Wan2.1 14B\\Wan2.2 5B\\Wan2.1 14B\\Wan2.2 14B\\LTX-2.3 22B\\LTX-2.3 22B\\\\\\Wan2.2 5B\\\\\\LTX-2.3 22B\\LTX-2.3 22B\\\\\end{tabular}}%
\ifdefined\tabcounterfactualgwC\else\newsavebox{\tabcounterfactualgwC}\fi\sbox{\tabcounterfactualgwC}{\begin{tabular}{@{}c@{}}$r$\\--\\--\\--\\--\\--\\0\\8\\16\\0\\8\\16\\--\\0\\8\\16\end{tabular}}%
\ifdefined\tabcounterfactualgwD\else\newsavebox{\tabcounterfactualgwD}\fi\sbox{\tabcounterfactualgwD}{\begin{tabular}{@{}c@{}}EPE $\downarrow$\\6.3\\10.7\\10.2\\4.9\\23.9\\\underline{2.5}\\4.1\\6.8\\\textbf{2.3}\\4.2\\5.8\\34.2\\3.2\\5.3\\8.2\end{tabular}}%
\ifdefined\tabcounterfactualgwE\else\newsavebox{\tabcounterfactualgwE}\fi\sbox{\tabcounterfactualgwE}{\begin{tabular}{@{}c@{}}ACC $\uparrow$\\@0.01\\0.806\\0.740\\0.575\\0.901\\0.502\\\underline{0.917}\\0.897\\0.782\\\textbf{0.923}\\0.907\\0.842\\0.383\\0.910\\0.885\\0.750\end{tabular}}%
\ifdefined\tabcounterfactualgwF\else\newsavebox{\tabcounterfactualgwF}\fi\sbox{\tabcounterfactualgwF}{\begin{tabular}{@{}c@{}}ACC $\uparrow$\\@0.05\\0.990\\0.949\\0.985\\0.982\\0.860\\\textbf{0.996}\\\underline{0.995}\\0.992\\\textbf{0.996}\\0.993\\0.993\\0.783\\0.992\\0.990\\0.986\end{tabular}}%
\ifdefined\tabcounterfactualgwG\else\newsavebox{\tabcounterfactualgwG}\fi\sbox{\tabcounterfactualgwG}{\begin{tabular}{@{}c@{}}FVD $\downarrow$\\338.0\\256.4\\270.0\\374.0\\272.7\\350.1\\285.8\\279.2\\389.0\\340.3\\328.8\\\textbf{210.3}\\283.0\\239.1\\\underline{232.5}\end{tabular}}%
\ifdefined\tabcounterfactualgwH\else\newsavebox{\tabcounterfactualgwH}\fi\sbox{\tabcounterfactualgwH}{\begin{tabular}{@{}c@{}}FID $\downarrow$\\51.9\\46.0\\47.3\\48.1\\48.0\\49.2\\47.6\\47.2\\52.2\\50.5\\49.6\\\underline{42.0}\\45.8\\43.1\\42.3\end{tabular}}%
\ifdefined\tabcounterfactualgwI\else\newsavebox{\tabcounterfactualgwI}\fi\sbox{\tabcounterfactualgwI}{\begin{tabular}{@{}c@{}}Sync-C $\uparrow$\\--\\--\\--\\--\\--\\--\\--\\--\\--\\--\\--\\\underline{4.819}\\4.313\\\textbf{4.915}\\4.814\end{tabular}}%
\ifdefined\tabcounterfactualgwJ\else\newsavebox{\tabcounterfactualgwJ}\fi\sbox{\tabcounterfactualgwJ}{\begin{tabular}{@{}c@{}}Sync-D $\downarrow$\\--\\--\\--\\--\\--\\--\\--\\--\\--\\--\\--\\\underline{9.125}\\9.844\\\textbf{9.098}\\9.132\end{tabular}}%
\begin{tabular}{llc|ccc|cc|cc}
\toprule
Method & \begin{tabular}[b]{@{}l@{}}Foundation\\model\end{tabular} & $r$ & EPE $\downarrow$ & \begin{tabular}[b]{@{}c@{}}ACC $\uparrow$\\@0.01\end{tabular} & \begin{tabular}[b]{@{}c@{}}ACC $\uparrow$\\@0.05\end{tabular} & FVD $\downarrow$ & FID $\downarrow$ & Sync-C $\uparrow$ & Sync-D $\downarrow$ \\
\midrule
\multicolumn{10}{l}{\textit{IT2V (no audio input)}} \\
ATI & Wan2.1 14B & -- & 6.3 & 0.806 & 0.990 & 338.0 & 51.9 & -- & -- \\
FlexTraj & Wan2.2 5B & -- & 10.7 & 0.740 & 0.949 & 256.4 & 46.0 & -- & -- \\
Wan-Move & Wan2.1 14B & -- & 10.2 & 0.575 & 0.985 & 270.0 & 47.3 & -- & -- \\
GWTT & Wan2.2 14B & -- & 4.9 & 0.901 & 0.982 & 374.0 & 48.1 & -- & -- \\
AVControl & LTX-2.3 22B & -- & 23.9 & 0.502 & 0.860 & 272.7 & 48.0 & -- & -- \\
\graycell{\tabcounterfactualgwA}{l}{Ours (LTX)} & \graycell{\tabcounterfactualgwB}{l}{LTX-2.3 22B} & \graycell{\tabcounterfactualgwC}{c}{0} & \graycell{\tabcounterfactualgwD}{c}{\underline{2.5}} & \graycell{\tabcounterfactualgwE}{c}{\underline{0.917}} & \graycell{\tabcounterfactualgwF}{c}{\textbf{0.996}} & \graycell{\tabcounterfactualgwG}{c}{350.1} & \graycell{\tabcounterfactualgwH}{c}{49.2} & \graycell{\tabcounterfactualgwI}{c}{--} & \graycell{\tabcounterfactualgwJ}{c}{--} \\
\graycell{\tabcounterfactualgwA}{l}{} & \graycell{\tabcounterfactualgwB}{l}{} & \graycell{\tabcounterfactualgwC}{c}{8} & \graycell{\tabcounterfactualgwD}{c}{4.1} & \graycell{\tabcounterfactualgwE}{c}{0.897} & \graycell{\tabcounterfactualgwF}{c}{\underline{0.995}} & \graycell{\tabcounterfactualgwG}{c}{285.8} & \graycell{\tabcounterfactualgwH}{c}{47.6} & \graycell{\tabcounterfactualgwI}{c}{--} & \graycell{\tabcounterfactualgwJ}{c}{--} \\
\graycell{\tabcounterfactualgwA}{l}{} & \graycell{\tabcounterfactualgwB}{l}{} & \graycell{\tabcounterfactualgwC}{c}{16} & \graycell{\tabcounterfactualgwD}{c}{6.8} & \graycell{\tabcounterfactualgwE}{c}{0.782} & \graycell{\tabcounterfactualgwF}{c}{0.992} & \graycell{\tabcounterfactualgwG}{c}{279.2} & \graycell{\tabcounterfactualgwH}{c}{47.2} & \graycell{\tabcounterfactualgwI}{c}{--} & \graycell{\tabcounterfactualgwJ}{c}{--} \\
\graycell{\tabcounterfactualgwA}{l}{Ours (Wan)} & \graycell{\tabcounterfactualgwB}{l}{Wan2.2 5B} & \graycell{\tabcounterfactualgwC}{c}{0} & \graycell{\tabcounterfactualgwD}{c}{\textbf{2.3}} & \graycell{\tabcounterfactualgwE}{c}{\textbf{0.923}} & \graycell{\tabcounterfactualgwF}{c}{\textbf{0.996}} & \graycell{\tabcounterfactualgwG}{c}{389.0} & \graycell{\tabcounterfactualgwH}{c}{52.2} & \graycell{\tabcounterfactualgwI}{c}{--} & \graycell{\tabcounterfactualgwJ}{c}{--} \\
\graycell{\tabcounterfactualgwA}{l}{} & \graycell{\tabcounterfactualgwB}{l}{} & \graycell{\tabcounterfactualgwC}{c}{8} & \graycell{\tabcounterfactualgwD}{c}{4.2} & \graycell{\tabcounterfactualgwE}{c}{0.907} & \graycell{\tabcounterfactualgwF}{c}{0.993} & \graycell{\tabcounterfactualgwG}{c}{340.3} & \graycell{\tabcounterfactualgwH}{c}{50.5} & \graycell{\tabcounterfactualgwI}{c}{--} & \graycell{\tabcounterfactualgwJ}{c}{--} \\
\graycell{\tabcounterfactualgwA}{l}{} & \graycell{\tabcounterfactualgwB}{l}{} & \graycell{\tabcounterfactualgwC}{c}{16} & \graycell{\tabcounterfactualgwD}{c}{5.8} & \graycell{\tabcounterfactualgwE}{c}{0.842} & \graycell{\tabcounterfactualgwF}{c}{0.993} & \graycell{\tabcounterfactualgwG}{c}{328.8} & \graycell{\tabcounterfactualgwH}{c}{49.6} & \graycell{\tabcounterfactualgwI}{c}{--} & \graycell{\tabcounterfactualgwJ}{c}{--} \\
\midrule
\multicolumn{10}{l}{\textit{IAT2V (audio-driven)}} \\
AVControl & LTX-2.3 22B & -- & 34.2 & 0.383 & 0.783 & \textbf{210.3} & \textbf{42.0} & \underline{4.819} & \underline{9.125} \\
\graycell{\tabcounterfactualgwA}{l}{Ours (LTX)} & \graycell{\tabcounterfactualgwB}{l}{LTX-2.3 22B} & \graycell{\tabcounterfactualgwC}{c}{0} & \graycell{\tabcounterfactualgwD}{c}{3.2} & \graycell{\tabcounterfactualgwE}{c}{0.910} & \graycell{\tabcounterfactualgwF}{c}{0.992} & \graycell{\tabcounterfactualgwG}{c}{283.0} & \graycell{\tabcounterfactualgwH}{c}{45.8} & \graycell{\tabcounterfactualgwI}{c}{4.313} & \graycell{\tabcounterfactualgwJ}{c}{9.844} \\
\graycell{\tabcounterfactualgwA}{l}{} & \graycell{\tabcounterfactualgwB}{l}{} & \graycell{\tabcounterfactualgwC}{c}{8} & \graycell{\tabcounterfactualgwD}{c}{5.3} & \graycell{\tabcounterfactualgwE}{c}{0.885} & \graycell{\tabcounterfactualgwF}{c}{0.990} & \graycell{\tabcounterfactualgwG}{c}{239.1} & \graycell{\tabcounterfactualgwH}{c}{43.1} & \graycell{\tabcounterfactualgwI}{c}{\textbf{4.915}} & \graycell{\tabcounterfactualgwJ}{c}{\textbf{9.098}} \\
\graycell{\tabcounterfactualgwA}{l}{} & \graycell{\tabcounterfactualgwB}{l}{} & \graycell{\tabcounterfactualgwC}{c}{16} & \graycell{\tabcounterfactualgwD}{c}{8.2} & \graycell{\tabcounterfactualgwE}{c}{0.750} & \graycell{\tabcounterfactualgwF}{c}{0.986} & \graycell{\tabcounterfactualgwG}{c}{\underline{232.5}} & \graycell{\tabcounterfactualgwH}{c}{\underline{42.3}} & \graycell{\tabcounterfactualgwI}{c}{4.814} & \graycell{\tabcounterfactualgwJ}{c}{9.132} \\
\bottomrule
\end{tabular}}
\end{table}
We report aggregated results for the 3 reconstruction tasks in \cref{tab:recon_fair} and the 8 counterfactual tasks in \cref{tab:counterfactual}; stratified per-task results are in \cref{appsec:full-quantitative-results}.
At $r = 0$, our models achieve the best control adherence in both settings.
Counterfactual trajectories expose a gap among baselines: FlexTraj, Wan-Move, and AVControl lose adherence relative to reconstruction, and AVControl degrades further once audio is added (EPE 23.9 to 34.2), highlighting the tension between mismatched trajectories and audio.
Our model remains close to its audio-free adherence in both reconstruction and counterfactual tasks (EPE 5.8 to 5.7, EPE 2.5 to 3.2). Increasing the radius trades adherence for dynamics as intended. EPE grows with $r$ ($3.2 \to 5.3 \to 8.2$), but ACC@0.05 remains near 0.99. In exchange, FVD, FID, and lip sync improve.

\subsection{Perceptual Study}
\label{sec:qualitative_results}
We conduct a perceptual study to test whether the secondary motion introduced by our model is natural.
We compare our LTX-2.3 model ($r = 8$\,px) with GWTT (the most adherent baseline), AVControl (the only audio-driven one), and FlexTraj on counterfactual SSB tasks (27 raters, 540 pairs, each with a randomly drawn baseline and example).
For each pair, raters judge which video follows the control better (four-point scale) and, ignoring the control, which person moves more like a real person (forced choice); only AVControl pairs are played with sound.

\begin{figure}[h]
    \centering
    \includegraphics[width=\linewidth]{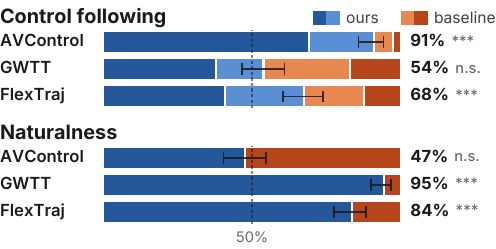}
    \caption{\emph{Top:} which video follows the control better. \emph{Bottom:} which person moves more naturally. ***: $p<0.001$, n.s.: not significant (exact binomial test, Holm-corrected).}
    \label{fig:user_study}
\end{figure}

Raters do not distinguish our model from GWTT on control following (\cref{fig:user_study}), yet prefer our motion in 95\% of pairs, indicating that the secondary motion we add is natural and not perceived as a loss of control.
Our model is also preferred over FlexTraj on both questions (84\% for naturalness) and over AVControl on control following.
Against AVControl, naturalness is split evenly, but AVControl only fully follows the control in 44 of its 176 videos (\cref{appsec:user_study}); among those, ours is preferred 70\% of the time (31/44, 95\% CI [56\%, 82\%], $p = 0.010$).
Our model thus follows the control as well as GWTT while moving more naturally.
\subsection{Ablation}
\label{sec:ablation}
\Cref{tab:cf_ablation} shows ablated versions of our LTX-2.3 model on the counterfactual tasks at $r = 0$ and $r = 16$.
Training on raw trajectories (w/o curve fitting) does not significantly affect adherence but degrades video quality and lip sync, as the model never sees counterfactual trajectories during training.
Training on smoothed trajectories without a radius (w/o radius) improves video quality and lip sync, supporting deviation during training, but degrades adherence, as the conditioning departs from the target motion by an unknown amount.
Together, the two variants show that training on deviating trajectories brings the gain in quality and lip sync, while the radius preserves adherence.
Since neither variant is trained with a radius, we evaluate each only once.

Training on Gaussian-smoothed instead of B\'ezier-fitted tubes substantially worsens adherence, most at $r = 16$, which we attribute to the chord bias of Gaussian smoothing (\cref{sec:disk_generation}).
The w/o token skipping variant gives comparable adherence and quality, verifying that this inference speed optimization does not degrade performance.

\begin{table}[t]
\centering
\caption{Ablations, mean over 8 counterfactual tasks. (\textbf{Best}, \underline{second best}).}
\label{tab:cf_ablation}
\resizebox{\linewidth}{!}{%
\setlength{\fboxsep}{0pt}%
\setlength{\tabcolsep}{3pt}\renewcommand{\arraystretch}{0.9}%
\providecommand{\graycell}[3]{\hspace{-\tabcolsep}\colorbox{gray!15}{\hspace{\tabcolsep}\makebox[\wd#1][#2]{\vrule height 0.9\ht\strutbox depth 0.9\dp\strutbox width 0pt #3}\hspace{\tabcolsep}}\hspace{-\tabcolsep}}%
\ifdefined\tabcfablationgwA\else\newsavebox{\tabcfablationgwA}\fi\sbox{\tabcfablationgwA}{\begin{tabular}{@{}l@{}}Method\\Ours\\w/o curve fitting\\w/o radius\\w/o B\'ezier (Gaussian)\\w/o token skipping\\Ours\\w/o B\'ezier (Gaussian)\\w/o token skipping\end{tabular}}%
\ifdefined\tabcfablationgwB\else\newsavebox{\tabcfablationgwB}\fi\sbox{\tabcfablationgwB}{\begin{tabular}{@{}c@{}}$r$\\0\\0\\--\\0\\0\\16\\16\\16\end{tabular}}%
\ifdefined\tabcfablationgwC\else\newsavebox{\tabcfablationgwC}\fi\sbox{\tabcfablationgwC}{\begin{tabular}{@{}c@{}}EPE $\downarrow$\\\underline{3.2}\\\textbf{2.9}\\9.5\\6.7\\4.6\\\underline{8.2}\\14.6\\\textbf{8.0}\end{tabular}}%
\ifdefined\tabcfablationgwD\else\newsavebox{\tabcfablationgwD}\fi\sbox{\tabcfablationgwD}{\begin{tabular}{@{}c@{}}ACC $\uparrow$\\@0.01\\\textbf{0.910}\\\underline{0.909}\\0.761\\0.871\\0.892\\\textbf{0.750}\\0.700\\\underline{0.703}\end{tabular}}%
\ifdefined\tabcfablationgwE\else\newsavebox{\tabcfablationgwE}\fi\sbox{\tabcfablationgwE}{\begin{tabular}{@{}c@{}}ACC $\uparrow$\\@0.05\\\underline{0.992}\\\textbf{0.993}\\0.965\\0.967\\0.981\\\underline{0.986}\\0.934\\\textbf{0.994}\end{tabular}}%
\ifdefined\tabcfablationgwF\else\newsavebox{\tabcfablationgwF}\fi\sbox{\tabcfablationgwF}{\begin{tabular}{@{}c@{}}FVD $\downarrow$\\\underline{283.0}\\333.2\\\textbf{248.2}\\292.1\\284.6\\\textbf{232.5}\\\underline{237.1}\\242.2\end{tabular}}%
\ifdefined\tabcfablationgwG\else\newsavebox{\tabcfablationgwG}\fi\sbox{\tabcfablationgwG}{\begin{tabular}{@{}c@{}}FID $\downarrow$\\45.8\\47.1\\\textbf{44.0}\\\underline{44.9}\\46.3\\\underline{42.3}\\\textbf{41.8}\\43.5\end{tabular}}%
\ifdefined\tabcfablationgwH\else\newsavebox{\tabcfablationgwH}\fi\sbox{\tabcfablationgwH}{\begin{tabular}{@{}c@{}}Sync-C $\uparrow$\\\underline{4.313}\\3.078\\\textbf{4.609}\\3.891\\3.966\\\underline{4.814}\\\textbf{4.824}\\4.690\end{tabular}}%
\ifdefined\tabcfablationgwI\else\newsavebox{\tabcfablationgwI}\fi\sbox{\tabcfablationgwI}{\begin{tabular}{@{}c@{}}Sync-D $\downarrow$\\\underline{9.844}\\11.266\\\textbf{9.367}\\10.336\\10.240\\\textbf{9.132}\\\underline{9.181}\\9.250\end{tabular}}%
\begin{tabular}{lc|ccc|cc|cc}
\toprule
Method & $r$ & EPE $\downarrow$ & \begin{tabular}[b]{@{}c@{}}ACC $\uparrow$\\@0.01\end{tabular} & \begin{tabular}[b]{@{}c@{}}ACC $\uparrow$\\@0.05\end{tabular} & FVD $\downarrow$ & FID $\downarrow$ & Sync-C $\uparrow$ & Sync-D $\downarrow$ \\
\midrule
\multicolumn{9}{l}{\textit{$r = 0$ px}} \\
\graycell{\tabcfablationgwA}{l}{Ours} & \graycell{\tabcfablationgwB}{c}{0} & \graycell{\tabcfablationgwC}{c}{\underline{3.2}} & \graycell{\tabcfablationgwD}{c}{\textbf{0.910}} & \graycell{\tabcfablationgwE}{c}{\underline{0.992}} & \graycell{\tabcfablationgwF}{c}{\underline{283.0}} & \graycell{\tabcfablationgwG}{c}{45.8} & \graycell{\tabcfablationgwH}{c}{\underline{4.313}} & \graycell{\tabcfablationgwI}{c}{\underline{9.844}} \\
w/o curve fitting & -- & \textbf{2.9} & \underline{0.909} & \textbf{0.993} & 333.2 & 47.1 & 3.078 & 11.266 \\
w/o radius & -- & 9.5 & 0.761 & 0.965 & \textbf{248.2} & \textbf{44.0} & \textbf{4.609} & \textbf{9.367} \\
w/o B\'ezier (Gaussian) & 0 & 6.7 & 0.871 & 0.967 & 292.1 & \underline{44.9} & 3.891 & 10.336 \\
w/o token skipping & 0 & 4.6 & 0.892 & 0.981 & 284.6 & 46.3 & 3.966 & 10.240 \\
\midrule
\multicolumn{9}{l}{\textit{$r = 16$ px}} \\
\graycell{\tabcfablationgwA}{l}{Ours} & \graycell{\tabcfablationgwB}{c}{16} & \graycell{\tabcfablationgwC}{c}{\underline{8.2}} & \graycell{\tabcfablationgwD}{c}{\textbf{0.750}} & \graycell{\tabcfablationgwE}{c}{\underline{0.986}} & \graycell{\tabcfablationgwF}{c}{\textbf{232.5}} & \graycell{\tabcfablationgwG}{c}{\underline{42.3}} & \graycell{\tabcfablationgwH}{c}{\underline{4.814}} & \graycell{\tabcfablationgwI}{c}{\textbf{9.132}} \\
w/o B\'ezier (Gaussian) & 16 & 14.6 & 0.700 & 0.934 & \underline{237.1} & \textbf{41.8} & \textbf{4.824} & \underline{9.181} \\
w/o token skipping & 16 & \textbf{8.0} & \underline{0.703} & \textbf{0.994} & 242.2 & 43.5 & 4.690 & 9.250 \\
\bottomrule
\end{tabular}}
\end{table}

\section{Applications}
\label{sec:applications}
\begin{figure*}[t]
    \centering
    \includegraphics[width=\textwidth]{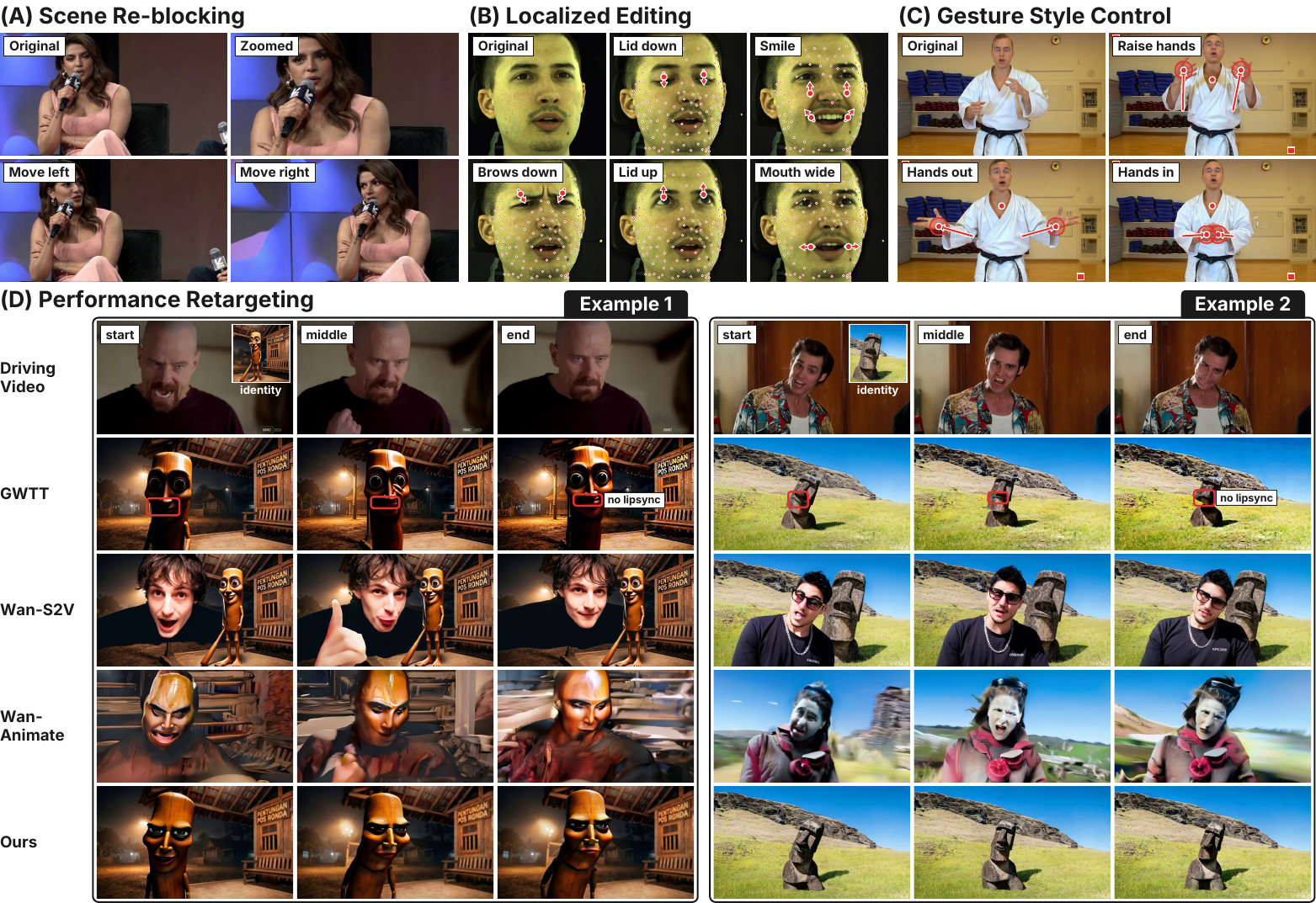}
    \caption{\textbf{Applications.} (A) Three scene re-blocking scenarios alongside the original frame (zoom in, move left, and move right). Moving left and right also steers the eyeline. (B) Five localized edits of a playback driven by reconstructed mesh vertices from Multiface~\cite{wuu2022multiface}. (C) Co-speech hand gestures steered toward three different styles. (D) Performance retargeting onto ``Tung Tung Tung Sahur'' and an Easter Island statue, compared against GWTT~\cite{namekata2026gwtt}, Wan-Animate~\cite{cheng2025WanAnimateUnified}, and Wan-S2V (with pose)~\cite{gao2025wans2v}. See \projectpage{} for videos.}
    \label{fig:application}
\end{figure*}

\Ours{}s subsume established control paradigms such as facial landmarks \cite{zhou2020makeittalk, chen2025echomimic, ma2024followyouremoji}, pose sequences \cite{hu2023animateanyone, xu2023magicanimate, zhu2024champ, zhang2025mimicmotion, cheng2025WanAnimateUnified}, and mesh vertices.
Combined with audio, they support a wide range of controls (\cref{tab:applications}).
Tight radii give the precise control of point tracks for re-blocking, novel view synthesis, and localized editing.
Loose radii tolerate mismatched or coarse input trajectories, enabling anchored redubbing, gesture control, and retargeting.
Implementations are detailed in \cref{appsec:applications}, with 252 videos on the \projectpage{}.

\begin{table}[h]
    \centering
    \small
    \setlength{\tabcolsep}{3pt}
    \renewcommand{\arraystretch}{0.9}
    \caption{Applications supported by conditioning types. Speech: speech only \cite{gao2025wans2v}. Pose + Face: pose and face crops \cite{wang2026wan, cheng2025WanAnimateUnified}. Pose + Speech: \cite{gao2025wans2v}. Track: point tracks \cite{namekata2026gwtt}. }
    \label{tab:applications}
    \begin{tabular}{@{}lccccc@{}}
        \toprule
        Application & Speech & \begin{tabular}[t]{@{}c@{}}Pose +\\Face\end{tabular} & \begin{tabular}[t]{@{}c@{}}Pose +\\Speech\end{tabular} & Track & \textbf{Ours} \\
        \midrule
        Scene re-blocking       & --     & \pmark     & \pmark     & \checkmark & \checkmark \\
        Novel view synthesis    & --     & \pmark     & \pmark     & \checkmark & \checkmark \\
        Localized editing       & --     & --         & --         & \checkmark & \checkmark \\
        Anchored redubbing      & \pmark & --         & \checkmark & --         & \checkmark \\
        Gesture style control   & --     & --         & --         & --         & \checkmark \\
        Performance retargeting & --     & \checkmark & \pmark     & \pmark     & \checkmark \\
        \bottomrule
    \end{tabular}

    \vspace{1pt}
    {\footnotesize \checkmark\ supported \quad \pmark\ with limitations \quad -- not supported}
\end{table}

\noindent\textbf{Scene re-blocking.} We re-block a shot by translating and scaling pose and background points before playback. Composing this with the head rotation manipulator (\cref{fig:benchmark_figure}) further enables eyeline control (\cref{fig:application}A ``move left/right'').

\noindent \textbf{Novel view synthesis.}
We drive a reference image with dense points projected from an animated mesh. This renders the mesh motion from novel viewpoints, with appearance taken from the reference image (\cref{fig:teaser}).

\noindent \textbf{Localized editing.}
During mesh-driven playback, we move one or more vertices in mesh space and clear the trajectories around them. The edit is thus specified by a few points, the model fills in plausible motion around them, and the rest of the performance stays fixed. Speech guides the under-specified regions of the face (\cref{fig:application}B).

\noindent \textbf{Anchored redubbing.}
We replay the original performance's facial landmarks (excluding lower lip) with a loose radius ($r = 16$\,px) to new audio. This preserves the actor's overall expression, while the loose \ours{}s let the lips and co-speech motion, such as upper-face expression and rhythmic head movement, adapt to new speech (\cref{fig:teaser}).

\noindent \textbf{Gesture style control.}
We steer the speaker's hand toward a chosen spatial region with a large-radius \ours{} ($r = 32$\,px) to set gesture style. The loose radius keeps the hand free to move with the rhythm of speech (\cref{fig:application}C).

\noindent \textbf{Performance retargeting.}
We first ``re-block'' (as above) the character to match initial frame from the driving video based on facial and shoulder landmarks. Then replay the driver's landmark displacements on character using \ours{}s (up to r=16\,px).
The radius and speech absorb geometric differences between faces (\eg, eyelids and lips still close), enabling retargeting to highly non-human characters that prior models often fails to drive. \Cref{fig:application} shows qualitative results (see \projectpage{} for videos).

\section{Limitations and Future Work}
Conditioned on the first frame, \ours{}s can only steer visible pixels. Long videos, generated as chained 4.7\,s chunks, can drift when a chunk ends with an occluded subject. Since CoTracker3 \cite{karaev2025cotracker3} only tracks visible points, the model learns to keep controlled pixels visible, ruling out motion with occluded tubes. Multiple reference images and occlusion-aware tubes may address these limitations.

Motion tubes are extendable: exploring the interplay between the spatial density and radius of tubes, as well as a variable radius along the tube, are subject to future work.

\begin{figure}[t]
    \centering
    \includegraphics[width=\linewidth]{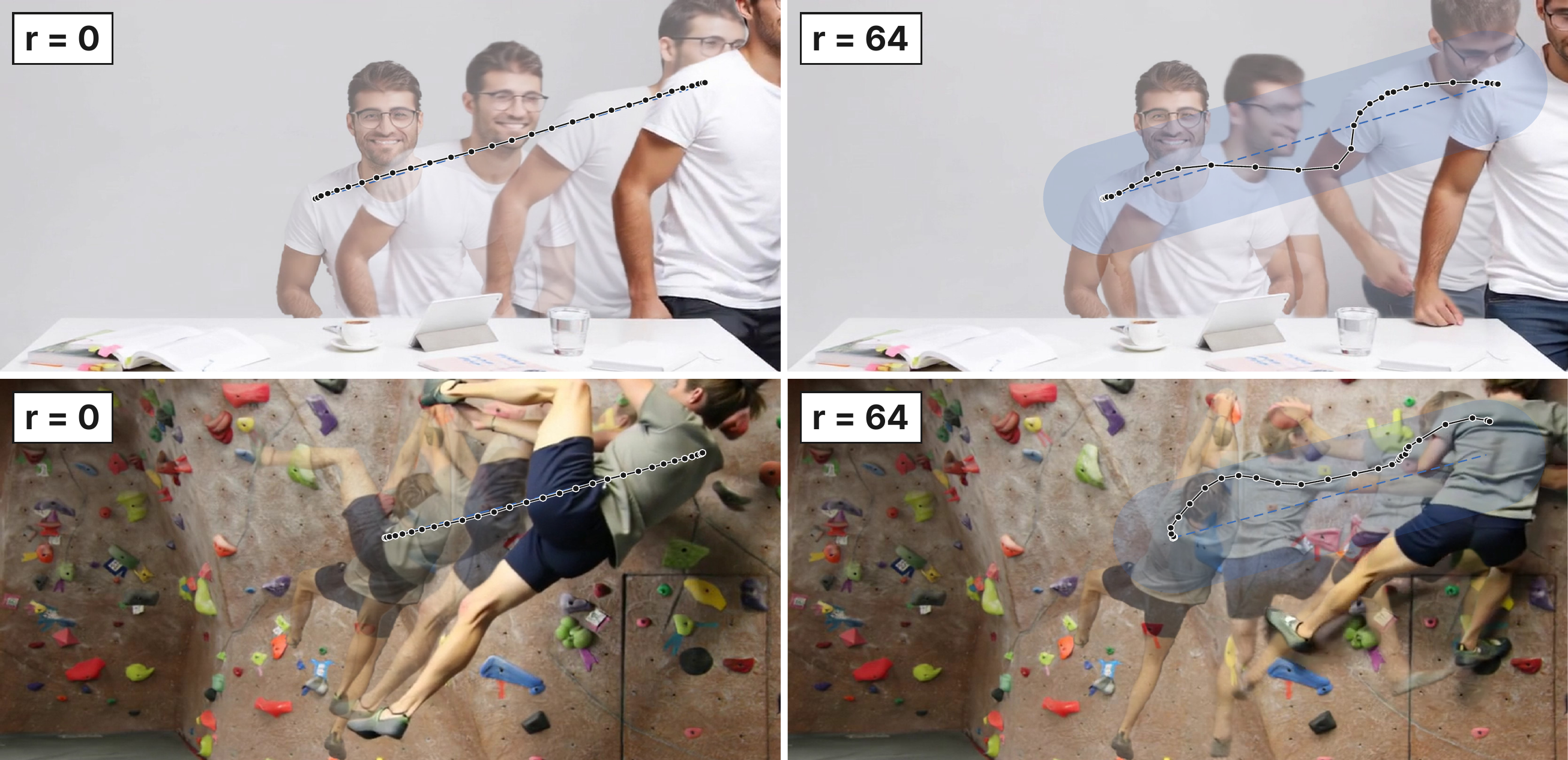}
    \caption{Generated from a straight \ours{} at $r=\{0,64\}$\,px. \textbf{Top:} standing up. \textbf{Bottom:} bouldering. Blue: \ours{}, black: generated trajectory. See \projectpage{} for videos.}
    \label{fig:beyond_speech}

\end{figure}

We focus on speech-driven motion in this paper.
Our experiments with non-speech videos ( Fig.~\ref{fig:beyond_speech}) show significant future potential for \ours{}s as general control input for video with complex physics or biomechanics.

\section{Conclusion}
\label{sec:conclusion}
\Ours{}s are a novel approach to control speech-driven human video.
Existing models use point tracks as precise constraints, that manifest any coarse or mismatched input onto the output.
By training on trajectories that deviate from true motion by a bounded amount, \ours{}s learn both, to track tight tubes precisely, and produce detailed, speech-correlated motion within loose tubes. Our speech-centric results suggest that \ours{}s could be developed into a general representation for motion control of video models.

{
    \small
    \bibliographystyle{ieeenat_fullname}
    \bibliography{references}

@String(CVPR= {IEEE Conf. Comput. Vis. Pattern Recog.})

@String(ICCV= {Int. Conf. Comput. Vis.})

@String(ECCV= {Eur. Conf. Comput. Vis.})

@String(NIPS= {Adv. Neural Inform. Process. Syst.})

@String(TOG= {ACM Trans. Graph.})

@String(ICLR = {Int. Conf. Learn. Represent.})

@String(AAAI = {AAAI})

@String(CVPR  = {CVPR})

@String(ICCV  = {ICCV})

@String(ECCV  = {ECCV})

@String(NIPS  = {NeurIPS})

@String(TOG   = {ACM TOG})

@String(ICLR  = {ICLR})

@article{baran2007automatic,
  title = {Automatic Rigging and Animation of {{3D}} Characters},
  author = {Baran, Ilya and Popovi{\'c}, Jovan},
  journal = TOG,
  volume = {26},
  number = {3},
  pages = {72},
  year = 2007,
  doi = {10.1145/1276377.1276467}
}

@misc{benyosef2026avcontrol,
  title = {{{AVControl}}: {{Efficient Framework}} for {{Training Audio-Visual Controls}}},
  shorttitle = {{{AVControl}}},
  author = {{Ben-Yosef}, Matan and Halperin, Tavi and {Ken Korem}, Naomi and Salama, Mohammad and Cain, Harel and Joseph, Asaf and Chen, Anthony and Jelercic, Urska and Bibi, Ofir},
  year = 2026,
  month = mar,
  number = {arXiv:2603.24793},
  eprint = {2603.24793},
  primaryclass = {cs.CV},
  publisher = {arXiv},
  doi = {10.48550/arXiv.2603.24793},
  archiveprefix = {arXiv}
}

@inproceedings{bhat2024loosecontrol,
  title = {{{LooseControl}}: {{Lifting ControlNet}} for {{Generalized Depth Conditioning}}},
  booktitle = {{{ACM SIGGRAPH}} 2024 Conference Papers},
  author = {Bhat, Shariq Farooq and Mitra, Niloy J. and Wonka, Peter},
  year = 2024,
  doi = {10.1145/3641519.3657525},
  eprint = {2312.03079},
  archiveprefix = {arXiv}
}

@misc{bhat2026loosecontrolvideo,
  title = {{{LooseControlVideo}}: {{Directorial Video Control}} Using {{Spatial Blocking}}},
  author = {Bhat, Shariq Farooq and Mitra, Niloy J. and Sunkavalli, Kalyan},
  year = 2026,
  eprint = {2606.19495},
  archiveprefix = {arXiv}
}

@inproceedings{cai2024generative,
  title = {Generative {{Rendering}}: {{Controllable 4D-Guided Video Generation}} with {{2D Diffusion Models}}},
  booktitle = CVPR,
  author = {Cai, Shengqu and Ceylan, Duygu and Gadelha, Matheus and Huang, Chun-Hao Paul and Wang, Tuanfeng Yang and Wetzstein, Gordon},
  year = 2024,
  doi = {10.1109/CVPR52733.2024.00727},
  eprint = {2312.01409},
  archiveprefix = {arXiv}
}

@misc{carreira2019kinetics700,
  title = {A Short Note on the {{Kinetics-700}} Human Action Dataset},
  author = {Carreira, Jo{\~a}o and Noland, Eric and Hillier, Chloe and Zisserman, Andrew},
  year = 2019,
  month = jul,
  number = {arXiv:1907.06987},
  eprint = {1907.06987},
  primaryclass = {cs.CV},
  publisher = {arXiv},
  doi = {10.48550/arXiv.1907.06987},
  archiveprefix = {arXiv}
}

@inproceedings{chen2025echomimic,
  title = {{{EchoMimic}}: {{Lifelike}} Audio-Driven Portrait Animations through Editable Landmark Conditions},
  booktitle = AAAI,
  author = {Chen, Zhiyuan and Cao, Jiajiong and Chen, Zhiquan and Li, Yuming and Ma, Chenguang},
  year = 2025,
  volume = {39},
  number = {3},
  pages = {2403--2410},
  doi = {10.1609/aaai.v39i3.32241}
}

@misc{chen2025hunyuanvideoavatar,
  title = {{{HunyuanVideo-Avatar}}: {{High-Fidelity Audio-Driven Human Animation}} for {{Multiple Characters}}},
  author = {Chen, Yi and Liang, Sen and Zhou, Zixiang and Huang, Ziyao and Ma, Yifeng and Tang, Junshu and Lin, Qin and Zhou, Yuan and Lu, Qinglin},
  year = 2025,
  month = may,
  number = {arXiv:2505.20156},
  eprint = {2505.20156},
  primaryclass = {cs.CV},
  publisher = {arXiv},
  doi = {10.48550/arXiv.2505.20156},
  archiveprefix = {arXiv}
}

@inproceedings{chen2025videodepthanything,
  title = {Video {{Depth Anything}}: {{Consistent Depth Estimation}} for {{Super-Long Videos}}},
  booktitle = CVPR,
  author = {Chen, Sili and Guo, Hengkai and Zhu, Shengnan and Zhang, Feihu and Huang, Zilong and Feng, Jiashi and Kang, Bingyi},
  year = 2025,
  pages = {22831--22840},
  doi = {10.1109/CVPR52734.2025.02126},
  eprint = {2501.12375},
  archiveprefix = {arXiv}
}

@misc{chen2026driving,
  title = {Driving with {{DINO}}: {{Vision Foundation Features}} as a {{Unified Bridge}} for {{Sim-to-Real Generation}} in {{Autonomous Driving}}},
  author = {Chen, Xuyang and Zhang, Conglang and Fu, Chuanheng and Yang, Zihao and Zhou, Kaixuan and Zhang, Yizhi and others},
  year = 2026,
  eprint = {2602.06159},
  archiveprefix = {arXiv}
}

@misc{cheng2025WanAnimateUnified,
  title = {Wan-{{Animate}}: {{Unified Character Animation}} and {{Replacement}} with {{Holistic Replication}}},
  shorttitle = {Wan-{{Animate}}},
  author = {Cheng, Gang and Gao, Xin and Hu, Li and Hu, Siqi and Huang, Mingyang and Ji, Chaonan and Li, Ju and Meng, Dechao and Qi, Jinwei and Qiao, Penchong and Shen, Zhen and Song, Yafei and Sun, Ke and Tian, Linrui and Wang, Feng and Wang, Guangyuan and Wang, Qi and Wang, Zhongjian and Xiao, Jiayu and Xu, Sheng and Zhang, Bang and Zhang, Peng and Zhang, Xindi and Zhang, Zhe and Zhou, Jingren and Zhuo, Lian},
  year = 2025,
  month = sep,
  number = {arXiv:2509.14055},
  eprint = {2509.14055},
  primaryclass = {cs.CV},
  publisher = {arXiv},
  doi = {10.48550/arXiv.2509.14055},
  urldate = {2026-09-22},
  archiveprefix = {arXiv}
}

@inproceedings{chu2025wanmove,
  title = {Wan-{{Move}}: {{Motion-controllable Video Generation}} via {{Latent Trajectory Guidance}}},
  shorttitle = {Wan-{{Move}}},
  booktitle = NIPS,
  author = {Chu, Ruihang and He, Yefei and Chen, Zhekai and Zhang, Shiwei and Xu, Xiaogang and Xia, Bin and Wang, Dingdong and Yi, Hongwei and Liu, Xihui and Zhao, Hengshuang and Liu, Yu and Zhang, Yingya and Yang, Yujiu},
  year = 2025,
  eprint = {2512.08765},
  archiveprefix = {arXiv}
}

@inproceedings{chung2016syncnet,
  title = {Out of Time: Automated Lip Sync in the Wild},
  booktitle = {Computer Vision -- {{ACCV}} 2016 Workshops},
  author = {Chung, Joon Son and Zisserman, Andrew},
  year = 2017,
  pages = {251--263},
  publisher = {Springer}
}

@misc{gan2025omniavatar,
  title = {{{OmniAvatar}}: {{Efficient Audio-Driven Avatar Video Generation}} with {{Adaptive Body Animation}}},
  author = {Gan, Qijun and Yang, Ruizi and Zhu, Jianke and Xue, Shaofei and Hoi, Steven},
  year = 2025,
  month = jun,
  number = {arXiv:2506.18866},
  eprint = {2506.18866},
  primaryclass = {cs.CV},
  publisher = {arXiv},
  doi = {10.48550/arXiv.2506.18866},
  archiveprefix = {arXiv}
}

@article{gao2025wans2v,
  title = {Wan-{{S2V}}: {{Audio-driven}} Cinematic Video Generation},
  author = {Gao, Xin and Hu, Li and Hu, Siqi and Huang, Mingyang and Ji, Chaonan and Meng, Dechao and Qi, Jinwei and Qiao, Penchong and Shen, Zhen and Song, Yafei and Sun, Ke and Tian, Linrui and Wang, Guangyuan and Wang, Qi and Wang, Zhongjian and Xiao, Jiayu and Xu, Sheng and Zhang, Bang and Zhang, Peng and Zhang, Xindi and Zhang, Zhe and Zhou, Jingren and Zhuo, Lian},
  year = 2025,
  journal = {arXiv preprint arXiv:2508.18621},
  eprint = {2508.18621},
  archiveprefix = {arXiv}
}

@inproceedings{geng2025motionprompting,
  title = {{{Motion Prompting}}: {{Controlling Video Generation}} with {{Motion Trajectories}}},
  shorttitle = {{{Motion Prompting}}},
  booktitle = CVPR,
  author = {Geng, Daniel and Herrmann, Charles and Hur, Junhwa and Cole, Forrester and Zhang, Serena and Pfaff, Tobias and Lopez-Guevara, Tatiana and Doersch, Carl and Aytar, Yusuf and Rubinstein, Michael and Sun, Chen and Wang, Oliver and Owens, Andrew and Sun, Deqing},
  year = 2025,
  eprint = {2412.02700},
  archiveprefix = {arXiv}
}

@misc{gomeznogales2026coarse,
  title = {Coarse-to-{{Real}}: {{Generative Rendering}} for {{Populated Dynamic Scenes}}},
  author = {Gomez-Nogales, Gonzalo and Hong, Yicong and Ge, Chongjian and Zhuang, Peiye and Comino-Trinidad, Marc and Casas, Dan and Zhou, Yi},
  year = 2026,
  eprint = {2601.22301},
  archiveprefix = {arXiv}
}

@inproceedings{guo2024sparsectrl,
  title = {{{SparseCtrl}}: {{Adding Sparse Controls}} to {{Text-to-Video Diffusion Models}}},
  booktitle = ECCV,
  author = {Guo, Yuwei and Yang, Ceyuan and Rao, Anyi and Agrawala, Maneesh and Lin, Dahua and Dai, Bo},
  year = 2024,
  eprint = {2311.16933},
  archiveprefix = {arXiv}
}

@misc{hacohen2024ltxvideo,
  title = {{{LTX-Video}}: {{Realtime Video Latent Diffusion}}},
  author = {HaCohen, Yoav and Chiprut, Nisan and Brazowski, Benny and Shalem, Daniel and Moshe, Dudu and Richardson, Eitan and Levin, Eran and Shiran, Guy and Zabari, Nir and Gordon, Ori and Panet, Poriya and Weissbuch, Sapir and Kulikov, Victor and Bitterman, Yaki and Melumian, Zeev and Bibi, Ofir},
  year = 2024,
  month = dec,
  number = {arXiv:2501.00103},
  eprint = {2501.00103},
  primaryclass = {cs.CV},
  publisher = {arXiv},
  doi = {10.48550/arXiv.2501.00103},
  archiveprefix = {arXiv}
}

@article{hacohen2026ltx2,
  title={{LTX-2}: Efficient Joint Audio-Visual Foundation Model},
  author={HaCohen, Yoav and Brazowski, Benny and Chiprut, Nisan and Bitterman, Yaki and Kvochko, Andrew and Berkowitz, Avishai and Shalem, Daniel and Lifschitz, Daphna and Moshe, Dudu and Porat, Eitan and Richardson, Eitan and Shiran, Guy and Chachy, Itay and Chetboun, Jonathan and Finkelson, Michael and Kupchick, Michael and Zabari, Nir and Guetta, Nitzan and Kotler, Noa and Bibi, Ofir and Gordon, Ori and Panet, Poriya and Benita, Roi and Armon, Shahar and Kulikov, Victor and Inger, Yaron and Shiftan, Yonatan and Melumian, Zeev and Farbman, Zeev},
  journal={arXiv preprint arXiv:2601.03233},
  year={2026}
}

@article{hadar1983kinematics,
  title = {Kinematics of Head Movements Accompanying Speech during Conversation},
  author = {Hadar, U. and Steiner, T. J. and Grant, E. C. and Rose, F. Clifford},
  year = 1983,
  journal = {Human Movement Science},
  volume = {2},
  number = {1--2},
  pages = {35--46},
  doi = {10.1016/0167-9457(83)90004-0}
}

@inproceedings{heusel2017fid,
  title = {{{GANs}} Trained by a Two Time-Scale Update Rule Converge to a Local {{Nash}} Equilibrium},
  booktitle = NIPS,
  author = {Heusel, Martin and Ramsauer, Hubert and Unterthiner, Thomas and Nessler, Bernhard and Hochreiter, Sepp},
  year = 2017,
  eprint = {1706.08500},
  archiveprefix = {arXiv}
}

@inproceedings{hu2022lora,
  title = {{{LoRA}}: {{Low-Rank Adaptation}} of {{Large Language Models}}},
  shorttitle = {{{LoRA}}},
  booktitle = ICLR,
  author = {Hu, Edward J. and Shen, Yelong and Wallis, Phillip and Allen-Zhu, Zeyuan and Li, Yuanzhi and Wang, Shean and Wang, Lu and Chen, Weizhu},
  year = 2022,
  eprint = {2106.09685},
  archiveprefix = {arXiv}
}

@inproceedings{hu2023animateanyone,
  title = {Animate {{Anyone}}: {{Consistent}} and {{Controllable Image-to-Video Synthesis}} for {{Character Animation}}},
  shorttitle = {Animate {{Anyone}}},
  booktitle = CVPR,
  author = {Hu, Li and Gao, Xin and Zhang, Peng and Sun, Ke and Zhang, Bang and Bo, Liefeng},
  year = 2024,
  pages = {8153--8163},
  eprint = {2311.17117},
  archiveprefix = {arXiv}
}

@misc{huang2024iclora,
  title = {In-{{Context LoRA}} for {{Diffusion Transformers}}},
  author = {Huang, Lianghua and Wang, Wei and Wu, Zhi-Fan and Shi, Yupeng and Dou, Huanzhang and Liang, Chen and Feng, Yutong and Liu, Yu and Zhou, Jingren},
  year = 2024,
  month = oct,
  number = {arXiv:2410.23775},
  eprint = {2410.23775},
  primaryclass = {cs.CV},
  publisher = {arXiv},
  doi = {10.48550/arXiv.2410.23775},
  archiveprefix = {arXiv}
}

@article{jacobson2011bounded,
  title = {Bounded Biharmonic Weights for Real-Time Deformation},
  author = {Jacobson, Alec and Baran, Ilya and Popovi{\'c}, Jovan and Sorkine, Olga},
  journal = TOG,
  volume = {30},
  number = {4},
  year = 2011,
  doi = {10.1145/2010324.1964973}
}

@inproceedings{jain2024peekaboo,
  title = {{{Peekaboo}}: {{Interactive Video Generation}} via {{Masked-Diffusion}}},
  booktitle = CVPR,
  author = {Jain, Yash and Nasery, Anshul and Vineet, Vibhav and Behl, Harkirat},
  year = 2024,
  pages = {8079--8088},
  doi = {10.1109/CVPR52733.2024.00772},
  eprint = {2312.07509},
  archiveprefix = {arXiv}
}

@misc{jiang2024rtmw,
  title = {{{RTMW}}: {{Real-Time Multi-Person 2D}} and {{3D Whole-body Pose Estimation}}},
  shorttitle = {{{RTMW}}},
  author = {Jiang, Tao and Xie, Xinchen and Li, Yining},
  year = 2024,
  eprint = {2407.08634},
  archiveprefix = {arXiv}
}

@inproceedings{karaev2025cotracker3,
  title = {{{CoTracker3}}: {{Simpler}} and {{Better Point Tracking}} by {{Pseudo-Labelling Real Videos}}},
  shorttitle = {{{CoTracker3}}},
  booktitle = ICCV,
  author = {Karaev, Nikita and Makarov, Iurii and Wang, Jianyuan and Neverova, Natalia and Vedaldi, Andrea and Rupprecht, Christian},
  year = 2025,
  eprint = {2410.11831},
  archiveprefix = {arXiv}
}

@inproceedings{kim2025videofrom3d,
  title = {{{VideoFrom3D}}: {{3D Scene Video Generation}} via {{Complementary Image}} and {{Video Diffusion Models}}},
  booktitle = {{{SIGGRAPH}} Asia 2025 Conference Papers},
  author = {Kim, Geonung and Han, Janghyeok and Cho, Sunghyun},
  year = 2025,
  doi = {10.1145/3757377.3763871},
  eprint = {2509.17985},
  archiveprefix = {arXiv}
}

@article{kong2024hunyuanvideo,
  title={{HunyuanVideo}: A Systematic Framework For Large Video Generative Models},
  author={Kong, Weijie and Tian, Qi and Zhang, Zijian and Min, Rox and Dai, Zuozhuo and Zhou, Jin and Xiong, Jiangfeng and Li, Xin and Wu, Bo and Zhang, Jianwei and others},
  journal={arXiv preprint arXiv:2412.03603},
  year={2024}
}

@inproceedings{kong2025multitalk,
  title = {Let Them Talk: {{Audio-driven}} Multi-Person Conversational Video Generation},
  booktitle = NIPS,
  author = {Kong, Zhe and Gao, Feng and Zhang, Yong and Kang, Zhuoliang and Wei, Xiaoming and Cai, Xunliang and Chen, Guanying and Luo, Wenhan},
  year = 2025,
  eprint = {2505.22647},
  archiveprefix = {arXiv}
}

@article{li2017flame,
  title = {Learning a Model of Facial Shape and Expression from {{4D}} Scans},
  author = {Li, Tianye and Bolkart, Timo and Black, Michael J. and Li, Hao and Romero, Javier},
  journal = TOG,
  volume = {36},
  number = {6},
  pages = {194:1--194:17},
  year = 2017
}

@inproceedings{li2025magicmotion,
  title = {{{MagicMotion}}: {{Controllable Video Generation}} with {{Dense-to-Sparse Trajectory Guidance}}},
  shorttitle = {{{MagicMotion}}},
  booktitle = ICCV,
  author = {Li, Quanhao and Xing, Zhen and Wang, Rui and Zhang, Hui and Dai, Qi and Wu, Zuxuan},
  year = 2025,
  eprint = {2503.16421},
  archiveprefix = {arXiv}
}

@inproceedings{li2025openhumanvid,
  title = {{{OpenHumanVid}}: {{A Large-Scale High-Quality Dataset}} for {{Enhancing Human-Centric Video Generation}}},
  shorttitle = {{{OpenHumanVid}}},
  booktitle = CVPR,
  author = {Li, Hui and Xu, Mingwang and Zhan, Yun and Mu, Shan and Li, Jiaye and Cheng, Kaihui and Chen, Yuxuan and Chen, Tan and Ye, Mao and Wang, Jingdong and Zhu, Siyu},
  year = 2025,
  eprint = {2412.00115},
  archiveprefix = {arXiv}
}

@misc{lightricks2026ltx2repo,
  title = {{{LTX-2}}: Official Code Repository},
  author = {{Lightricks}},
  year = 2026,
  howpublished = {GitHub repository}
}

@inproceedings{lin2024common,
  title = {Common Diffusion Noise Schedules and Sample Steps Are Flawed},
  author = {Lin, Shanchuan and Liu, Bingchen and Li, Jiashi and Yang, Xiao},
  booktitle = {IEEE/CVF Winter Conference on Applications of Computer Vision (WACV)},
  pages = {5392--5399},
  year = 2024,
  doi = {10.1109/WACV57701.2024.00532}
}

@inproceedings{lin2025omnihuman,
  title = {{{OmniHuman-1}}: {{Rethinking}} the Scaling-up of One-Stage Conditioned Human Animation Models},
  booktitle = ICCV,
  author = {Lin, Gaojie and Jiang, Jianwen and Yang, Jiaqi and Zheng, Zerong and Liang, Chao and Zhang, Yuan and Liu, Jingtuo},
  year = 2025,
  pages = {13847--13858}
}

@inproceedings{lipman2023flow,
  title = {Flow Matching for Generative Modeling},
  booktitle = ICLR,
  author = {Lipman, Yaron and Chen, Ricky T. Q. and Ben-Hamu, Heli and Nickel, Maximilian and Le, Matt},
  year = 2023,
  eprint = {2210.02747},
  archiveprefix = {arXiv}
}

@inproceedings{liu2022angie,
  title = {Audio-Driven Co-Speech Gesture Video Generation},
  author = {Liu, Xian and Wu, Qianyi and Zhou, Hang and Du, Yuanqi and Wu, Wayne and Lin, Dahua and Liu, Ziwei},
  booktitle = NIPS,
  pages = {21386--21399},
  year = {2022},
  doi = {10.52202/068431-1554}
}

@inproceedings{liu2023rectified,
  title = {Flow Straight and Fast: {{Learning}} to Generate and Transfer Data with Rectified Flow},
  booktitle = ICLR,
  author = {Liu, Xingchao and Gong, Chengyue and Liu, Qiang},
  year = 2023,
  eprint = {2209.03003},
  archiveprefix = {arXiv}
}

@article{loehr2007aspects,
  title = {Aspects of Rhythm in Gesture and Speech},
  author = {Loehr, Daniel},
  year = 2007,
  journal = {Gesture},
  volume = {7},
  number = {2},
  pages = {179--214},
  doi = {10.1075/gest.7.2.04loe}
}

@misc{low2025ovi,
  title = {Ovi: {{Twin Backbone Cross-Modal Fusion}} for {{Audio-Video Generation}}},
  author = {Low, Chetwin and Wang, Weimin and Katyal, Calder},
  year = 2025,
  month = sep,
  number = {arXiv:2510.01284},
  eprint = {2510.01284},
  primaryclass = {cs.CV},
  publisher = {arXiv},
  doi = {10.48550/arXiv.2510.01284},
  archiveprefix = {arXiv}
}

@article{lugaresi2019mediapipe,
  title = {{{MediaPipe}}: {{A Framework}} for {{Building Perception Pipelines}}},
  author = {Lugaresi, Camillo and Tang, Jiuqiang and Nash, Hadon and McClanahan, Chris and Uboweja, Esha and Hays, Michael and Zhang, Fan and Chang, Chuo-Ling and Yong, Ming Guang and Lee, Juhyun and Chang, Wan-Teh and Hua, Wei and Georg, Manfred and Grundmann, Matthias},
  year = 2019,
  journal = {arXiv preprint arXiv:1906.08172},
  eprint = {1906.08172},
  archiveprefix = {arXiv}
}

@inproceedings{ma2024followyouremoji,
  title = {{Follow-Your-Emoji}: Fine-Controllable and Expressive Freestyle Portrait Animation},
  author = {Ma, Yue and Liu, Hongyu and Wang, Hongfa and Pan, Heng and He, Yingqing and Yuan, Junkun and Zeng, Ailing and Cai, Chengfei and Shum, Heung-Yeung and Liu, Wei and Chen, Qifeng},
  booktitle = {SIGGRAPH Asia 2024 Conference Papers},
  pages = {1--12},
  year = {2024},
  doi = {10.1145/3680528.3687587}
}

@inproceedings{ma2024trailblazer,
  title = {{{TrailBlazer}}: {{Trajectory Control}} for {{Diffusion-Based Video Generation}}},
  booktitle = {{{SIGGRAPH Asia}} 2024 {{Conference Papers}}},
  author = {Ma, Wan-Duo Kurt and Lewis, J. P. and Kleijn, W. Bastiaan},
  year = 2024,
  pages = {1--11},
  doi = {10.1145/3680528.3687652},
  eprint = {2401.00896},
  archiveprefix = {arXiv}
}

@inproceedings{meng2025echomimicv2,
  title = {{{EchoMimicV2}}: {{Towards Striking}}, {{Simplified}}, and {{Semi-Body Human Animation}}},
  shorttitle = {{{EchoMimicV2}}},
  booktitle = CVPR,
  author = {Meng, Rang and Zhang, Xingyu and Li, Yuming and Ma, Chenguang},
  year = 2025,
  eprint = {2411.10061},
  archiveprefix = {arXiv}
}

@misc{meric2026comogen,
  title = {{{CoMoGen}}: {{COntrollable MOtion Dynamics}} and {{Interactions}} with {{Mask-Guided Video GENeration}}},
  author = {Meric, Adil and Foo, Lin Geng and Kiray, Mert and Busam, Benjamin and Dabral, Rishabh and Theobalt, Christian},
  year = 2026,
  eprint = {2605.22996},
  archiveprefix = {arXiv}
}

@inproceedings{namekata2026gwtt,
  title = {Go-with-the-{{Track}}: {{Video Compositing}} and {{Motion Control}} with {{Point Tracking}}},
  shorttitle = {Go-with-the-{{Track}}},
  booktitle = {ACM {{SIGGRAPH}} 2026 {{Conference Papers}}},
  author = {Namekata, Koichi and Kant, Yash and Liu, Zhizheng and Burgert, Ryan D and Xu, Yuancheng and Lin, Kuan Heng and Steven, Emmett and Philip, Julien and Ma, Li and Vedaldi, Andrea and Debevec, Paul and Yu, Ning},
  year = 2026,
  doi = {10.1145/3799902.3811093},
  eprint = {2606.20891},
  archiveprefix = {arXiv}
}

@misc{nvidia2025cosmostransfer,
  title = {Cosmos-{{Transfer1}}: {{Conditional World Generation}} with {{Adaptive Multimodal Control}}},
  author = {{NVIDIA} and Abu Alhaija, Hassan and Alvarez, Jose and Bala, Maciej and Cai, Tiffany and Cao, Tianshi and others},
  year = 2025,
  eprint = {2503.14492},
  archiveprefix = {arXiv}
}

@inproceedings{peebles2023dit,
  title = {Scalable {{Diffusion Models}} with {{Transformers}}},
  booktitle = ICCV,
  author = {Peebles, William and Xie, Saining},
  year = 2023,
  pages = {4195--4205},
  eprint = {2212.09748},
  archiveprefix = {arXiv}
}

@article{pouw2020quantification,
  title = {The Quantification of Gesture--Speech Synchrony: A Tutorial and Validation of Multimodal Data Acquisition Using Device-Based and Video-Based Motion Tracking},
  author = {Pouw, Wim and Trujillo, James P. and Dixon, James A.},
  year = 2020,
  journal = {Behavior Research Methods},
  volume = {52},
  number = {2},
  pages = {723--740},
  doi = {10.3758/s13428-019-01271-9}
}

@inproceedings{ravi2025sam2,
  title = {{{SAM}} 2: {{Segment Anything}} in {{Images}} and {{Videos}}},
  shorttitle = {{{SAM}} 2},
  booktitle = ICLR,
  author = {Ravi, Nikhila and Gabeur, Valentin and Hu, Yuan-Ting and Hu, Ronghang and Ryali, Chaitanya and Ma, Tengyu and Khedr, Haitham and R{\"a}dle, Roman and Rolland, Chloe and Gustafson, Laura and Mintun, Eric and Pan, Junting and Alwala, Kalyan Vasudev and Carion, Nicolas and Wu, Chao-Yuan and Girshick, Ross and Doll{\'a}r, Piotr and Feichtenhofer, Christoph},
  year = 2025,
  eprint = {2408.00714},
  archiveprefix = {arXiv}
}

@incollection{schneider1990fitting,
  title = {An Algorithm for Automatically Fitting Digitized Curves},
  booktitle = {Graphics Gems},
  author = {Schneider, Philip J.},
  editor = {Glassner, Andrew S.},
  publisher = {Academic Press},
  year = 1990,
  pages = {612--626}
}

@article{seedvision2025seedance,
  title={Seedance 1.0: Exploring the Boundaries of Video Generation Models},
  author={Gao, Yu and Guo, Haoyuan and Hoang, Tuyen and Huang, Weilin and Jiang, Lu and Kong, Fangyuan and Li, Huixia and Li, Jiashi and Li, Liang and Li, Xiaojie and others},
  journal={arXiv preprint arXiv:2506.09113},
  year={2025}
}

@inproceedings{shepard1968interpolation,
  title = {A Two-Dimensional Interpolation Function for Irregularly-Spaced Data},
  author = {Shepard, Donald},
  booktitle = {Proceedings of the 23rd ACM National Conference},
  pages = {517--524},
  year = 1968,
  doi = {10.1145/800186.810616}
}

@inproceedings{singer2026timetomove,
  title = {Time-to-{{Move}}: {{Training-Free Motion Controlled Video Generation}} via {{Dual-Clock Denoising}}},
  booktitle = ICLR,
  author = {Singer, Assaf and Rotstein, Noam and Mann, Amir and Kimmel, Ron and Litany, Or},
  year = 2026,
  eprint = {2511.08633},
  archiveprefix = {arXiv}
}

@inproceedings{tian2024emo,
  title = {{{EMO}}: {{Emote Portrait Alive}} -- {{Generating Expressive Portrait Videos}} with {{Audio2Video Diffusion Model}} under {{Weak Conditions}}},
  shorttitle = {{{EMO}}},
  booktitle = ECCV,
  author = {Tian, Linrui and Wang, Qi and Zhang, Bang and Bo, Liefeng},
  year = 2024,
  pages = {244--260},
  doi = {10.1007/978-3-031-73010-8_15},
  eprint = {2402.17485},
  archiveprefix = {arXiv}
}

@inproceedings{tu2025stableavatar,
  title = {{{StableAvatar}}: {{Ultra-Long}} Audio-Driven Avatar Video Generation},
  booktitle = NIPS,
  author = {Tu, Shuyuan and Pan, Yueming and Huang, Yinming and Han, Xintong and Xing, Zhen and Dai, Qi and Luo, Chong and Wu, Zuxuan and Jiang, Yu-Gang},
  year = 2026,
  eprint = {2508.08248},
  archiveprefix = {arXiv}
}

@misc{unterthiner2018fvd,
  title = {Towards Accurate Generative Models of Video: {{A}} New Metric \& Challenges},
  author = {Unterthiner, Thomas and van Steenkiste, Sjoerd and Kurach, Karol and Marinier, Raphael and Michalski, Marcin and Gelly, Sylvain},
  year = 2018,
  eprint = {1812.01717},
  archiveprefix = {arXiv}
}

@inproceedings{wang2024boximator,
  title = {Boximator: {{Generating Rich}} and {{Controllable Motions}} for {{Video Synthesis}}},
  booktitle = {Proceedings of the {{International Conference}} on {{Machine Learning}} ({{ICML}})},
  author = {Wang, Jiawei and Zhang, Yuchen and Zou, Jiaxin and Zeng, Yan and Wei, Guoqiang and Yuan, Liping and Li, Hang},
  year = 2024,
  eprint = {2402.01566},
  archiveprefix = {arXiv}
}

@inproceedings{wang2024motionctrl,
  title = {{{MotionCtrl}}: {{A Unified}} and {{Flexible Motion Controller}} for {{Video Generation}}},
  shorttitle = {{{MotionCtrl}}},
  booktitle = {ACM {{SIGGRAPH}} 2024 {{Conference Papers}}},
  author = {Wang, Zhouxia and Yuan, Ziyang and Wang, Xintao and Li, Yaowei and Chen, Tianshui and Xia, Menghan and Luo, Ping and Shan, Ying},
  year = 2024,
  doi = {10.1145/3641519.3657518},
  eprint = {2312.03641},
  archiveprefix = {arXiv}
}

@misc{wang2025ati,
  title = {{{ATI}}: {{Any Trajectory Instruction}} for {{Controllable Video Generation}}},
  shorttitle = {{{ATI}}},
  author = {Wang, Angtian and Huang, Haibin and Fang, Jacob Zhiyuan and Yang, Yiding and Ma, Chongyang},
  year = 2025,
  month = may,
  number = {arXiv:2505.22944},
  eprint = {2505.22944},
  primaryclass = {cs.CV},
  publisher = {arXiv},
  doi = {10.48550/arXiv.2505.22944},
  archiveprefix = {arXiv}
}

@article{wang2025wan,
  title={Wan: Open and Advanced Large-Scale Video Generative Models},
  author={{Wan Team} and Wang, Ang and Ai, Baole and Wen, Bin and Mao, Chaojie and Xie, Chen-Wei and Chen, Di and Yu, Feiwu and Zhao, Haiming and Yang, Jianxiao and others},
  journal={arXiv preprint arXiv:2503.20314},
  year={2025}
}

@article{wang2026wan,
  title={{Wan-Animate-2}: Pushing the Application Boundaries of Character Animation},
  author={Wang, Guangyuan and Hu, Li and Meng, Dechao and Zhang, Zhongyi and Zhang, Peng and Zhang, Xindi and Huang, Mingyang and Zhang, Ruoshi and Sun, Ke and Zhang, Zhe and others},
  journal={arXiv preprint arXiv:2608.06009},
  year={2026}
}

@inproceedings{wu2024draganything,
  title = {{{DragAnything}}: {{Motion Control}} for {{Anything Using Entity Representation}}},
  booktitle = ECCV,
  author = {Wu, Weijia and Li, Zhuang and Gu, Yuchao and Zhao, Rui and He, Yefei and Zhang, David Junhao and Shou, Mike Zheng and Li, Yan and Gao, Tingting and Zhang, Di},
  year = 2024,
  pages = {331--348},
  doi = {10.1007/978-3-031-72670-5_19},
  eprint = {2403.07420},
  archiveprefix = {arXiv}
}

@article{wuu2022multiface,
  title = {{Multiface}: A Dataset for Neural Face Rendering},
  author = {Wuu, Cheng-hsin and Zheng, Ningyuan and Ardisson, Scott and Bali, Rohan and Belko, Danielle and Brockmeyer, Eric and Evans, Lucas and Godisart, Timothy and Ha, Hyowon and Huang, Xuhua and Hypes, Alexander and Koska, Taylor and Krenn, Steven and Lombardi, Stephen and Luo, Xiaomin and McPhail, Kevyn and Millerschoen, Laura and Perdoch, Michal and Pitts, Mark and Richard, Alexander and Saragih, Jason and Saragih, Junko and Shiratori, Takaaki and Simon, Tomas and Stewart, Matt and Trimble, Autumn and Weng, Xinshuo and Whitewolf, David and Wu, Chenglei and Yu, Shoou-I and Sheikh, Yaser},
  journal = {arXiv preprint arXiv:2207.11243},
  year = {2022},
  eprint = {2207.11243},
  archiveprefix = {arXiv}
}

@inproceedings{xu2023magicanimate,
  title = {{{MagicAnimate}}: {{Temporally Consistent Human Image Animation}} Using {{Diffusion Model}}},
  shorttitle = {{{MagicAnimate}}},
  booktitle = CVPR,
  author = {Xu, Zhongcong and Zhang, Jianfeng and Liew, Jun Hao and Yan, Hanshu and Liu, Jia-Wei and Zhang, Chenxu and Feng, Jiashi and Shou, Mike Zheng},
  year = 2024,
  pages = {1481--1490},
  eprint = {2311.16498},
  archiveprefix = {arXiv}
}

@misc{xu2024hallo,
  title = {Hallo: {{Hierarchical Audio-Driven Visual Synthesis}} for {{Portrait Image Animation}}},
  shorttitle = {Hallo},
  author = {Xu, Mingwang and Li, Hui and Su, Qingkun and Shang, Hanlin and Zhang, Liwei and Liu, Ce and Wang, Jingdong and Yao, Yao and Zhu, Siyu},
  year = 2024,
  month = jun,
  number = {arXiv:2406.08801},
  eprint = {2406.08801},
  primaryclass = {cs.CV},
  publisher = {arXiv},
  doi = {10.48550/arXiv.2406.08801},
  archiveprefix = {arXiv}
}

@inproceedings{yang2023dwpose,
  title = {Effective Whole-Body Pose Estimation with Two-Stages Distillation},
  shorttitle = {{{DWPose}}},
  booktitle = {{{IEEE}}/{{CVF}} Int. Conf. Comput. Vis. Workshops},
  author = {Yang, Zhendong and Zeng, Ailing and Yuan, Chun and Li, Yu},
  year = 2023,
  pages = {4212--4222},
  doi = {10.1109/ICCVW60793.2023.00455},
  eprint = {2307.15880},
  archiveprefix = {arXiv}
}

@inproceedings{yang2024cogvideox,
  title = {{{CogVideoX}}: {{Text-to-Video Diffusion Models}} with {{An Expert Transformer}}},
  shorttitle = {{{CogVideoX}}},
  booktitle = ICLR,
  author = {Yang, Zhuoyi and Teng, Jiayan and Zheng, Wendi and Ding, Ming and Huang, Shiyu and Xu, Jiazheng and Yang, Yuanming and Hong, Wenyi and Zhang, Xiaohan and Feng, Guanyu and Yin, Da and Zhang, Yuxuan and Wang, Weihan and Cheng, Yean and Xu, Bin and Gu, Xiaotao and Dong, Yuxiao and Tang, Jie},
  year = 2025,
  eprint = {2408.06072},
  archiveprefix = {arXiv}
}

@inproceedings{yang2024depthanythingv2,
  title = {Depth {{Anything V2}}},
  booktitle = NIPS,
  author = {Yang, Lihe and Kang, Bingyi and Huang, Zilong and Zhao, Zhen and Xu, Xiaogang and Feng, Jiashi and Zhao, Hengshuang},
  year = 2024,
  pages = {21875--21911},
  doi = {10.52202/079017-0688},
  eprint = {2406.09414},
  archiveprefix = {arXiv}
}

@misc{yang2025infinitetalk,
  title = {{{InfiniteTalk}}: {{Audio-driven Video Generation}} for {{Sparse-Frame Video Dubbing}}},
  author = {Yang, Shaoshu and Kong, Zhe and Gao, Feng and Cheng, Meng and Liu, Xiangyu and Zhang, Yong and Kang, Zhuoliang and Luo, Wenhan and Cai, Xunliang and He, Ran and Wei, Xiaoming},
  year = 2025,
  month = aug,
  number = {arXiv:2508.14033},
  eprint = {2508.14033},
  primaryclass = {cs.CV},
  publisher = {arXiv},
  doi = {10.48550/arXiv.2508.14033},
  archiveprefix = {arXiv}
}

@misc{yin2023dragnuwa,
  title = {{{DragNUWA}}: {{Fine-grained Control}} in {{Video Generation}} by {{Integrating Text}}, {{Image}}, and {{Trajectory}}},
  shorttitle = {{{DragNUWA}}},
  author = {Yin, Shengming and Wu, Chenfei and Liang, Jian and Shi, Jie and Li, Houqiang and Ming, Gong and Duan, Nan},
  year = 2023,
  month = aug,
  number = {arXiv:2308.08089},
  eprint = {2308.08089},
  primaryclass = {cs.CV},
  publisher = {arXiv},
  doi = {10.48550/arXiv.2308.08089},
  archiveprefix = {arXiv}
}

@inproceedings{zhang2025flextraj,
  title = {{{FlexTraj}}: {{Image-to-Video Generation}} with {{Flexible Point Trajectory Control}}},
  shorttitle = {{{FlexTraj}}},
  booktitle = CVPR,
  author = {Zhang, Zhiyuan and Wang, Can and Chen, Dongdong and Liao, Jing},
  year = 2026,
  pages = {4221--4231},
  eprint = {2510.08527},
  archiveprefix = {arXiv}
}

@inproceedings{zhang2025mimicmotion,
  title = {{{MimicMotion}}: {{High-Quality Human Motion Video Generation}} with {{Confidence-aware Pose Guidance}}},
  shorttitle = {{{MimicMotion}}},
  booktitle = {Proceedings of the {{International Conference}} on {{Machine Learning}} ({{ICML}})},
  author = {Zhang, Yuang and Gu, Jiaxi and Wang, Li-Wen and Wang, Han and Cheng, Junqi and Zhu, Yuefeng and Zou, Fangyuan},
  year = 2025,
  eprint = {2406.19680},
  archiveprefix = {arXiv}
}

@inproceedings{zhang2025tora,
  title = {Tora: {{Trajectory-oriented Diffusion Transformer}} for {{Video Generation}}},
  shorttitle = {Tora},
  booktitle = CVPR,
  author = {Zhang, Zhenghao and Liao, Junchao and Li, Menghao and Dai, Zuozhuo and Qiu, Bingxue and Zhu, Siyu and Qin, Long and Wang, Weizhi},
  year = 2025,
  eprint = {2407.21705},
  archiveprefix = {arXiv}
}

@inproceedings{zhang2025vhoi,
  title = {{{VHOI}}: {{Controllable Video Generation}} of {{Human-Object Interactions}} from {{Sparse Trajectories}} via {{Motion Densification}}},
  shorttitle = {{{VHOI}}},
  booktitle = CVPR,
  author = {Zhang, Wanyue and Foo, Lin Geng and Beeler, Thabo and Dabral, Rishabh and Theobalt, Christian},
  year = 2026,
  eprint = {2512.09646},
  archiveprefix = {arXiv}
}

@misc{zhang2026matrixgame,
  title = {Matrix-{{Game}} 4.0: {{Harnessing Video Models}} for {{Real-Time Playable Game Worlds}}},
  author = {Zhang, Jihai and Qian, Runjia and Kong, Kaiqin and Jiang, Biao and Wang, Puyi and Chen, Siru and others},
  year = 2026,
  eprint = {2610.27999},
  archiveprefix = {arXiv}
}

@article{zhou2020makeittalk,
  title = {{{MakeItTalk}}: {{Speaker-Aware Talking-Head Animation}}},
  shorttitle = {{{MakeItTalk}}},
  journal = TOG,
  author = {Zhou, Yang and Han, Xintong and Shechtman, Eli and Echevarria, Jose and Kalogerakis, Evangelos and Li, Dingzeyu},
  volume = {39},
  number = {6},
  pages = {1--15},
  year = 2020,
  doi = {10.1145/3414685.3417774},
  eprint = {2004.12992},
  archiveprefix = {arXiv}
}

@inproceedings{zhu2024champ,
  title = {Champ: {{Controllable}} and {{Consistent Human Image Animation}} with {{3D Parametric Guidance}}},
  shorttitle = {Champ},
  booktitle = ECCV,
  author = {Zhu, Shenhao and Chen, Junming Leo and Dai, Zuozhuo and Dong, Zilong and Xu, Yinghui and Cao, Xun and Yao, Yao and Zhu, Hao and Zhu, Siyu},
  year = 2024,
  pages = {145--162},
  doi = {10.1007/978-3-031-73001-6_9},
  eprint = {2403.14781},
  archiveprefix = {arXiv}
}

@inproceedings{zhu2026omnihuman,
  title={{OmniHuman}: A Large-Scale Dataset and Benchmark for Human-Centric Video Generation},
  author={Zhu, Lei and Cai, Xing and Chen, Yingjie and Li, Yiheng and Yang, Binxin and Liu, Hao and Chen, Jie and Li, Chen and Lyu, Jing},
  booktitle=ECCV,
  pages={92--110},
  year={2026},
  doi={10.1007/978-3-032-37095-2_6}
}
}

\clearpage
\maketitlesupplementary
\appendix
\setcounter{figure}{0}\setcounter{table}{0}\setcounter{equation}{0}
\renewcommand{\theHfigure}{S\arabic{figure}}\renewcommand{\theHtable}{S\arabic{table}}\renewcommand{\theHequation}{S\arabic{equation}}
\renewcommand{\thefigure}{S\arabic{figure}}
\renewcommand{\thetable}{S\arabic{table}}
\renewcommand{\theequation}{S\arabic{equation}}

\section{Tube Radius Distribution}
\label{appsec:residual_distribution}

\label{app:disc_distribution}

\begin{figure}[H]
  \centering
  \includegraphics[width=\linewidth]{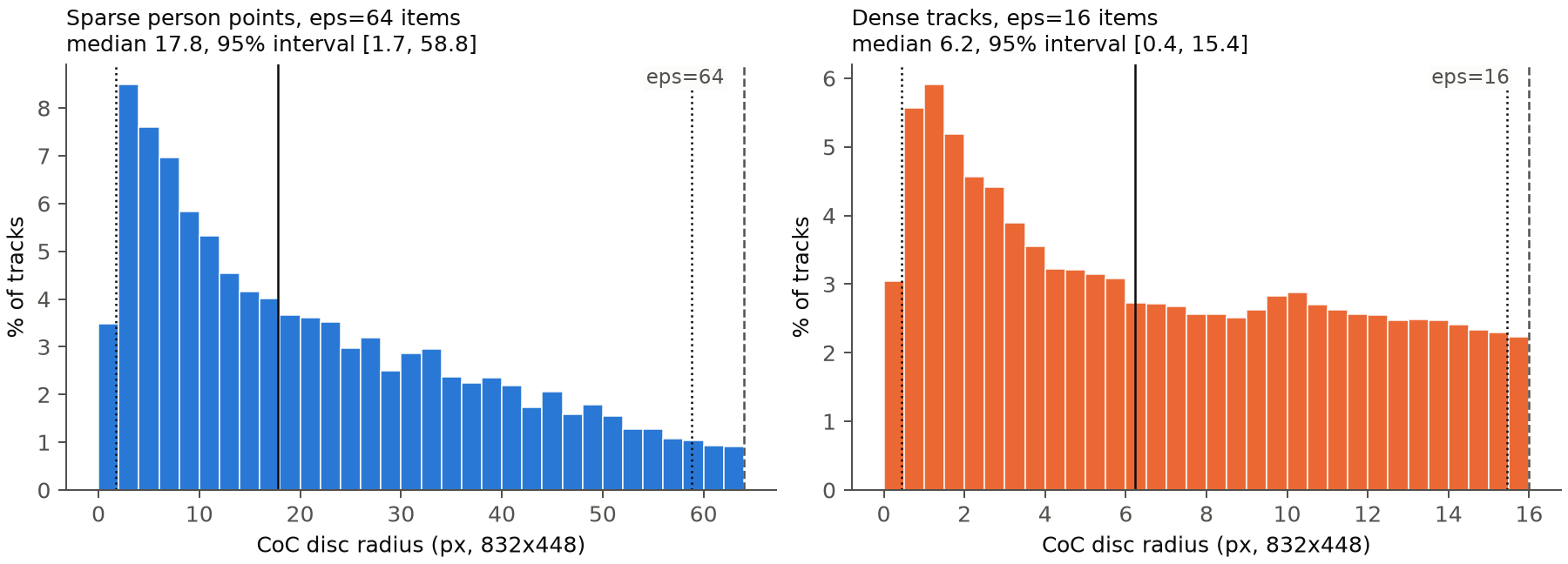}
  \caption{%
    Histogram of the tube radius on smoothed items, for sparse person points (left, $\epsilon = 64$\,px) and dense tracks (right, $\epsilon = 16$\,px).
    Solid line: median; dotted lines: 2.5th and 97.5th percentiles; dashed line: the budget $\epsilon$.
    Both distributions are concentrated well below their budget.%
  }
  \label{fig:disc_radius_hist}
\end{figure}

A tube's radius is the realized deviation of the fitted curve, bounded by the error budget $\epsilon$ (\cref{sec:disk_generation}), so we measure the radii the model actually sees during training.
We compute this by drawing 8000 items through the training data pipeline (\cref{appsec:dataset}), whose statistics match those logged during training, and record each track's radius (\cref{tab:disc_radius,fig:disc_radius_hist}).

\begin{table}[H]
  \centering
  \small
  \caption{%
    Distribution of the tube radius $r_{i}$ over training tracks, in pixels of the $832 \times 448$ canvas.
    \emph{Smoothed} items are those with $\epsilon > 0$.
    \emph{All} items additionally include the $30\%$ exact items, which contribute $r_{i} = 0$.
    The 95\% range is the central interval between the 2.5th and 97.5th percentiles.
    Sparse statistics are over person points; background anchors always have $r_{i} = 0$.%
  }
  \label{tab:disc_radius}
  \resizebox{\linewidth}{!}{%
  \begin{tabular}{@{}llrrrcr@{}}
    \toprule
    Branch & Items & \#tracks & Mean $\pm$ sd & Median & 95\% range & $r_{i}/\epsilon$ (mean) \\
    \midrule
    Sparse ($\epsilon{=}64$) & smoothed & 10{,}507  & $21.9 \pm 16.6$ & 17.8 & $[1.7,\, 58.8]$ & 0.34 \\
                             & all      & 15{,}416  & $14.9 \pm 17.1$ &  8.0 & $[0.0,\, 56.5]$ & --   \\
    \midrule
    Dense ($\epsilon{=}16$)  & smoothed & 108{,}324 & $6.9 \pm 4.7$   &  6.2 & $[0.4,\, 15.4]$ & 0.43 \\
                             & all      & 157{,}882 & $4.7 \pm 5.0$   &  2.8 & $[0.0,\, 15.2]$ & --   \\
    \bottomrule
  \end{tabular}}
\end{table}

Radii lie well below the budget: the median tube is $17.8$\,px for sparse points and $6.2$\,px for dense tracks, $97.5\%$ of tubes stay below $58.8$\,px and $15.4$\,px, respectively, and the budget ($64$ and $16$\,px) caps the largest tube by construction.
The radii we use at inference, up to $16$\,px on SSB and $32$\,px in applications (\cref{appsec:applications}), thus lie within the range seen in training.
The non-speech examples (\cref{fig:beyond_speech}) use $r = 64$\,px, the sparse budget itself, which lies at the upper edge of this range.

\section{Inference Speed Test}
\label{appsec:Inference speed}

Token skipping (\cref{sec:in_context}) feeds the transformer only the control tokens whose latent cell contains a rendered disk, so we measure how many control tokens it removes and how much faster generation becomes.
We compare two LTX-2.3 models trained identically except for token skipping, each generating 113 frames at $832 \times 448$ with 30 sampling steps on a single NVIDIA A40, and report the median wall-clock time per generation over the 100 SSB clips.

Without skipping, a clip contributes 5460 control tokens on top of its 5460 target tokens; skipping keeps only $3.1\%$, $10.3\%$, and $63.4\%$ of them for sparse, pose, and dense reconstruction (\cref{tab:skip-runtime}).

\begin{table}[H]
\centering
\caption{Control tokens fed to the transformer and generation time with and without empty-token skipping
(reconstruction task, $100$ clips, NVIDIA A40). Points: person control points (plus $4$ background anchors).
Control tokens: mean number kept by skipping, out of $5460$.}
\label{tab:skip-runtime}
\resizebox{\linewidth}{!}{%
\begin{tabular}{lcccccc}
\toprule
 & & \multicolumn{2}{c}{Control tokens} & \multicolumn{2}{c}{Time (s)} & \\
\cmidrule(lr){3-4} \cmidrule(lr){5-6}
Density & Points & kept & fraction & full & skip & Speed-up \\
\midrule
Sparse & 1 & 170 & 3.1\% & 487 & 282 & $1.73\times$ \\
Pose & 13 (8--17) & 563 & 10.3\% & 487 & 290 & $1.68\times$ \\
Dense & 200 & 3461 & 63.4\% & 492 & 396 & $1.24\times$ \\
\bottomrule
\end{tabular}}
\end{table}

\begin{figure}[H]
\centering
\includegraphics[width=\linewidth]{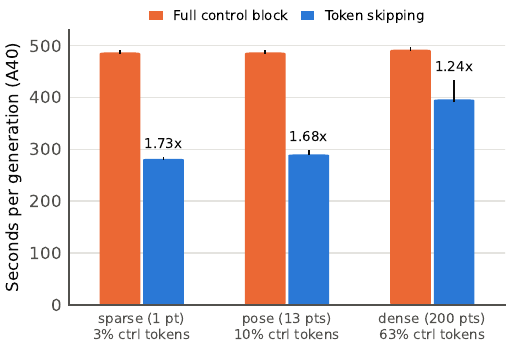}
\caption{Generation time per clip with the full control block and with empty-token skipping, for sparse, pose
and dense controls (median over $100$ clips, NVIDIA A40; whiskers: interquartile range). Labels give the per-clip
median speed-up.}
\label{fig:skip-runtime}
\end{figure}

This yields a speed-up of $1.73\times$, $1.68\times$, and $1.24\times$ per generation (\cref{fig:skip-runtime}), and $1.72\times$ ($490$\,s to $284$\,s) over all 1488 paired generations of the benchmark.

The gain is largest for sparse control, the setting closest to user-authored input, and comes with comparable adherence and quality (\cref{tab:cf_ablation}).
It is smaller than the token reduction because VAE encoding and decoding and the control-dropped guidance pass are unaffected by skipping.

\section{Colour Skinning}
\label{appsec:appendix_colour}

\begin{figure}[t]
    \centering
    \includegraphics[width=\linewidth]{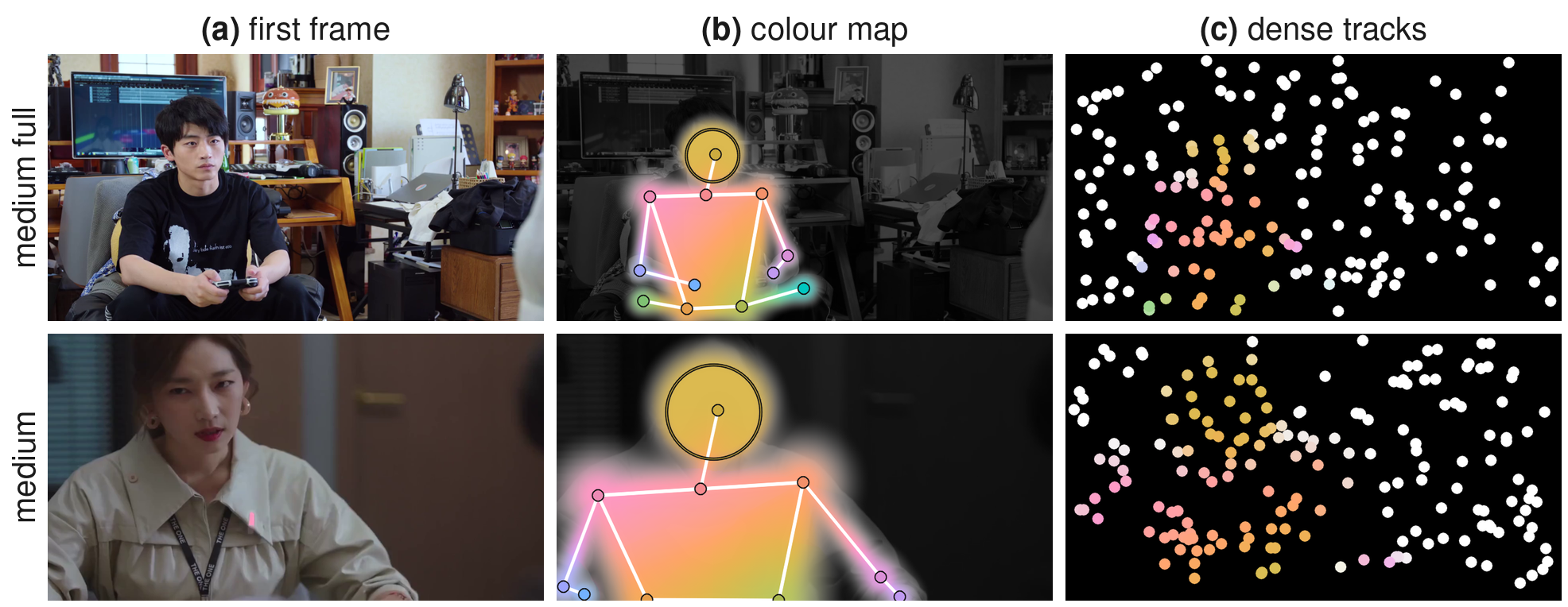}
    \caption{\textbf{Colour skinning.} (a) First frame of two training clips. (b) Colour map $M(x, y)$ built from the body primitives (bones, joints, head disk and torso, drawn on top), faded into the dimmed frame by its on-body-ness $\alpha$. (c) The trajectories of a dense training sample at the first frame, each drawn in the colour the model sees; trajectories off the body are achromatic. Dots are enlarged for visibility.}
    \label{fig:semantic_colour_map}
\end{figure}

We colour each \ours{} by the body part it lies on, so that the model can tell which part a trajectory drives even after a brief occlusion.
The colour is computed once per trajectory, from its raw position and the whole-body pose \cite{jiang2024rtmw} at the first frame in which it is visible, and stays fixed for the whole window.
\Cref{fig:semantic_colour_map} shows the colour map and the resulting trajectory colours on two training clips.

\paragraph{Colour map.}
We assign 14 body parts (the head, the neck, and the left and right shoulders, elbows, wrists, hips, knees and ankles) hues spaced over the hue circle of the perceptually uniform OKLCH space, at a shared lightness and chroma.
In the manner of skinning weights \cite{baran2007automatic, jacobson2011bounded}, we build a colour map $M(x, y)$ from body primitives: the bones between detected joints, the joints themselves, a head disk, and a filled torso, each sized in proportion to the person's height.
A point takes the hue of its three nearest primitives, blended with softmax weights over their size-normalized distances \cite{shepard1968interpolation}, which keeps its colour stable when detections flicker.
Its on-body-ness $\alpha$ falls from 1 on the body to 0 at 1.2 primitive sizes away, where trajectories are drawn in achromatic grey.
Lightness rises along the short trail of each trajectory, showing the direction of motion.

\paragraph{Ablation.}
The main paper mentions colour skinning only briefly (\cref{sec:in_context}), as it is an implementation detail of the rendered control rather than part of the \ours{} formulation.
\Cref{tab:colour_ablation} compares our LTX-2.3 model with a variant trained identically but without colour skinning, in which every trajectory is drawn in the same colours, varying only with the age of each mark along the trail, matching the implementation of AVControl \cite{benyosef2026avcontrol}.
At $r = 0$, adherence is unchanged, while colour skinning improves video quality and lip sync (FVD 283.0 versus 302.7, Sync-C 4.313 versus 3.834).
At $r = 16$, colour skinning again improves video quality and lip sync, while the generated motion deviates further from the tube centre (EPE 8.2 versus 5.9) (\cref{sec:quantitative_counterfactual}).

\begin{table}[t]
\centering
\caption{Colour skinning ablation of our LTX-2.3 model, mean over the 8 counterfactual tasks as in \cref{tab:cf_ablation}. (\textbf{Better} of the two rows at each radius).}
\label{tab:colour_ablation}
\resizebox{\linewidth}{!}{%
\setlength{\tabcolsep}{3pt}\renewcommand{\arraystretch}{0.9}%
\begin{tabular}{lc|ccc|cc|cc}
\toprule
Method & $r$ & EPE $\downarrow$ & \begin{tabular}[b]{@{}c@{}}ACC $\uparrow$\\@0.01\end{tabular} & \begin{tabular}[b]{@{}c@{}}ACC $\uparrow$\\@0.05\end{tabular} & FVD $\downarrow$ & FID $\downarrow$ & Sync-C $\uparrow$ & Sync-D $\downarrow$ \\
\midrule
Ours & 0 & \textbf{3.2} & \textbf{0.910} & \textbf{0.992} & \textbf{283.0} & \textbf{45.8} & \textbf{4.313} & \textbf{9.844} \\
w/o colour skinning & 0 & 3.3 & 0.901 & \textbf{0.992} & 302.7 & 46.5 & 3.834 & 10.348 \\
\midrule
Ours & 16 & 8.2 & 0.750 & 0.986 & \textbf{232.5} & \textbf{42.3} & \textbf{4.814} & \textbf{9.132} \\
w/o colour skinning & 16 & \textbf{5.9} & \textbf{0.829} & \textbf{0.993} & 250.6 & 43.9 & 4.700 & 9.261 \\
\bottomrule
\end{tabular}}
\end{table}

\section{Implementation Details}
\label{appsec:implementation_details}

We describe the training data, how a training sample and its controls are built, the optimization, and inference.
\Cref{tab:train_settings} lists the settings of both models.

\paragraph{Training data.}
\label{appsec:dataset}
Our main corpus is OpenHumanVid \cite{li2025openhumanvid}, whose own curation already crops subtitles and filters clips by audio-visual synchronization with SyncNet \cite{chung2016syncnet}.
We split each source video into shots at scene cuts, tile each shot into overlapping 5.06\,s windows, crop letterbox bars, and discard static windows by their mean optical-flow magnitude, which leaves 1{,}453{,}966 windows.
Consecutive windows of one shot that share a crop form a clip (median length 6.9\,s).
Every window is annotated with whole-body pose \cite{jiang2024rtmw}, a shot type derived from the visible body parts, speech activity and audio-visual sync \cite{chung2016syncnet}, and camera motion from the optical flow of the background.
We keep clips with at most three people, a person-centric shot type, an audio track, and a visible face, and annotate 138{,}686 of them with dense per-frame pose and point tracks.
For the tracks, we run CoTracker3 \cite{karaev2025cotracker3} with the iterative densification of GWTT \cite{namekata2026gwtt}, which adds a query to every untracked $25 \times 25$ pixel patch over four iterations and yields 2000 tracks per clip.
We train on the 60{,}310 single-person clips of the training split.
About 1\% of the source videos are held out for validation, so that no source video appears in both splits.

This pool is dominated by talking heads.
Close-ups and extreme close-ups make up 87\% of the clips, and medium-full and full shots only 3\%.
We therefore sample clips by how much the person moves.
For each window, we track the centroid of the joints visible in its first frame and measure the diagonal of the box it sweeps, relative to the frame width.
The score of a clip is the median over its windows, and the 30\% of clips with the highest scores make up half of the training draws.

Speech videos also rarely show locomotion, so 10\% of the training draws come from Kinetics-700 \cite{carreira2019kinetics700}.
We select 63 sport, dance, and scene-interaction classes in which the person does not manipulate a handheld object.
We keep the longest shot of clips that are at least 5\,s long, at least 480p, and at least 24\,fps, and annotate them with the same pipeline.
Of these, we keep the 2651 clips in which a single person is present in at least 90\% of the frames, with a crop aspect ratio between 1.6 and 2.1 to avoid strong distortion when resizing.

\paragraph{Training samples.}
Each training sample is a window of 113 frames for LTX-2.3 (121 for Wan 5B) at a constant 24\,fps and $832 \times 448$ resolution, drawn uniformly within its clip.
For each output frame we take the nearest native frame, so the video, tracks, and pose stay aligned.
OpenHumanVid samples use the clip's own audio and the fixed text prompt ``a single person moving naturally in the scene, talking or gesturing, natural motion, clear facial detail, realistic lighting''.
Kinetics-700 samples use silent audio and a per-class caption (``A person is \{action\}.'').

\paragraph{Control sampling.}
A sample receives a sparse control (70\% of samples), a dense control (20\%), or no control (10\%), the last for classifier-free guidance on the trajectory condition (\cref{tab:control_sampling}).

\emph{Sparse controls} mimic what a user would author, and consist of 1--4 points on the person and 0--4 background anchors.
For each person point, we choose the face (with probability 0.5) or a body joint (uniformly, feet excluded, confidence $\ge 0.3$), without reusing a body part within a sample.
We then take the nearest track within 25\,px that is visible in at least 80\% of the frames and stays on the person in at least 80\% of them.
Background anchors are chosen by farthest-point sampling among tracks that are visible in the first frame and in at least 90\% of all frames, and that enter the person's bounding box in at most 10\% of them.
Anchors are never smoothed, so they remain exact references for the scene and camera.
If a person point cannot be placed, the sample keeps the remaining points, and if none can be placed, it falls back to a dense control.

\emph{Dense controls} take a random subset of 32--200 visible tracks.
Following GWTT \cite{namekata2026gwtt}, we augment them with three independent operations.
With probability 0.07, we keep only the tracks visible in the first frame.
With probability 0.07, we remove all tracks passing through a random box (15--50\% of each side) at a random frame.
With probability 0.15, we hide tracks, frame by frame, under the person box of another clip, scaled by 0.7--1.3.
Sparse controls are not augmented.

In both cases, 30\% of the samples use raw trajectories ($r_{i} = 0$), and the rest use \ours{}s (\cref{sec:training}).
Dense controls use a tighter error budget than sparse ones, so that each disk stays within a single latent cell.

\begin{table}[t]
\centering
\small
\caption{Control sampling. The remaining 10\% of samples carry no control.}
\label{tab:control_sampling}
\begin{tabular}{@{}lcc@{}}
\toprule
 & Sparse & Dense \\
\midrule
Share of samples & 70\% & 20\% \\
Person trajectories & 1--4 & \multirow{2}{*}{32--200} \\
Background anchors & 0--4 & \\
Error budget $\epsilon$ & 64\,px & 16\,px \\
Exact share ($r_{i} = 0$) & 30\% & 30\% \\
Augmentation & none & GWTT \cite{namekata2026gwtt} \\
Kinetics-700 & yes & no \\
\bottomrule
\end{tabular}
\end{table}

\paragraph{Control rendering.}
Each trajectory is drawn on a black canvas together with a trail of its positions over the preceding latent frame (8 frames for LTX-2.3, 4 for Wan 5B).
The marks of the trail grow from 0.8 to 3.3\,px in radius from the oldest to the newest, the disk radius $r_{i}^{f}$ is added to every mark, and the colours follow \cref{appsec:appendix_colour}.
The first and last frames of each window are pinned to the raw track with zero radius (\cref{sec:disk_formulation}).

\paragraph{Optimization.}
We train LoRA adapters on the video self-attention, text cross-attention, and feed-forward layers, and keep every audio module of LTX-2.3 frozen.
The learning rate warms up linearly over the first 100 steps and then stays constant.
Timesteps are drawn from the sequence-length-shifted logit-normal distribution of the LTX-2 trainer \cite{hacohen2026ltx2}, with 10\% of the draws uniform.
At a batch size of 8, the 6000 training steps draw the 48000 samples reported in \cref{sec:implementations}.

\begin{table}[t]
\centering
\small
\caption{Training and inference settings.}
\label{tab:train_settings}
\begin{tabular}{@{}lcc@{}}
\toprule
 & LTX-2.3 & Wan 5B \\
\midrule
Resolution & \multicolumn{2}{c}{$832 \times 448$} \\
Frames (at 24\,fps) & 113 & 121 \\
Trail (frames) & 8 & 4 \\
Training data & \multicolumn{2}{c}{OpenHumanVid $+$ 10\% Kinetics-700} \\
LoRA rank / $\alpha$ & \multicolumn{2}{c}{32 / 32} \\
Audio $\leftrightarrow$ control mask & both directions & -- \\
Optimizer & \multicolumn{2}{c}{AdamW, no weight decay} \\
Learning rate & \multicolumn{2}{c}{$2 \times 10^{-4}$} \\
Gradient clipping & \multicolumn{2}{c}{1.0} \\
Precision & \multicolumn{2}{c}{bf16} \\
Batch size & \multicolumn{2}{c}{8} \\
Steps & \multicolumn{2}{c}{6000} \\
Training time (4 $\times$ H100) & 20\,h & 36\,h \\
\midrule
Sampling steps & 30 & 50 \\
Control guidance & 3 & 3 \\
STG / modality guidance & 1 / 3 & -- \\
Rescaling $\phi$ (per frame) & 0.7 & -- \\
\bottomrule
\end{tabular}
\end{table}

\paragraph{Inference.}
\label{appsec:guidance}
We sample LTX-2.3 with its official audio-to-video sampler \cite{hacohen2026ltx2} (30 steps, STG weight 1, modality guidance weight 3), with two small changes.
First, since the text prompt is fixed, classifier-free guidance (weight 3) acts on the control instead of the text.
The unconditional prediction drops the control tokens $C_{Tr}$, which the model has learned from the 10\% of training samples without control.
Second, the sampler rescales the guided prediction to the standard deviation of the conditional one \cite{lin2024common} (rescale factor $\phi = 0.7$), computed once over the whole video latent.
As we noticed this gradually darkens the output over the clip, we compute the statistics per latent frame instead.
Wan 5B is sampled with 50 steps and the same control guidance.

\section{Speak and Steer Bench Details}
\label{appsec:bench_details}

\paragraph{Clips.}
The 50 half-body clips are medium and medium close-up shots, and the 50 full-body clips are medium-full and full shots; 21 clips come from the OpenHumanVid dataset \cite{li2025openhumanvid} and 79 from the OmniHuman dataset \cite{zhu2026omnihuman}. Clips are filtered and manually verified for lip-sync quality \cite{chung2016syncnet} and speaker visibility. Each clip is evaluated on a 113-frame window at 24\,fps (4.7\,s), shifted where needed to avoid shot cuts and keep SyncNet confidence above 3. We annotate each clip with a person bounding box, pose keypoints \cite{jiang2024rtmw}, point tracks extracted as in \cref{sec:disk_generation}, a segmentation mask \cite{ravi2025sam2}, and a fitted FLAME head model \cite{li2017flame}.

\paragraph{Tasks.}
The 11 tasks comprise 18 input scenarios.
Level~0 uses dense trajectories (200 randomly sampled trajectories), sparse trajectories (1 on the head and 4 in the background), or the 17 COCO body keypoints, of which only those detected in the first frame are used (median 13 per clip).
In Levels~1--4, each level fixes a temporal profile shared by translation (TR) and head rotation (HR): Level~1 adds an offset to the real motion that ramps up over the clip, Level~2 oscillates, Level~3 moves at a constant speed, and Level~4 moves and then holds still. Translation tasks command either the head or the torso keypoint to move horizontally, with amplitudes proportional to the person's bounding-box height $l_{bh}$, so that displacements are comparable across shot types; with two keypoints per level, this yields eight translation scenarios. Rotation tasks fit a FLAME head mesh at the first frame, select 10 well-separated visible vertices as control points, and render their trajectories under a commanded yaw, hiding vertices while occluded.
The four levels yield seven rotation scenarios: each level turns the head either to a 30$^\circ$ yaw or to face the camera, except T9, which oscillates about the frontal pose.
Every counterfactual task also includes four background anchors that follow their real trajectories and are hidden wherever the moved person covers them, using a moved segmentation mask as a proxy.

\paragraph{Metrics.}
For control adherence, we take the five generated tracks nearest to each control point in the first frame and compare their displacements with the commanded one; EPE is the endpoint error of the best-following of these five tracks. Taking the best of five avoids penalizing a model when the single nearest track lands on the hair while the body follows the control.
Scoring the single nearest track instead raises every method's EPE by roughly 1--3\,px but leaves the ranking in \cref{tab:counterfactual} unchanged; in \cref{tab:recon_fair} it reorders only our three models at $r = 0$, which lie within 0.5\,px of each other, and they remain the most adherent in both tables (\cref{tab:supp_epe}).
FID and FVD are computed on 49 frames taken at fixed time instants from each clip; in the 2\,s reconstruction window, methods with fewer frames contribute their own frames instead.
Sync-C and Sync-D are reported only for speech-conditioned models (IAT2V).

\begin{table}[t]
\centering
\caption{Control adherence with EPE (px) taken from the best of the five nearest tracks, as in \cref{tab:recon_fair,tab:counterfactual}, or from the single nearest track. Reconstruction is evaluated at tube radius $r=0$\,px only. (\textbf{Best}, \underline{second best}).}
\label{tab:supp_epe}
\resizebox{\linewidth}{!}{%
\setlength{\fboxsep}{0pt}%
\setlength{\tabcolsep}{3pt}\renewcommand{\arraystretch}{0.9}%
\providecommand{\graycell}[3]{\hspace{-\tabcolsep}\colorbox{gray!15}{\hspace{\tabcolsep}\makebox[\wd#1][#2]{\vrule height 0.9\ht\strutbox depth 0.9\dp\strutbox width 0pt #3}\hspace{\tabcolsep}}\hspace{-\tabcolsep}}%
\ifdefined\suppepegwA\else\newsavebox{\suppepegwA}\fi\sbox{\suppepegwA}{\begin{tabular}{@{}l@{}}Method\\ATI\\FlexTraj\\Wan-Move\\GWTT\\AVControl\\Ours (LTX)\\\\\\Ours (Wan)\\\\\\AVControl\\Ours (LTX)\\\\\end{tabular}}%
\ifdefined\suppepegwB\else\newsavebox{\suppepegwB}\fi\sbox{\suppepegwB}{\begin{tabular}{@{}l@{}}Foundation\\model\\Wan2.1 14B\\Wan2.2 5B\\Wan2.1 14B\\Wan2.2 14B\\LTX-2.3 22B\\LTX-2.3 22B\\\\\\Wan2.2 5B\\\\\\LTX-2.3 22B\\LTX-2.3 22B\\\\\end{tabular}}%
\ifdefined\suppepegwC\else\newsavebox{\suppepegwC}\fi\sbox{\suppepegwC}{\begin{tabular}{@{}c@{}}$r$\\--\\--\\--\\--\\--\\0\\8\\16\\0\\8\\16\\--\\0\\8\\16\end{tabular}}%
\ifdefined\suppepegwD\else\newsavebox{\suppepegwD}\fi\sbox{\suppepegwD}{\begin{tabular}{@{}c@{}}Best of\\five $\downarrow$\\8.6\\7.0\\9.9\\6.4\\8.6\\\underline{5.8}\\--\\--\\\textbf{5.7}\\--\\--\\8.7\\\textbf{5.7}\\--\\--\end{tabular}}%
\ifdefined\suppepegwE\else\newsavebox{\suppepegwE}\fi\sbox{\suppepegwE}{\begin{tabular}{@{}c@{}}Single\\nearest $\downarrow$\\10.1\\8.9\\11.3\\8.2\\10.3\\\underline{7.8}\\--\\--\\7.9\\--\\--\\10.6\\\textbf{7.4}\\--\\--\end{tabular}}%
\ifdefined\suppepegwF\else\newsavebox{\suppepegwF}\fi\sbox{\suppepegwF}{\begin{tabular}{@{}c@{}}Best of\\five $\downarrow$\\6.3\\10.7\\10.2\\4.9\\23.9\\\underline{2.5}\\4.1\\6.8\\\textbf{2.3}\\4.2\\5.8\\34.2\\3.2\\5.3\\8.2\end{tabular}}%
\ifdefined\suppepegwG\else\newsavebox{\suppepegwG}\fi\sbox{\suppepegwG}{\begin{tabular}{@{}c@{}}Single\\nearest $\downarrow$\\7.7\\12.6\\11.8\\6.2\\26.7\\\underline{3.7}\\5.2\\8.1\\\textbf{3.5}\\5.3\\7.0\\37.2\\4.5\\6.4\\9.3\end{tabular}}%
\begin{tabular}{llc|cc|cc}
\toprule
 & & & \multicolumn{2}{c|}{Reconstruction} & \multicolumn{2}{c}{Counterfactual} \\
Method & \begin{tabular}[b]{@{}l@{}}Foundation\\model\end{tabular} & $r$ & \begin{tabular}[b]{@{}c@{}}Best of\\five $\downarrow$\end{tabular} & \begin{tabular}[b]{@{}c@{}}Single\\nearest $\downarrow$\end{tabular} & \begin{tabular}[b]{@{}c@{}}Best of\\five $\downarrow$\end{tabular} & \begin{tabular}[b]{@{}c@{}}Single\\nearest $\downarrow$\end{tabular} \\
\midrule
\multicolumn{7}{l}{\textit{IT2V (no audio input)}} \\
ATI & Wan2.1 14B & -- & 8.6 & 10.1 & 6.3 & 7.7 \\
FlexTraj & Wan2.2 5B & -- & 7.0 & 8.9 & 10.7 & 12.6 \\
Wan-Move & Wan2.1 14B & -- & 9.9 & 11.3 & 10.2 & 11.8 \\
GWTT & Wan2.2 14B & -- & 6.4 & 8.2 & 4.9 & 6.2 \\
AVControl & LTX-2.3 22B & -- & 8.6 & 10.3 & 23.9 & 26.7 \\
\graycell{\suppepegwA}{l}{Ours (LTX)} & \graycell{\suppepegwB}{l}{LTX-2.3 22B} & \graycell{\suppepegwC}{c}{0} & \graycell{\suppepegwD}{c}{\underline{5.8}} & \graycell{\suppepegwE}{c}{\underline{7.8}} & \graycell{\suppepegwF}{c}{\underline{2.5}} & \graycell{\suppepegwG}{c}{\underline{3.7}} \\
\graycell{\suppepegwA}{l}{} & \graycell{\suppepegwB}{l}{} & \graycell{\suppepegwC}{c}{8} & \graycell{\suppepegwD}{c}{--} & \graycell{\suppepegwE}{c}{--} & \graycell{\suppepegwF}{c}{4.1} & \graycell{\suppepegwG}{c}{5.2} \\
\graycell{\suppepegwA}{l}{} & \graycell{\suppepegwB}{l}{} & \graycell{\suppepegwC}{c}{16} & \graycell{\suppepegwD}{c}{--} & \graycell{\suppepegwE}{c}{--} & \graycell{\suppepegwF}{c}{6.8} & \graycell{\suppepegwG}{c}{8.1} \\
\graycell{\suppepegwA}{l}{Ours (Wan)} & \graycell{\suppepegwB}{l}{Wan2.2 5B} & \graycell{\suppepegwC}{c}{0} & \graycell{\suppepegwD}{c}{\textbf{5.7}} & \graycell{\suppepegwE}{c}{7.9} & \graycell{\suppepegwF}{c}{\textbf{2.3}} & \graycell{\suppepegwG}{c}{\textbf{3.5}} \\
\graycell{\suppepegwA}{l}{} & \graycell{\suppepegwB}{l}{} & \graycell{\suppepegwC}{c}{8} & \graycell{\suppepegwD}{c}{--} & \graycell{\suppepegwE}{c}{--} & \graycell{\suppepegwF}{c}{4.2} & \graycell{\suppepegwG}{c}{5.3} \\
\graycell{\suppepegwA}{l}{} & \graycell{\suppepegwB}{l}{} & \graycell{\suppepegwC}{c}{16} & \graycell{\suppepegwD}{c}{--} & \graycell{\suppepegwE}{c}{--} & \graycell{\suppepegwF}{c}{5.8} & \graycell{\suppepegwG}{c}{7.0} \\
\midrule
\multicolumn{7}{l}{\textit{IAT2V (audio-driven)}} \\
AVControl & LTX-2.3 22B & -- & 8.7 & 10.6 & 34.2 & 37.2 \\
\graycell{\suppepegwA}{l}{Ours (LTX)} & \graycell{\suppepegwB}{l}{LTX-2.3 22B} & \graycell{\suppepegwC}{c}{0} & \graycell{\suppepegwD}{c}{\textbf{5.7}} & \graycell{\suppepegwE}{c}{\textbf{7.4}} & \graycell{\suppepegwF}{c}{3.2} & \graycell{\suppepegwG}{c}{4.5} \\
\graycell{\suppepegwA}{l}{} & \graycell{\suppepegwB}{l}{} & \graycell{\suppepegwC}{c}{8} & \graycell{\suppepegwD}{c}{--} & \graycell{\suppepegwE}{c}{--} & \graycell{\suppepegwF}{c}{5.3} & \graycell{\suppepegwG}{c}{6.4} \\
\graycell{\suppepegwA}{l}{} & \graycell{\suppepegwB}{l}{} & \graycell{\suppepegwC}{c}{16} & \graycell{\suppepegwD}{c}{--} & \graycell{\suppepegwE}{c}{--} & \graycell{\suppepegwF}{c}{8.2} & \graycell{\suppepegwG}{c}{9.3} \\
\bottomrule
\end{tabular}}
\end{table}

\section{Metrics Caveats}
\label{appsec:metrics_caveats}

\paragraph{FID and FVD reward generations that ignore the control.}
FID and FVD measure distance to the real clips, which never perform the counterfactual edit.
On the translation tasks (T4--T7), which move the person and thus alter the framing, frames that ignore the control stay closer to the real clips and can score better than frames that follow it.
We test this on three models that often ignore the control: AVControl with and without audio, and our model without B\'ezier curve fitting (Gaussian smoothing instead) at $r=16$.
Comparing frames within each model keeps the generator, and thus its visual quality, fixed.

We label each generated frame as following or not, using the ACC@0.05 criterion on that frame alone.
A frame follows if more than 90\% of its tracked points lie within 5\% of the image diagonal of the commanded position.
We exclude the input frame, and frames whose commanded displacement is below that radius, since standing still would also count as following there.
Because FID and FVD depend on sample size, task, and position in the clip, we compare equal numbers of following and non-following frames for every task and time instant, and take the median over 200 draws.
For FVD, we use 16-frame windows that follow, or fail, over all their frames.

Following the control raises FID by 11.6 for AVControl without audio, by 13.0 with audio, and by 13.6 for w/o B\'ezier at $r=16$.
FVD rises by 70, 49, and 62 for the same three models (\cref{tab:supp_caveat}), and following scores worse in every one of the 200 draws for all three models and both metrics.
FID and FVD are therefore comparable only between models with similar adherence (\cref{sec:bench_metrics}).

\begin{table}[t]
\centering
\caption{FID and FVD of generated frames that follow or ignore the translation control (T4--T7), and their difference (median over draws of follow $-$ ignore; positive = following scores worse). FVD uses 16-frame windows. Equal numbers of following and non-following frames per task and time instant; median over 200 draws.}
\label{tab:supp_caveat}
\resizebox{\linewidth}{!}{%
\begin{tabular}{l|ccc|ccc}
\toprule
Model & FID follow & FID ignore & $\Delta$FID & FVD follow & FVD ignore & $\Delta$FVD \\
\midrule
AVControl (no audio) & 62.4 & 50.8 & +11.6 & 432.5 & 363.7 & +69.7 \\
AVControl (with audio) & 56.7 & 43.7 & +13.0 & 319.5 & 268.7 & +49.4 \\
w/o B\'ezier (Gaussian), r=16 & 61.4 & 47.8 & +13.6 & 402.4 & 340.4 & +61.9 \\
\bottomrule
\end{tabular}}
\end{table}

\section{Baseline Implementation Details}
\label{appsec:baselines}

We run every baseline from its official code and weights, following its released inference script as faithfully as we can.
All inference settings (sampler, number of steps, guidance scales, and noise schedule) are the defaults of the official release, and we change only the input pipeline so that each method receives our inputs in its own control format, with AVControl being the only exception.

AVControl's shipped inference script in the repository, which uses the distilled LTX weights, yields very poor control adherence.
This degraded performance is consistent with public comments from an engineer on the authors' team in the official repository (issue \#243) \cite{lightricks2026ltx2repo}, which suggest that the LoRA was trained on the full (dev) model, although the engineer states that it supports inference on both the full and the distilled model.

We thus run the LoRA on the full model with the shipped audio-to-video sampler of LTX-2.3 \cite{hacohen2026ltx2} (\cref{appsec:guidance}), which gives much better adherence (see \cref{tab:avcontrol_distilled_full}).
This change favours AVControl, as we report it in the setting in which it follows the control better.
In the setting without audio, it receives a silent audio track.
\Cref{tab:baseline_settings} summarizes the setup of each method.

\begin{table}[t]
\centering
\caption{AVControl on pose reconstruction (T3), 40 SSB clips (20 half-body, 20 full-body), scored over the full 4.67\,s span: the full model with the shipped audio-to-video sampler of LTX-2.3 (the setting used in all our tables) vs.\ the shipped distilled IC-LoRA pipeline, which runs at $896 \times 512$, the resolution it requires. Neither run receives the input speech: the distilled pipeline takes no audio input, and the full model is given a silent audio track. FID and FVD are computed on these 40 clips and are not comparable with the 100-clip tables.}
\label{tab:avcontrol_distilled_full}
\resizebox{\linewidth}{!}{%
\setlength{\tabcolsep}{3pt}\renewcommand{\arraystretch}{0.9}%
\begin{tabular}{lccc|cc}
\toprule
AVControl inference & EPE $\downarrow$ & \begin{tabular}[b]{@{}c@{}}ACC $\uparrow$\\@0.01\end{tabular} & \begin{tabular}[b]{@{}c@{}}ACC $\uparrow$\\@0.05\end{tabular} & FVD $\downarrow$ & FID $\downarrow$ \\
\midrule
Full model, LTX-2.3 sampler & \textbf{8.3} & \textbf{0.719} & \textbf{0.976} & \textbf{218.1} & \textbf{39.4} \\
Distilled model, shipped pipeline & 16.9 & 0.492 & 0.936 & 294.4 & 46.5 \\
\bottomrule
\end{tabular}}
\end{table}

\begin{table}[t]
\centering
\small
\caption{Baseline setup. Native window: frames the model generates in one pass, at its native frame rate. Windows: passes needed to cover the 4.67\,s SSB span, and the frames kept from them.}
\label{tab:baseline_settings}
\resizebox{\linewidth}{!}{%
\begin{tabular}{@{}llllc@{}}
\toprule
Method & Resolution & Native window & Windows (frames kept) & Inference \\
\midrule
ATI & $832 \times 480$ & 81 @ 16\,fps & 1 (76) & default \\
Wan-Move & $832 \times 480$ & 81 @ 16\,fps & 1 (76) & default \\
GWTT & $832 \times 480$ & 49 (no fps input) & 2 (97) & default \\
FlexTraj & $832 \times 480$ & 49 @ 24\,fps & 3 (113) & default \\
MagicMotion & $720 \times 480$ & 49 @ 8\,fps & 1 (38) & default \\
Wan-Animate & $832 \times 448$ & 77 @ 30\,fps & 2 (141) & default \\
Wan-S2V (pose) & $832 \times 448$ & 80 @ 16\,fps & 1 (76) & default \\
AVControl & $832 \times 448$ & 113 @ 24\,fps & 1 (113) & LTX-2.3 sampler \\
\bottomrule
\end{tabular}}
\end{table}

\paragraph{Inputs.}
Every method receives the same first frame $C_{I}$ and the same trajectories $C_{Tr}$, rendered in its own control format at its own resolution; clips are cropped, not stretched, to each method's aspect ratio.
The four background anchors (\cref{appsec:bench_details}) are included for every trajectory-conditioned method.
For dense reconstruction (T1), every method receives 200 trajectories, except ATI, which receives 40 (\cref{sec:baselines}).
The IT2V baselines are prompted with the clip's caption (as per their inference guides), while AVControl and our model use the fixed prompt shown in \cref{appsec:implementation_details}.

\paragraph{Task-specific models.}
The reconstruction tables (\cref{appsec:full-quantitative-results}) also include three task-specific models, each evaluated only on the task its input can express.
Wan-Animate \cite{cheng2025WanAnimateUnified} animates a reference image from a driving video: it takes a rendered body-pose skeleton and crops of the driving face, but no audio, so it is listed under IT2V.
Its face crops are taken from the ground-truth clip, which also gives it the recorded facial expression and head pose.
Wan-S2V \cite{gao2025wans2v} is a speech-to-video model that optionally takes a rendered pose video; we use it with pose and list it under IAT2V only because it also takes audio.
Both are driven by a skeleton rendered from the pose keypoints rather than by point trajectories, so we run them only on pose reconstruction (T3).
The other tasks provide scene trajectories (T1), a few points (T2, T4--T7), or head-mesh vertices (T8--T11), from which a full skeleton would have to be invented.
MagicMotion \cite{li2025magicmotion} is conditioned on a bounding box, which we translate and scale with the commanded person points, and is run on sparse reconstruction (T2) only.

\paragraph{Clip length.}
SSB scores a span of 4.67\,s (113 frames at 24\,fps).
Each method runs at its native frame rate, since stretching one window over the span would ask for motion at a speed the method was not trained on.
Methods whose native window covers the span generate once and keep the frames inside it; methods at a lower frame rate are scored on their own frames over the same span.
GWTT, FlexTraj, and Wan-Animate have shorter native windows and generate consecutive windows instead.
GWTT has no frame-rate input, so we use two 49-frame windows that share one frame (97 frames, 20.6\,fps).
FlexTraj generates exactly 49 frames at 24\,fps, so windows that share a single frame cannot tile the 113-frame span: two cover only 97 frames, and three overshoot it by 32.
We therefore space three windows evenly, starting at frames 0, 32, and 64, so that the last one ends on the final frame, and each later window replaces the frames it overlaps.
Wan-Animate uses two windows covering frames 0--70 and 71--140 at 30\,fps.
Both of our models and AVControl generate the full span in one pass.

\paragraph{Seams.}
The first window starts from the real first frame, and each later window from the generated frame at its first index, with the trajectory continuing across the seam.
FlexTraj uses this frame as its first-frame condition, and GWTT as a second reference image alongside the real first frame.
No method therefore sees a real frame other than the first, except Wan-Animate, whose input includes face crops of the real clip.
Restarting from the real frame instead would snap the subject back to its recorded position in a counterfactual task: on head rotation, GWTT's mean absolute pixel change across the seam is 26.4/255 when restarted and 2.0/255 when chained.
In reconstruction, it would also reset the accumulated drift, an advantage that single-window methods, including ours, do not receive.

\paragraph{Fair window.}
We score all tasks over the full span, since speech typically lasts longer than 2\,s.
As a check, we also score the first 2\,s, the shortest native window among the baselines (FlexTraj's 49 frames at 24\,fps).
As FlexTraj's tiling starts its second window at 1.33\,s, its fair-window reconstruction uses a separate run of its first window only, while its counterfactual results keep the chained tiling.
All metrics are recomputed on the truncated videos, which hold 49 frames (ours, AVControl, FlexTraj), 42 (GWTT), or 33 (ATI, Wan-Move), so fair-window FID, FVD, and lip sync are not comparable to full-span values.
Our conclusions are unchanged on the fair window (\cref{tab:supp_recon_2s,tab:supp_cf_2s}).
Our models at $r = 0$ remain the most adherent, AVControl still loses adherence once audio is added (EPE 15.3 to 20.1), and increasing the radius still trades adherence for lower FVD and FID.
With audio, our model at $r = 8$ again has the best lip sync (Sync-C 4.450 vs.\ 4.331 for AVControl).
The adherence ranking matches the full span (\cref{tab:recon_fair,tab:counterfactual}) except for two neighbouring pairs: AVControl and ATI in reconstruction, and FlexTraj and Wan-Move on EPE in counterfactual control.

\begin{table}[t]
\centering
\caption{Reconstruction results over the first 2\,s (fair window), aggregated over dense, sparse, and pose control. Ours is evaluated at tube radius $r=0$\,px. (\textbf{Best}, \underline{second best}).}
\label{tab:supp_recon_2s}
\resizebox{\linewidth}{!}{%
\setlength{\fboxsep}{0pt}%
\setlength{\tabcolsep}{3pt}\renewcommand{\arraystretch}{0.9}%
\providecommand{\graycell}[3]{\hspace{-\tabcolsep}\colorbox{gray!15}{\hspace{\tabcolsep}\makebox[\wd#1][#2]{\vrule height 0.9\ht\strutbox depth 0.9\dp\strutbox width 0pt #3}\hspace{\tabcolsep}}\hspace{-\tabcolsep}}%
\ifdefined\supprecontwosgwA\else\newsavebox{\supprecontwosgwA}\fi\sbox{\supprecontwosgwA}{\begin{tabular}{@{}l@{}}Method\\ATI\\FlexTraj\\Wan-Move\\GWTT\\AVControl\\Ours (LTX)\\Ours (Wan)\\AVControl\\Ours (LTX)\end{tabular}}%
\ifdefined\supprecontwosgwB\else\newsavebox{\supprecontwosgwB}\fi\sbox{\supprecontwosgwB}{\begin{tabular}{@{}l@{}}Foundation\\model\\Wan2.1 14B\\Wan2.2 5B\\Wan2.1 14B\\Wan2.2 14B\\LTX-2.3 22B\\LTX-2.3 22B\\Wan2.2 5B\\LTX-2.3 22B\\LTX-2.3 22B\end{tabular}}%
\ifdefined\supprecontwosgwC\else\newsavebox{\supprecontwosgwC}\fi\sbox{\supprecontwosgwC}{\begin{tabular}{@{}c@{}}EPE $\downarrow$\\7.8\\5.7\\8.9\\5.2\\7.1\\\underline{4.8}\\\textbf{4.7}\\7.3\\4.9\end{tabular}}%
\ifdefined\supprecontwosgwD\else\newsavebox{\supprecontwosgwD}\fi\sbox{\supprecontwosgwD}{\begin{tabular}{@{}c@{}}ACC $\uparrow$\\@0.01\\0.793\\0.862\\0.731\\\underline{0.878}\\0.803\\\underline{0.878}\\\textbf{0.886}\\0.792\\0.875\end{tabular}}%
\ifdefined\supprecontwosgwE\else\newsavebox{\supprecontwosgwE}\fi\sbox{\supprecontwosgwE}{\begin{tabular}{@{}c@{}}ACC $\uparrow$\\@0.05\\0.976\\\textbf{0.979}\\0.977\\\underline{0.978}\\0.977\\\textbf{0.979}\\\textbf{0.979}\\0.976\\\textbf{0.979}\end{tabular}}%
\ifdefined\supprecontwosgwF\else\newsavebox{\supprecontwosgwF}\fi\sbox{\supprecontwosgwF}{\begin{tabular}{@{}c@{}}FVD $\downarrow$\\229.7\\153.1\\195.7\\150.7\\151.7\\130.0\\166.0\\\underline{129.5}\\\textbf{116.6}\end{tabular}}%
\ifdefined\supprecontwosgwG\else\newsavebox{\supprecontwosgwG}\fi\sbox{\supprecontwosgwG}{\begin{tabular}{@{}c@{}}FID $\downarrow$\\31.7\\31.2\\32.3\\\textbf{25.2}\\36.7\\30.2\\31.2\\34.5\\\underline{28.3}\end{tabular}}%
\ifdefined\supprecontwosgwH\else\newsavebox{\supprecontwosgwH}\fi\sbox{\supprecontwosgwH}{\begin{tabular}{@{}c@{}}Sync-C $\uparrow$\\--\\--\\--\\--\\--\\--\\--\\\textbf{4.455}\\\underline{4.379}\end{tabular}}%
\ifdefined\supprecontwosgwI\else\newsavebox{\supprecontwosgwI}\fi\sbox{\supprecontwosgwI}{\begin{tabular}{@{}c@{}}Sync-D $\downarrow$\\--\\--\\--\\--\\--\\--\\--\\\textbf{8.879}\\\underline{8.926}\end{tabular}}%
\begin{tabular}{llccc|cc|cc}
\toprule
Method & \begin{tabular}[b]{@{}l@{}}Foundation\\model\end{tabular} & EPE $\downarrow$ & \begin{tabular}[b]{@{}c@{}}ACC $\uparrow$\\@0.01\end{tabular} & \begin{tabular}[b]{@{}c@{}}ACC $\uparrow$\\@0.05\end{tabular} & FVD $\downarrow$ & FID $\downarrow$ & Sync-C $\uparrow$ & Sync-D $\downarrow$ \\
\midrule
\multicolumn{9}{l}{\textit{IT2V (no audio input)}} \\
ATI & Wan2.1 14B & 7.8 & 0.793 & 0.976 & 229.7 & 31.7 & -- & -- \\
FlexTraj & Wan2.2 5B & 5.7 & 0.862 & \textbf{0.979} & 153.1 & 31.2 & -- & -- \\
Wan-Move & Wan2.1 14B & 8.9 & 0.731 & 0.977 & 195.7 & 32.3 & -- & -- \\
GWTT & Wan2.2 14B & 5.2 & \underline{0.878} & \underline{0.978} & 150.7 & \textbf{25.2} & -- & -- \\
AVControl & LTX-2.3 22B & 7.1 & 0.803 & 0.977 & 151.7 & 36.7 & -- & -- \\
\graycell{\supprecontwosgwA}{l}{Ours (LTX)} & \graycell{\supprecontwosgwB}{l}{LTX-2.3 22B} & \graycell{\supprecontwosgwC}{c}{\underline{4.8}} & \graycell{\supprecontwosgwD}{c}{\underline{0.878}} & \graycell{\supprecontwosgwE}{c}{\textbf{0.979}} & \graycell{\supprecontwosgwF}{c}{130.0} & \graycell{\supprecontwosgwG}{c}{30.2} & \graycell{\supprecontwosgwH}{c}{--} & \graycell{\supprecontwosgwI}{c}{--} \\
\graycell{\supprecontwosgwA}{l}{Ours (Wan)} & \graycell{\supprecontwosgwB}{l}{Wan2.2 5B} & \graycell{\supprecontwosgwC}{c}{\textbf{4.7}} & \graycell{\supprecontwosgwD}{c}{\textbf{0.886}} & \graycell{\supprecontwosgwE}{c}{\textbf{0.979}} & \graycell{\supprecontwosgwF}{c}{166.0} & \graycell{\supprecontwosgwG}{c}{31.2} & \graycell{\supprecontwosgwH}{c}{--} & \graycell{\supprecontwosgwI}{c}{--} \\
\midrule
\multicolumn{9}{l}{\textit{IAT2V (audio-driven)}} \\
AVControl & LTX-2.3 22B & 7.3 & 0.792 & 0.976 & \underline{129.5} & 34.5 & \textbf{4.455} & \textbf{8.879} \\
\graycell{\supprecontwosgwA}{l}{Ours (LTX)} & \graycell{\supprecontwosgwB}{l}{LTX-2.3 22B} & \graycell{\supprecontwosgwC}{c}{4.9} & \graycell{\supprecontwosgwD}{c}{0.875} & \graycell{\supprecontwosgwE}{c}{\textbf{0.979}} & \graycell{\supprecontwosgwF}{c}{\textbf{116.6}} & \graycell{\supprecontwosgwG}{c}{\underline{28.3}} & \graycell{\supprecontwosgwH}{c}{\underline{4.379}} & \graycell{\supprecontwosgwI}{c}{\underline{8.926}} \\
\bottomrule
\end{tabular}}
\end{table}

\begin{table}[t]
\centering
\caption{Counterfactual control over the first 2\,s, aggregated over 8 tasks as in \cref{tab:counterfactual}. Adherence, FVD, FID and lip sync are recomputed on the truncated videos. (\textbf{Best}, \underline{second best}).}
\label{tab:supp_cf_2s}
\resizebox{\linewidth}{!}{%
\setlength{\fboxsep}{0pt}%
\setlength{\tabcolsep}{3pt}\renewcommand{\arraystretch}{0.9}%
\providecommand{\graycell}[3]{\hspace{-\tabcolsep}\colorbox{gray!15}{\hspace{\tabcolsep}\makebox[\wd#1][#2]{\vrule height 0.9\ht\strutbox depth 0.9\dp\strutbox width 0pt #3}\hspace{\tabcolsep}}\hspace{-\tabcolsep}}%
\ifdefined\suppcftwosgwA\else\newsavebox{\suppcftwosgwA}\fi\sbox{\suppcftwosgwA}{\begin{tabular}{@{}l@{}}Method\\ATI\\FlexTraj\\Wan-Move\\GWTT\\AVControl\\Ours (LTX)\\\\\\Ours (Wan)\\\\\\AVControl\\Ours (LTX)\\\\\end{tabular}}%
\ifdefined\suppcftwosgwB\else\newsavebox{\suppcftwosgwB}\fi\sbox{\suppcftwosgwB}{\begin{tabular}{@{}l@{}}Foundation\\model\\Wan2.1 14B\\Wan2.2 5B\\Wan2.1 14B\\Wan2.2 14B\\LTX-2.3 22B\\LTX-2.3 22B\\\\\\Wan2.2 5B\\\\\\LTX-2.3 22B\\LTX-2.3 22B\\\\\end{tabular}}%
\ifdefined\suppcftwosgwC\else\newsavebox{\suppcftwosgwC}\fi\sbox{\suppcftwosgwC}{\begin{tabular}{@{}c@{}}$r$\\--\\--\\--\\--\\--\\0\\8\\16\\0\\8\\16\\--\\0\\8\\16\end{tabular}}%
\ifdefined\suppcftwosgwD\else\newsavebox{\suppcftwosgwD}\fi\sbox{\suppcftwosgwD}{\begin{tabular}{@{}c@{}}EPE $\downarrow$\\5.1\\6.4\\9.6\\2.5\\15.3\\\underline{1.9}\\3.7\\6.5\\\textbf{1.7}\\3.5\\5.2\\20.1\\2.2\\4.2\\7.3\end{tabular}}%
\ifdefined\suppcftwosgwE\else\newsavebox{\suppcftwosgwE}\fi\sbox{\suppcftwosgwE}{\begin{tabular}{@{}c@{}}ACC $\uparrow$\\@0.01\\0.842\\0.836\\0.619\\0.939\\0.612\\\underline{0.942}\\0.921\\0.783\\\textbf{0.951}\\0.935\\0.861\\0.488\\0.939\\0.913\\0.762\end{tabular}}%
\ifdefined\suppcftwosgwF\else\newsavebox{\suppcftwosgwF}\fi\sbox{\suppcftwosgwF}{\begin{tabular}{@{}c@{}}ACC $\uparrow$\\@0.05\\0.996\\0.976\\0.989\\0.995\\0.921\\\underline{0.998}\\\underline{0.998}\\0.996\\\textbf{0.999}\\\underline{0.998}\\\underline{0.998}\\0.881\\0.997\\0.996\\0.993\end{tabular}}%
\ifdefined\suppcftwosgwG\else\newsavebox{\suppcftwosgwG}\fi\sbox{\suppcftwosgwG}{\begin{tabular}{@{}c@{}}FVD $\downarrow$\\357.6\\211.1\\307.0\\298.6\\229.3\\260.5\\226.6\\225.9\\296.8\\265.6\\259.0\\\textbf{176.3}\\210.0\\190.8\\\underline{188.8}\end{tabular}}%
\ifdefined\suppcftwosgwH\else\newsavebox{\suppcftwosgwH}\fi\sbox{\suppcftwosgwH}{\begin{tabular}{@{}c@{}}FID $\downarrow$\\46.4\\42.3\\45.5\\\underline{41.2}\\47.5\\44.5\\44.0\\43.9\\45.9\\45.0\\44.5\\43.1\\42.6\\41.4\\\textbf{40.7}\end{tabular}}%
\ifdefined\suppcftwosgwI\else\newsavebox{\suppcftwosgwI}\fi\sbox{\suppcftwosgwI}{\begin{tabular}{@{}c@{}}Sync-C $\uparrow$\\--\\--\\--\\--\\--\\--\\--\\--\\--\\--\\--\\4.331\\4.063\\\textbf{4.450}\\\underline{4.360}\end{tabular}}%
\ifdefined\suppcftwosgwJ\else\newsavebox{\suppcftwosgwJ}\fi\sbox{\suppcftwosgwJ}{\begin{tabular}{@{}c@{}}Sync-D $\downarrow$\\--\\--\\--\\--\\--\\--\\--\\--\\--\\--\\--\\8.977\\9.383\\\textbf{8.901}\\\underline{8.918}\end{tabular}}%
\begin{tabular}{llc|ccc|cc|cc}
\toprule
Method & \begin{tabular}[b]{@{}l@{}}Foundation\\model\end{tabular} & $r$ & EPE $\downarrow$ & \begin{tabular}[b]{@{}c@{}}ACC $\uparrow$\\@0.01\end{tabular} & \begin{tabular}[b]{@{}c@{}}ACC $\uparrow$\\@0.05\end{tabular} & FVD $\downarrow$ & FID $\downarrow$ & Sync-C $\uparrow$ & Sync-D $\downarrow$ \\
\midrule
\multicolumn{10}{l}{\textit{IT2V (no audio input)}} \\
ATI & Wan2.1 14B & -- & 5.1 & 0.842 & 0.996 & 357.6 & 46.4 & -- & -- \\
FlexTraj & Wan2.2 5B & -- & 6.4 & 0.836 & 0.976 & 211.1 & 42.3 & -- & -- \\
Wan-Move & Wan2.1 14B & -- & 9.6 & 0.619 & 0.989 & 307.0 & 45.5 & -- & -- \\
GWTT & Wan2.2 14B & -- & 2.5 & 0.939 & 0.995 & 298.6 & \underline{41.2} & -- & -- \\
AVControl & LTX-2.3 22B & -- & 15.3 & 0.612 & 0.921 & 229.3 & 47.5 & -- & -- \\
\graycell{\suppcftwosgwA}{l}{Ours (LTX)} & \graycell{\suppcftwosgwB}{l}{LTX-2.3 22B} & \graycell{\suppcftwosgwC}{c}{0} & \graycell{\suppcftwosgwD}{c}{\underline{1.9}} & \graycell{\suppcftwosgwE}{c}{\underline{0.942}} & \graycell{\suppcftwosgwF}{c}{\underline{0.998}} & \graycell{\suppcftwosgwG}{c}{260.5} & \graycell{\suppcftwosgwH}{c}{44.5} & \graycell{\suppcftwosgwI}{c}{--} & \graycell{\suppcftwosgwJ}{c}{--} \\
\graycell{\suppcftwosgwA}{l}{} & \graycell{\suppcftwosgwB}{l}{} & \graycell{\suppcftwosgwC}{c}{8} & \graycell{\suppcftwosgwD}{c}{3.7} & \graycell{\suppcftwosgwE}{c}{0.921} & \graycell{\suppcftwosgwF}{c}{\underline{0.998}} & \graycell{\suppcftwosgwG}{c}{226.6} & \graycell{\suppcftwosgwH}{c}{44.0} & \graycell{\suppcftwosgwI}{c}{--} & \graycell{\suppcftwosgwJ}{c}{--} \\
\graycell{\suppcftwosgwA}{l}{} & \graycell{\suppcftwosgwB}{l}{} & \graycell{\suppcftwosgwC}{c}{16} & \graycell{\suppcftwosgwD}{c}{6.5} & \graycell{\suppcftwosgwE}{c}{0.783} & \graycell{\suppcftwosgwF}{c}{0.996} & \graycell{\suppcftwosgwG}{c}{225.9} & \graycell{\suppcftwosgwH}{c}{43.9} & \graycell{\suppcftwosgwI}{c}{--} & \graycell{\suppcftwosgwJ}{c}{--} \\
\graycell{\suppcftwosgwA}{l}{Ours (Wan)} & \graycell{\suppcftwosgwB}{l}{Wan2.2 5B} & \graycell{\suppcftwosgwC}{c}{0} & \graycell{\suppcftwosgwD}{c}{\textbf{1.7}} & \graycell{\suppcftwosgwE}{c}{\textbf{0.951}} & \graycell{\suppcftwosgwF}{c}{\textbf{0.999}} & \graycell{\suppcftwosgwG}{c}{296.8} & \graycell{\suppcftwosgwH}{c}{45.9} & \graycell{\suppcftwosgwI}{c}{--} & \graycell{\suppcftwosgwJ}{c}{--} \\
\graycell{\suppcftwosgwA}{l}{} & \graycell{\suppcftwosgwB}{l}{} & \graycell{\suppcftwosgwC}{c}{8} & \graycell{\suppcftwosgwD}{c}{3.5} & \graycell{\suppcftwosgwE}{c}{0.935} & \graycell{\suppcftwosgwF}{c}{\underline{0.998}} & \graycell{\suppcftwosgwG}{c}{265.6} & \graycell{\suppcftwosgwH}{c}{45.0} & \graycell{\suppcftwosgwI}{c}{--} & \graycell{\suppcftwosgwJ}{c}{--} \\
\graycell{\suppcftwosgwA}{l}{} & \graycell{\suppcftwosgwB}{l}{} & \graycell{\suppcftwosgwC}{c}{16} & \graycell{\suppcftwosgwD}{c}{5.2} & \graycell{\suppcftwosgwE}{c}{0.861} & \graycell{\suppcftwosgwF}{c}{\underline{0.998}} & \graycell{\suppcftwosgwG}{c}{259.0} & \graycell{\suppcftwosgwH}{c}{44.5} & \graycell{\suppcftwosgwI}{c}{--} & \graycell{\suppcftwosgwJ}{c}{--} \\
\midrule
\multicolumn{10}{l}{\textit{IAT2V (audio-driven)}} \\
AVControl & LTX-2.3 22B & -- & 20.1 & 0.488 & 0.881 & \textbf{176.3} & 43.1 & 4.331 & 8.977 \\
\graycell{\suppcftwosgwA}{l}{Ours (LTX)} & \graycell{\suppcftwosgwB}{l}{LTX-2.3 22B} & \graycell{\suppcftwosgwC}{c}{0} & \graycell{\suppcftwosgwD}{c}{2.2} & \graycell{\suppcftwosgwE}{c}{0.939} & \graycell{\suppcftwosgwF}{c}{0.997} & \graycell{\suppcftwosgwG}{c}{210.0} & \graycell{\suppcftwosgwH}{c}{42.6} & \graycell{\suppcftwosgwI}{c}{4.063} & \graycell{\suppcftwosgwJ}{c}{9.383} \\
\graycell{\suppcftwosgwA}{l}{} & \graycell{\suppcftwosgwB}{l}{} & \graycell{\suppcftwosgwC}{c}{8} & \graycell{\suppcftwosgwD}{c}{4.2} & \graycell{\suppcftwosgwE}{c}{0.913} & \graycell{\suppcftwosgwF}{c}{0.996} & \graycell{\suppcftwosgwG}{c}{190.8} & \graycell{\suppcftwosgwH}{c}{41.4} & \graycell{\suppcftwosgwI}{c}{\textbf{4.450}} & \graycell{\suppcftwosgwJ}{c}{\textbf{8.901}} \\
\graycell{\suppcftwosgwA}{l}{} & \graycell{\suppcftwosgwB}{l}{} & \graycell{\suppcftwosgwC}{c}{16} & \graycell{\suppcftwosgwD}{c}{7.3} & \graycell{\suppcftwosgwE}{c}{0.762} & \graycell{\suppcftwosgwF}{c}{0.993} & \graycell{\suppcftwosgwG}{c}{\underline{188.8}} & \graycell{\suppcftwosgwH}{c}{\textbf{40.7}} & \graycell{\suppcftwosgwI}{c}{\underline{4.360}} & \graycell{\suppcftwosgwJ}{c}{\underline{8.918}} \\
\bottomrule
\end{tabular}}
\end{table}

\section{Full Quantitative Results}
\label{appsec:full-quantitative-results}

We report every SSB task separately: reconstruction for each control type, scored over the full span as in \cref{tab:recon_fair} (\cref{tab:supp_recon_dense_full,tab:supp_recon_sparse_full,tab:supp_recon_pose_full}), and counterfactual control for each level and motion type (\cref{tab:supp_cf_L1-TR,tab:supp_cf_L2-TR,tab:supp_cf_L3-TR,tab:supp_cf_L4-TR,tab:supp_cf_L1-RO,tab:supp_cf_L2-RO,tab:supp_cf_L3-RO,tab:supp_cf_L4-RO}), scored over the full clip as in \cref{tab:counterfactual}.
The aggregated tables (\cref{tab:recon_fair,tab:counterfactual}) are the equal-weight means of these tables.

The reconstruction tables also include three task-specific models, each on the one task its input can express (\cref{appsec:baselines}).

\begin{table*}[t]
\centering
\caption{Reconstruction results with dense control (T1), over the full span as in \cref{tab:recon_fair}. Ours is evaluated at tube radius $r=0$\,px. Every method receives 200 trajectories, except ATI, which receives 40 (\cref{appsec:baselines}). (\textbf{Best}, \underline{second best}).}
\label{tab:supp_recon_dense_full}
\resizebox{\textwidth}{!}{%
\setlength{\fboxsep}{0pt}%
\providecommand{\graycell}[3]{\hspace{-\tabcolsep}\colorbox{gray!15}{\hspace{\tabcolsep}\makebox[\wd#1][#2]{\strut #3}\hspace{\tabcolsep}}\hspace{-\tabcolsep}}%
\ifdefined\tabsuppreconfulldensegwA\else\newsavebox{\tabsuppreconfulldensegwA}\fi\sbox{\tabsuppreconfulldensegwA}{\begin{tabular}{@{}l@{}}Method\\ATI\\FlexTraj\\Wan-Move\\GWTT\\AVControl\\Ours (LTX)\\Ours (Wan)\\AVControl\\Ours (LTX)\end{tabular}}%
\ifdefined\tabsuppreconfulldensegwB\else\newsavebox{\tabsuppreconfulldensegwB}\fi\sbox{\tabsuppreconfulldensegwB}{\begin{tabular}{@{}l@{}}Foundation model\\Wan2.1-I2V-14B\\Wan2.2-TI2V-5B\\Wan2.1-I2V-14B\\Wan2.2-T2V-A14B\\LTX-2.3 (22B)\\LTX-2.3 (22B)\\Wan2.2-TI2V-5B\\LTX-2.3 (22B)\\LTX-2.3 (22B)\end{tabular}}%
\ifdefined\tabsuppreconfulldensegwC\else\newsavebox{\tabsuppreconfulldensegwC}\fi\sbox{\tabsuppreconfulldensegwC}{\begin{tabular}{@{}c@{}}EPE $\downarrow$\\11.6\\9.7\\11.3\\10.7\\11.9\\\underline{9.6}\\10.3\\11.4\\\textbf{9.3}\end{tabular}}%
\ifdefined\tabsuppreconfulldensegwD\else\newsavebox{\tabsuppreconfulldensegwD}\fi\sbox{\tabsuppreconfulldensegwD}{\begin{tabular}{@{}c@{}}ACC@0.01 $\uparrow$\\0.668\\0.702\\0.659\\0.708\\0.634\\\underline{0.714}\\0.713\\0.636\\\textbf{0.717}\end{tabular}}%
\ifdefined\tabsuppreconfulldensegwE\else\newsavebox{\tabsuppreconfulldensegwE}\fi\sbox{\tabsuppreconfulldensegwE}{\begin{tabular}{@{}c@{}}ACC@0.05 $\uparrow$\\0.950\\\textbf{0.955}\\0.949\\0.943\\0.944\\0.950\\0.942\\\underline{0.952}\\\underline{0.952}\end{tabular}}%
\ifdefined\tabsuppreconfulldensegwF\else\newsavebox{\tabsuppreconfulldensegwF}\fi\sbox{\tabsuppreconfulldensegwF}{\begin{tabular}{@{}c@{}}FVD $\downarrow$\\163.3\\119.4\\115.0\\114.0\\161.9\\\underline{99.1}\\134.5\\132.8\\\textbf{90.1}\end{tabular}}%
\ifdefined\tabsuppreconfulldensegwG\else\newsavebox{\tabsuppreconfulldensegwG}\fi\sbox{\tabsuppreconfulldensegwG}{\begin{tabular}{@{}c@{}}FID $\downarrow$\\27.8\\30.0\\23.5\\\textbf{21.8}\\32.3\\24.4\\29.5\\30.4\\\underline{22.9}\end{tabular}}%
\ifdefined\tabsuppreconfulldensegwH\else\newsavebox{\tabsuppreconfulldensegwH}\fi\sbox{\tabsuppreconfulldensegwH}{\begin{tabular}{@{}c@{}}Sync-C $\uparrow$\\--\\--\\--\\--\\--\\--\\--\\\textbf{4.971}\\\underline{4.794}\end{tabular}}%
\ifdefined\tabsuppreconfulldensegwI\else\newsavebox{\tabsuppreconfulldensegwI}\fi\sbox{\tabsuppreconfulldensegwI}{\begin{tabular}{@{}c@{}}Sync-D $\downarrow$\\--\\--\\--\\--\\--\\--\\--\\\textbf{9.005}\\\underline{9.126}\end{tabular}}%
\begin{tabular}{llccc|cc|cc}
\toprule
Method & Foundation model & EPE $\downarrow$ & ACC@0.01 $\uparrow$ & ACC@0.05 $\uparrow$ & FVD $\downarrow$ & FID $\downarrow$ & Sync-C $\uparrow$ & Sync-D $\downarrow$ \\
\midrule
\multicolumn{9}{l}{\textit{IT2V (no audio input)}} \\
ATI & Wan2.1-I2V-14B & 11.6 & 0.668 & 0.950 & 163.3 & 27.8 & -- & -- \\
FlexTraj & Wan2.2-TI2V-5B & 9.7 & 0.702 & \textbf{0.955} & 119.4 & 30.0 & -- & -- \\
Wan-Move & Wan2.1-I2V-14B & 11.3 & 0.659 & 0.949 & 115.0 & 23.5 & -- & -- \\
GWTT & Wan2.2-T2V-A14B & 10.7 & 0.708 & 0.943 & 114.0 & \textbf{21.8} & -- & -- \\
AVControl & LTX-2.3 (22B) & 11.9 & 0.634 & 0.944 & 161.9 & 32.3 & -- & -- \\
\graycell{\tabsuppreconfulldensegwA}{l}{Ours (LTX)} & \graycell{\tabsuppreconfulldensegwB}{l}{LTX-2.3 (22B)} & \graycell{\tabsuppreconfulldensegwC}{c}{\underline{9.6}} & \graycell{\tabsuppreconfulldensegwD}{c}{\underline{0.714}} & \graycell{\tabsuppreconfulldensegwE}{c}{0.950} & \graycell{\tabsuppreconfulldensegwF}{c}{\underline{99.1}} & \graycell{\tabsuppreconfulldensegwG}{c}{24.4} & \graycell{\tabsuppreconfulldensegwH}{c}{--} & \graycell{\tabsuppreconfulldensegwI}{c}{--} \\
\graycell{\tabsuppreconfulldensegwA}{l}{Ours (Wan)} & \graycell{\tabsuppreconfulldensegwB}{l}{Wan2.2-TI2V-5B} & \graycell{\tabsuppreconfulldensegwC}{c}{10.3} & \graycell{\tabsuppreconfulldensegwD}{c}{0.713} & \graycell{\tabsuppreconfulldensegwE}{c}{0.942} & \graycell{\tabsuppreconfulldensegwF}{c}{134.5} & \graycell{\tabsuppreconfulldensegwG}{c}{29.5} & \graycell{\tabsuppreconfulldensegwH}{c}{--} & \graycell{\tabsuppreconfulldensegwI}{c}{--} \\
\midrule
\multicolumn{9}{l}{\textit{IAT2V (audio-driven)}} \\
AVControl & LTX-2.3 (22B) & 11.4 & 0.636 & \underline{0.952} & 132.8 & 30.4 & \textbf{4.971} & \textbf{9.005} \\
\graycell{\tabsuppreconfulldensegwA}{l}{Ours (LTX)} & \graycell{\tabsuppreconfulldensegwB}{l}{LTX-2.3 (22B)} & \graycell{\tabsuppreconfulldensegwC}{c}{\textbf{9.3}} & \graycell{\tabsuppreconfulldensegwD}{c}{\textbf{0.717}} & \graycell{\tabsuppreconfulldensegwE}{c}{\underline{0.952}} & \graycell{\tabsuppreconfulldensegwF}{c}{\textbf{90.1}} & \graycell{\tabsuppreconfulldensegwG}{c}{\underline{22.9}} & \graycell{\tabsuppreconfulldensegwH}{c}{\underline{4.794}} & \graycell{\tabsuppreconfulldensegwI}{c}{\underline{9.126}} \\
\bottomrule
\end{tabular}}
\end{table*}

\begin{table*}[t]
\centering
\caption{Reconstruction results with sparse control (T2), over the full span as in \cref{tab:recon_fair}. Ours is evaluated at tube radius $r=0$\,px. MagicMotion is conditioned on a bounding box; its adherence metrics are not reported. (\textbf{Best}, \underline{second best}).}
\label{tab:supp_recon_sparse_full}
\resizebox{\textwidth}{!}{%
\setlength{\fboxsep}{0pt}%
\providecommand{\graycell}[3]{\hspace{-\tabcolsep}\colorbox{gray!15}{\hspace{\tabcolsep}\makebox[\wd#1][#2]{\strut #3}\hspace{\tabcolsep}}\hspace{-\tabcolsep}}%
\ifdefined\tabsuppreconfullsparsegwA\else\newsavebox{\tabsuppreconfullsparsegwA}\fi\sbox{\tabsuppreconfullsparsegwA}{\begin{tabular}{@{}l@{}}Method\\ATI\\FlexTraj\\Wan-Move\\MagicMotion\\GWTT\\AVControl\\Ours (LTX)\\Ours (Wan)\\AVControl\\Ours (LTX)\end{tabular}}%
\ifdefined\tabsuppreconfullsparsegwB\else\newsavebox{\tabsuppreconfullsparsegwB}\fi\sbox{\tabsuppreconfullsparsegwB}{\begin{tabular}{@{}l@{}}Foundation model\\Wan2.1-I2V-14B\\Wan2.2-TI2V-5B\\Wan2.1-I2V-14B\\CogVideoX-5B-I2V\\Wan2.2-T2V-A14B\\LTX-2.3 (22B)\\LTX-2.3 (22B)\\Wan2.2-TI2V-5B\\LTX-2.3 (22B)\\LTX-2.3 (22B)\end{tabular}}%
\ifdefined\tabsuppreconfullsparsegwC\else\newsavebox{\tabsuppreconfullsparsegwC}\fi\sbox{\tabsuppreconfullsparsegwC}{\begin{tabular}{@{}c@{}}EPE $\downarrow$\\4.9\\4.3\\7.6\\--\\2.5\\4.7\\2.3\\\textbf{1.6}\\5.5\\\underline{2.2}\end{tabular}}%
\ifdefined\tabsuppreconfullsparsegwD\else\newsavebox{\tabsuppreconfullsparsegwD}\fi\sbox{\tabsuppreconfullsparsegwD}{\begin{tabular}{@{}c@{}}ACC@0.01 $\uparrow$\\0.856\\0.883\\0.740\\--\\\underline{0.952}\\0.856\\0.942\\\textbf{0.963}\\0.838\\0.941\end{tabular}}%
\ifdefined\tabsuppreconfullsparsegwE\else\newsavebox{\tabsuppreconfullsparsegwE}\fi\sbox{\tabsuppreconfullsparsegwE}{\begin{tabular}{@{}c@{}}ACC@0.05 $\uparrow$\\0.995\\0.996\\\underline{0.998}\\--\\\underline{0.998}\\0.997\\0.994\\\textbf{0.999}\\0.990\\0.997\end{tabular}}%
\ifdefined\tabsuppreconfullsparsegwF\else\newsavebox{\tabsuppreconfullsparsegwF}\fi\sbox{\tabsuppreconfullsparsegwF}{\begin{tabular}{@{}c@{}}FVD $\downarrow$\\220.5\\193.3\\181.2\\326.5\\258.1\\192.0\\178.1\\243.6\\\underline{170.2}\\\textbf{155.5}\end{tabular}}%
\ifdefined\tabsuppreconfullsparsegwG\else\newsavebox{\tabsuppreconfullsparsegwG}\fi\sbox{\tabsuppreconfullsparsegwG}{\begin{tabular}{@{}c@{}}FID $\downarrow$\\39.7\\39.2\\36.3\\44.5\\35.1\\40.9\\\underline{33.8}\\39.5\\36.6\\\textbf{31.4}\end{tabular}}%
\ifdefined\tabsuppreconfullsparsegwH\else\newsavebox{\tabsuppreconfullsparsegwH}\fi\sbox{\tabsuppreconfullsparsegwH}{\begin{tabular}{@{}c@{}}Sync-C $\uparrow$\\--\\--\\--\\--\\--\\--\\--\\--\\\underline{4.721}\\\textbf{4.746}\end{tabular}}%
\ifdefined\tabsuppreconfullsparsegwI\else\newsavebox{\tabsuppreconfullsparsegwI}\fi\sbox{\tabsuppreconfullsparsegwI}{\begin{tabular}{@{}c@{}}Sync-D $\downarrow$\\--\\--\\--\\--\\--\\--\\--\\--\\\underline{9.147}\\\textbf{9.114}\end{tabular}}%
\begin{tabular}{llccc|cc|cc}
\toprule
Method & Foundation model & EPE $\downarrow$ & ACC@0.01 $\uparrow$ & ACC@0.05 $\uparrow$ & FVD $\downarrow$ & FID $\downarrow$ & Sync-C $\uparrow$ & Sync-D $\downarrow$ \\
\midrule
\multicolumn{9}{l}{\textit{IT2V (no audio input)}} \\
ATI & Wan2.1-I2V-14B & 4.9 & 0.856 & 0.995 & 220.5 & 39.7 & -- & -- \\
FlexTraj & Wan2.2-TI2V-5B & 4.3 & 0.883 & 0.996 & 193.3 & 39.2 & -- & -- \\
Wan-Move & Wan2.1-I2V-14B & 7.6 & 0.740 & \underline{0.998} & 181.2 & 36.3 & -- & -- \\
MagicMotion & CogVideoX-5B-I2V & -- & -- & -- & 326.5 & 44.5 & -- & -- \\
GWTT & Wan2.2-T2V-A14B & 2.5 & \underline{0.952} & \underline{0.998} & 258.1 & 35.1 & -- & -- \\
AVControl & LTX-2.3 (22B) & 4.7 & 0.856 & 0.997 & 192.0 & 40.9 & -- & -- \\
\graycell{\tabsuppreconfullsparsegwA}{l}{Ours (LTX)} & \graycell{\tabsuppreconfullsparsegwB}{l}{LTX-2.3 (22B)} & \graycell{\tabsuppreconfullsparsegwC}{c}{2.3} & \graycell{\tabsuppreconfullsparsegwD}{c}{0.942} & \graycell{\tabsuppreconfullsparsegwE}{c}{0.994} & \graycell{\tabsuppreconfullsparsegwF}{c}{178.1} & \graycell{\tabsuppreconfullsparsegwG}{c}{\underline{33.8}} & \graycell{\tabsuppreconfullsparsegwH}{c}{--} & \graycell{\tabsuppreconfullsparsegwI}{c}{--} \\
\graycell{\tabsuppreconfullsparsegwA}{l}{Ours (Wan)} & \graycell{\tabsuppreconfullsparsegwB}{l}{Wan2.2-TI2V-5B} & \graycell{\tabsuppreconfullsparsegwC}{c}{\textbf{1.6}} & \graycell{\tabsuppreconfullsparsegwD}{c}{\textbf{0.963}} & \graycell{\tabsuppreconfullsparsegwE}{c}{\textbf{0.999}} & \graycell{\tabsuppreconfullsparsegwF}{c}{243.6} & \graycell{\tabsuppreconfullsparsegwG}{c}{39.5} & \graycell{\tabsuppreconfullsparsegwH}{c}{--} & \graycell{\tabsuppreconfullsparsegwI}{c}{--} \\
\midrule
\multicolumn{9}{l}{\textit{IAT2V (audio-driven)}} \\
AVControl & LTX-2.3 (22B) & 5.5 & 0.838 & 0.990 & \underline{170.2} & 36.6 & \underline{4.721} & \underline{9.147} \\
\graycell{\tabsuppreconfullsparsegwA}{l}{Ours (LTX)} & \graycell{\tabsuppreconfullsparsegwB}{l}{LTX-2.3 (22B)} & \graycell{\tabsuppreconfullsparsegwC}{c}{\underline{2.2}} & \graycell{\tabsuppreconfullsparsegwD}{c}{0.941} & \graycell{\tabsuppreconfullsparsegwE}{c}{0.997} & \graycell{\tabsuppreconfullsparsegwF}{c}{\textbf{155.5}} & \graycell{\tabsuppreconfullsparsegwG}{c}{\textbf{31.4}} & \graycell{\tabsuppreconfullsparsegwH}{c}{\textbf{4.746}} & \graycell{\tabsuppreconfullsparsegwI}{c}{\textbf{9.114}} \\
\bottomrule
\end{tabular}}
\end{table*}

\begin{table*}[t]
\centering
\caption{Reconstruction results with pose control (T3), over the full span as in \cref{tab:recon_fair}. Ours is evaluated at tube radius $r=0$\,px. (\textbf{Best}, \underline{second best}).}
\label{tab:supp_recon_pose_full}
\resizebox{\textwidth}{!}{%
\setlength{\fboxsep}{0pt}%
\providecommand{\graycell}[3]{\hspace{-\tabcolsep}\colorbox{gray!15}{\hspace{\tabcolsep}\makebox[\wd#1][#2]{\strut #3}\hspace{\tabcolsep}}\hspace{-\tabcolsep}}%
\ifdefined\tabsuppreconfullposegwA\else\newsavebox{\tabsuppreconfullposegwA}\fi\sbox{\tabsuppreconfullposegwA}{
\begin{tabular}{@{}l@{}}Method\\ATI\\FlexTraj\\Wan-Move\\GWTT\\AVControl\\Wan-Animate\\Ours (LTX)\\Ours (Wan)\\Wan-S2V (pose)\\AVControl\\Ours (LTX)\end{tabular}}%
\ifdefined\tabsuppreconfullposegwB\else\newsavebox{\tabsuppreconfullposegwB}\fi\sbox{\tabsuppreconfullposegwB}{\begin{tabular}{@{}l@{}}Foundation model\\Wan2.1-I2V-14B\\Wan2.2-TI2V-5B\\Wan2.1-I2V-14B\\Wan2.2-T2V-A14B\\LTX-2.3 (22B)\\Wan2.2-Animate-14B\\LTX-2.3 (22B)\\Wan2.2-TI2V-5B\\Wan2.2-S2V-14B\\LTX-2.3 (22B)\\LTX-2.3 (22B)\end{tabular}}%
\ifdefined\tabsuppreconfullposegwC\else\newsavebox{\tabsuppreconfullposegwC}\fi\sbox{\tabsuppreconfullposegwC}{\begin{tabular}{@{}c@{}}EPE $\downarrow$\\9.3\\7.1\\10.7\\5.9\\9.1\\8.4\\5.6\\\textbf{5.1}\\11.0\\9.3\\\underline{5.5}\end{tabular}}%
\ifdefined\tabsuppreconfullposegwD\else\newsavebox{\tabsuppreconfullposegwD}\fi\sbox{\tabsuppreconfullposegwD}{\begin{tabular}{@{}c@{}}ACC@0.01 $\uparrow$\\0.739\\0.803\\0.672\\0.853\\0.716\\0.751\\\underline{0.856}\\\textbf{0.871}\\0.688\\0.709\\0.852\end{tabular}}%
\ifdefined\tabsuppreconfullposegwE\else\newsavebox{\tabsuppreconfullposegwE}\fi\sbox{\tabsuppreconfullposegwE}{\begin{tabular}{@{}c@{}}ACC@0.05 $\uparrow$\\0.967\\0.973\\0.965\\\underline{0.976}\\0.969\\0.968\\\underline{0.976}\\\textbf{0.977}\\0.958\\0.971\\\underline{0.976}\end{tabular}}%
\ifdefined\tabsuppreconfullposegwF\else\newsavebox{\tabsuppreconfullposegwF}\fi\sbox{\tabsuppreconfullposegwF}{\begin{tabular}{@{}c@{}}FVD $\downarrow$\\177.6\\156.9\\148.4\\130.2\\\underline{128.3}\\137.7\\139.1\\164.3\\171.4\\\textbf{118.3}\\132.7\end{tabular}}%
\ifdefined\tabsuppreconfullposegwG\else\newsavebox{\tabsuppreconfullposegwG}\fi\sbox{\tabsuppreconfullposegwG}{\begin{tabular}{@{}c@{}}FID $\downarrow$\\30.6\\33.4\\31.7\\\underline{24.5}\\30.5\\\textbf{22.7}\\28.8\\28.9\\29.3\\30.0\\28.2\end{tabular}}%
\ifdefined\tabsuppreconfullposegwH\else\newsavebox{\tabsuppreconfullposegwH}\fi\sbox{\tabsuppreconfullposegwH}{\begin{tabular}{@{}c@{}}Sync-C $\uparrow$\\--\\--\\--\\--\\--\\--\\--\\--\\4.544\\\textbf{4.865}\\\underline{4.753}\end{tabular}}%
\ifdefined\tabsuppreconfullposegwI\else\newsavebox{\tabsuppreconfullposegwI}\fi\sbox{\tabsuppreconfullposegwI}{\begin{tabular}{@{}c@{}}Sync-D $\downarrow$\\--\\--\\--\\--\\--\\--\\--\\--\\9.401\\\textbf{9.074}\\\underline{9.133}\end{tabular}}%
\begin{tabular}{llccc|cc|cc}
\toprule
Method & Foundation model & EPE $\downarrow$ & ACC@0.01 $\uparrow$ & ACC@0.05 $\uparrow$ & FVD $\downarrow$ & FID $\downarrow$ & Sync-C $\uparrow$ & Sync-D $\downarrow$ \\
\midrule
\multicolumn{9}{l}{\textit{IT2V (no audio input)}} \\
ATI & Wan2.1-I2V-14B & 9.3 & 0.739 & 0.967 & 177.6 & 30.6 & -- & -- \\
FlexTraj & Wan2.2-TI2V-5B & 7.1 & 0.803 & 0.973 & 156.9 & 33.4 & -- & -- \\
Wan-Move & Wan2.1-I2V-14B & 10.7 & 0.672 & 0.965 & 148.4 & 31.7 & -- & -- \\
GWTT & Wan2.2-T2V-A14B & 5.9 & 0.853 & \underline{0.976} & 130.2 & \underline{24.5} & -- & -- \\
AVControl & LTX-2.3 (22B) & 9.1 & 0.716 & 0.969 & \underline{128.3} & 30.5 & -- & -- \\
Wan-Animate & Wan2.2-Animate-14B & 8.4 & 0.751 & 0.968 & 137.7 & \textbf{22.7} & -- & -- \\
\bottomrule
\end{tabular}}
\end{table*}

\begin{table*}[t]
\centering
\caption{Counterfactual control on T4, Level~1 (Editing) with translation. (\textbf{Best}, \underline{second best}).}
\label{tab:supp_cf_L1-TR}
\resizebox{\textwidth}{!}{%
\setlength{\fboxsep}{0pt}%
\providecommand{\graycell}[3]{\hspace{-\tabcolsep}\colorbox{gray!15}{\hspace{\tabcolsep}\makebox[\wd#1][#2]{\strut #3}\hspace{\tabcolsep}}\hspace{-\tabcolsep}}%
\ifdefined\tabsuppcfLbTRgwA\else\newsavebox{\tabsuppcfLbTRgwA}\fi\sbox{\tabsuppcfLbTRgwA}{\begin{tabular}{@{}l@{}}Method\\ATI\\FlexTraj\\Wan-Move\\GWTT\\AVControl\\Ours (LTX)\\\\\\Ours (Wan)\\\\\\AVControl\\Ours (LTX)\\\\\end{tabular}}%
\ifdefined\tabsuppcfLbTRgwB\else\newsavebox{\tabsuppcfLbTRgwB}\fi\sbox{\tabsuppcfLbTRgwB}{\begin{tabular}{@{}l@{}}Foundation model\\Wan2.1-I2V-14B\\Wan2.2-TI2V-5B\\Wan2.1-I2V-14B\\Wan2.2-T2V-A14B\\LTX-2.3 (22B)\\LTX-2.3 (22B)\\\\\\Wan2.2-TI2V-5B\\\\\\LTX-2.3 (22B)\\LTX-2.3 (22B)\\\\\end{tabular}}%
\ifdefined\tabsuppcfLbTRgwC\else\newsavebox{\tabsuppcfLbTRgwC}\fi\sbox{\tabsuppcfLbTRgwC}{\begin{tabular}{@{}c@{}}$r$\\--\\--\\--\\--\\--\\0\\8\\16\\0\\8\\16\\--\\0\\8\\16\end{tabular}}%
\ifdefined\tabsuppcfLbTRgwD\else\newsavebox{\tabsuppcfLbTRgwD}\fi\sbox{\tabsuppcfLbTRgwD}{\begin{tabular}{@{}c@{}}EPE $\downarrow$\\11.8\\12.8\\15.2\\11.9\\31.5\\\textbf{2.6}\\4.0\\8.0\\\underline{2.8}\\4.5\\6.9\\51.9\\3.2\\6.8\\10.2\end{tabular}}%
\ifdefined\tabsuppcfLbTRgwE\else\newsavebox{\tabsuppcfLbTRgwE}\fi\sbox{\tabsuppcfLbTRgwE}{\begin{tabular}{@{}c@{}}ACC@0.01 $\uparrow$\\0.675\\0.718\\0.345\\0.887\\0.506\\\underline{0.961}\\0.949\\0.795\\\textbf{0.970}\\0.951\\0.884\\0.360\\0.958\\0.923\\0.763\end{tabular}}%
\ifdefined\tabsuppcfLbTRgwF\else\newsavebox{\tabsuppcfLbTRgwF}\fi\sbox{\tabsuppcfLbTRgwF}{\begin{tabular}{@{}c@{}}ACC@0.05 $\uparrow$\\0.965\\0.940\\0.969\\0.940\\0.806\\\textbf{0.994}\\0.992\\0.985\\\underline{0.993}\\0.987\\0.987\\0.664\\0.991\\0.978\\0.974\end{tabular}}%
\ifdefined\tabsuppcfLbTRgwG\else\newsavebox{\tabsuppcfLbTRgwG}\fi\sbox{\tabsuppcfLbTRgwG}{\begin{tabular}{@{}c@{}}FVD $\downarrow$\\312.0\\267.0\\281.6\\307.6\\289.7\\303.8\\294.1\\296.2\\341.9\\333.9\\332.0\\\textbf{211.7}\\263.0\\262.5\\\underline{257.4}\end{tabular}}%
\ifdefined\tabsuppcfLbTRgwH\else\newsavebox{\tabsuppcfLbTRgwH}\fi\sbox{\tabsuppcfLbTRgwH}{\begin{tabular}{@{}c@{}}FID $\downarrow$\\50.7\\47.4\\50.5\\\textbf{43.9}\\50.2\\48.5\\48.9\\49.8\\51.6\\50.9\\50.2\\\underline{45.2}\\46.6\\46.6\\47.4\end{tabular}}%
\ifdefined\tabsuppcfLbTRgwI\else\newsavebox{\tabsuppcfLbTRgwI}\fi\sbox{\tabsuppcfLbTRgwI}{\begin{tabular}{@{}c@{}}Sync-C $\uparrow$\\--\\--\\--\\--\\--\\--\\--\\--\\--\\--\\--\\\underline{4.635}\\\textbf{4.654}\\4.611\\4.602\end{tabular}}%
\ifdefined\tabsuppcfLbTRgwJ\else\newsavebox{\tabsuppcfLbTRgwJ}\fi\sbox{\tabsuppcfLbTRgwJ}{\begin{tabular}{@{}c@{}}Sync-D $\downarrow$\\--\\--\\--\\--\\--\\--\\--\\--\\--\\--\\--\\9.289\\9.248\\\underline{9.238}\\\textbf{9.226}\end{tabular}}%
\begin{tabular}{llc|ccc|cc|cc}
\toprule
Method & Foundation model & $r$ & EPE $\downarrow$ & ACC@0.01 $\uparrow$ & ACC@0.05 $\uparrow$ & FVD $\downarrow$ & FID $\downarrow$ & Sync-C $\uparrow$ & Sync-D $\downarrow$ \\
\midrule
\multicolumn{10}{l}{\textit{IT2V (no audio input)}} \\
ATI & Wan2.1-I2V-14B & -- & 11.8 & 0.675 & 0.965 & 312.0 & 50.7 & -- & -- \\
FlexTraj & Wan2.2-TI2V-5B & -- & 12.8 & 0.718 & 0.940 & 267.0 & 47.4 & -- & -- \\
Wan-Move & Wan2.1-I2V-14B & -- & 15.2 & 0.345 & 0.969 & 281.6 & 50.5 & -- & -- \\
GWTT & Wan2.2-T2V-A14B & -- & 11.9 & 0.887 & 0.940 & 307.6 & \textbf{43.9} & -- & -- \\
AVControl & LTX-2.3 (22B) & -- & 31.5 & 0.506 & 0.806 & 289.7 & 50.2 & -- & -- \\
\graycell{\tabsuppcfLbTRgwA}{l}{Ours (LTX)} & \graycell{\tabsuppcfLbTRgwB}{l}{LTX-2.3 (22B)} & \graycell{\tabsuppcfLbTRgwC}{c}{0} & \graycell{\tabsuppcfLbTRgwD}{c}{\textbf{2.6}} & \graycell{\tabsuppcfLbTRgwE}{c}{\underline{0.961}} & \graycell{\tabsuppcfLbTRgwF}{c}{\textbf{0.994}} & \graycell{\tabsuppcfLbTRgwG}{c}{303.8} & \graycell{\tabsuppcfLbTRgwH}{c}{48.5} & \graycell{\tabsuppcfLbTRgwI}{c}{--} & \graycell{\tabsuppcfLbTRgwJ}{c}{--} \\
\bottomrule
\end{tabular}}
\end{table*}

\begin{table*}[t]
\centering
\caption{Counterfactual control on T5, Level~2 (Oscillation) with translation. (\textbf{Best}, \underline{second best}).}
\label{tab:supp_cf_L2-TR}
\resizebox{\textwidth}{!}{%
\setlength{\fboxsep}{0pt}%
\providecommand{\graycell}[3]{\hspace{-\tabcolsep}\colorbox{gray!15}{\hspace{\tabcolsep}\makebox[\wd#1][#2]{\strut #3}\hspace{\tabcolsep}}\hspace{-\tabcolsep}}%
\ifdefined\tabsuppcfLcTRgwA\else\newsavebox{\tabsuppcfLcTRgwA}\fi\sbox{\tabsuppcfLcTRgwA}{\begin{tabular}{@{}l@{}}Method\\ATI\\FlexTraj\\Wan-Move\\GWTT\\AVControl\\Ours (LTX)\\\\\\Ours (Wan)\\\\\\AVControl\\Ours (LTX)\\\\\end{tabular}}%
\ifdefined\tabsuppcfLcTRgwB\else\newsavebox{\tabsuppcfLcTRgwB}\fi\sbox{\tabsuppcfLcTRgwB}{\begin{tabular}{@{}l@{}}Foundation model\\Wan2.1-I2V-14B\\Wan2.2-TI2V-5B\\Wan2.1-I2V-14B\\Wan2.2-T2V-A14B\\LTX-2.3 (22B)\\LTX-2.3 (22B)\\\\\\Wan2.2-TI2V-5B\\\\\\LTX-2.3 (22B)\\LTX-2.3 (22B)\\\\\end{tabular}}%
\ifdefined\tabsuppcfLcTRgwC\else\newsavebox{\tabsuppcfLcTRgwC}\fi\sbox{\tabsuppcfLcTRgwC}{\begin{tabular}{@{}c@{}}$r$\\--\\--\\--\\--\\--\\0\\8\\16\\0\\8\\16\\--\\0\\8\\16\end{tabular}}%
\ifdefined\tabsuppcfLcTRgwD\else\newsavebox{\tabsuppcfLcTRgwD}\fi\sbox{\tabsuppcfLcTRgwD}{\begin{tabular}{@{}c@{}}EPE $\downarrow$\\9.3\\8.3\\16.1\\1.9\\8.3\\\underline{1.5}\\2.9\\5.2\\\textbf{1.3}\\3.1\\5.5\\12.1\\1.8\\3.2\\6.3\end{tabular}}%
\ifdefined\tabsuppcfLcTRgwE\else\newsavebox{\tabsuppcfLcTRgwE}\fi\sbox{\tabsuppcfLcTRgwE}{\begin{tabular}{@{}c@{}}ACC@0.01 $\uparrow$\\0.637\\0.763\\0.321\\\underline{0.984}\\0.695\\\textbf{0.988}\\0.980\\0.893\\0.981\\0.976\\0.872\\0.553\\0.982\\0.975\\0.845\end{tabular}}%
\ifdefined\tabsuppcfLcTRgwF\else\newsavebox{\tabsuppcfLcTRgwF}\fi\sbox{\tabsuppcfLcTRgwF}{\begin{tabular}{@{}c@{}}ACC@0.05 $\uparrow$\\0.995\\0.985\\0.979\\0.997\\0.994\\\textbf{1.000}\\\textbf{1.000}\\\underline{0.999}\\\underline{0.999}\\\underline{0.999}\\\underline{0.999}\\0.984\\\underline{0.999}\\0.998\\0.996\end{tabular}}%
\ifdefined\tabsuppcfLcTRgwG\else\newsavebox{\tabsuppcfLcTRgwG}\fi\sbox{\tabsuppcfLcTRgwG}{\begin{tabular}{@{}c@{}}FVD $\downarrow$\\345.1\\301.7\\323.3\\342.5\\300.1\\306.2\\291.1\\304.0\\375.7\\368.1\\372.3\\\textbf{260.2}\\\underline{280.3}\\285.3\\287.7\end{tabular}}%
\ifdefined\tabsuppcfLcTRgwH\else\newsavebox{\tabsuppcfLcTRgwH}\fi\sbox{\tabsuppcfLcTRgwH}{\begin{tabular}{@{}c@{}}FID $\downarrow$\\45.2\\40.3\\43.6\\35.2\\42.0\\36.8\\36.2\\36.5\\40.5\\40.0\\39.5\\38.3\\34.4\\\textbf{33.6}\\\underline{33.7}\end{tabular}}%
\ifdefined\tabsuppcfLcTRgwI\else\newsavebox{\tabsuppcfLcTRgwI}\fi\sbox{\tabsuppcfLcTRgwI}{\begin{tabular}{@{}c@{}}Sync-C $\uparrow$\\--\\--\\--\\--\\--\\--\\--\\--\\--\\--\\--\\\textbf{4.666}\\\underline{4.519}\\4.481\\4.340\end{tabular}}%
\ifdefined\tabsuppcfLcTRgwJ\else\newsavebox{\tabsuppcfLcTRgwJ}\fi\sbox{\tabsuppcfLcTRgwJ}{\begin{tabular}{@{}c@{}}Sync-D $\downarrow$\\--\\--\\--\\--\\--\\--\\--\\--\\--\\--\\--\\\textbf{9.202}\\9.336\\\underline{9.310}\\9.404\end{tabular}}%
\begin{tabular}{llc|ccc|cc|cc}
\toprule
Method & Foundation model & $r$ & EPE $\downarrow$ & ACC@0.01 $\uparrow$ & ACC@0.05 $\uparrow$ & FVD $\downarrow$ & FID $\downarrow$ & Sync-C $\uparrow$ & Sync-D $\downarrow$ \\
\midrule
\multicolumn{10}{l}{\textit{IT2V (no audio input)}} \\
ATI & Wan2.1-I2V-14B & -- & 9.3 & 0.637 & 0.995 & 345.1 & 45.2 & -- & -- \\
FlexTraj & Wan2.2-TI2V-5B & -- & 8.3 & 0.763 & 0.985 & 301.7 & 40.3 & -- & -- \\
Wan-Move & Wan2.1-I2V-14B & -- & 16.1 & 0.321 & 0.979 & 323.3 & 43.6 & -- & -- \\
GWTT & Wan2.2-T2V-A14B & -- & 1.9 & \underline{0.984} & 0.997 & 342.5 & 35.2 & -- & -- \\
AVControl & LTX-2.3 (22B) & -- & 8.3 & 0.695 & 0.994 & 300.1 & 42.0 & -- & -- \\
\graycell{\tabsuppcfLcTRgwA}{l}{Ours (LTX)} & \graycell{\tabsuppcfLcTRgwB}{l}{LTX-2.3 (22B)} & \graycell{\tabsuppcfLcTRgwC}{c}{0} & \graycell{\tabsuppcfLcTRgwD}{c}{\underline{1.5}} & \graycell{\tabsuppcfLcTRgwE}{c}{\textbf{0.988}} & \graycell{\tabsuppcfLcTRgwF}{c}{\textbf{1.000}} & \graycell{\tabsuppcfLcTRgwG}{c}{306.2} & \graycell{\tabsuppcfLcTRgwH}{c}{36.8} & \graycell{\tabsuppcfLcTRgwI}{c}{--} & \graycell{\tabsuppcfLcTRgwJ}{c}{--} \\
\bottomrule
\end{tabular}}
\end{table*}

\begin{table*}[t]
\centering
\caption{Counterfactual control on T6, Level~3 (Constant speed) with translation. (\textbf{Best}, \underline{second best}).}
\label{tab:supp_cf_L3-TR}
\resizebox{\textwidth}{!}{%
\setlength{\fboxsep}{0pt}%
\providecommand{\graycell}[3]{\hspace{-\tabcolsep}\colorbox{gray!15}{\hspace{\tabcolsep}\makebox[\wd#1][#2]{\strut #3}\hspace{\tabcolsep}}\hspace{-\tabcolsep}}%
\ifdefined\tabsuppcfLdTRgwA\else\newsavebox{\tabsuppcfLdTRgwA}\fi\sbox{\tabsuppcfLdTRgwA}{\begin{tabular}{@{}l@{}}Method\\ATI\\FlexTraj\\Wan-Move\\GWTT\\AVControl\\Ours (LTX)\\\\\\Ours (Wan)\\\\\\AVControl\\Ours (LTX)\\\\\end{tabular}}%
\ifdefined\tabsuppcfLdTRgwB\else\newsavebox{\tabsuppcfLdTRgwB}\fi\sbox{\tabsuppcfLdTRgwB}{\begin{tabular}{@{}l@{}}Foundation model\\Wan2.1-I2V-14B\\Wan2.2-TI2V-5B\\Wan2.1-I2V-14B\\Wan2.2-T2V-A14B\\LTX-2.3 (22B)\\LTX-2.3 (22B)\\\\\\Wan2.2-TI2V-5B\\\\\\LTX-2.3 (22B)\\LTX-2.3 (22B)\\\\\end{tabular}}%
\ifdefined\tabsuppcfLdTRgwC\else\newsavebox{\tabsuppcfLdTRgwC}\fi\sbox{\tabsuppcfLdTRgwC}{\begin{tabular}{@{}c@{}}$r$\\--\\--\\--\\--\\--\\0\\8\\16\\0\\8\\16\\--\\0\\8\\16\end{tabular}}%
\ifdefined\tabsuppcfLdTRgwD\else\newsavebox{\tabsuppcfLdTRgwD}\fi\sbox{\tabsuppcfLdTRgwD}{\begin{tabular}{@{}c@{}}EPE $\downarrow$\\6.0\\25.7\\11.8\\10.0\\54.9\\\underline{2.9}\\4.8\\9.2\\\textbf{2.4}\\7.0\\8.8\\87.9\\5.3\\8.6\\12.5\end{tabular}}%
\ifdefined\tabsuppcfLdTRgwE\else\newsavebox{\tabsuppcfLdTRgwE}\fi\sbox{\tabsuppcfLdTRgwE}{\begin{tabular}{@{}c@{}}ACC@0.01 $\uparrow$\\0.913\\0.615\\0.494\\0.915\\0.400\\\underline{0.971}\\0.936\\0.757\\\textbf{0.972}\\0.941\\0.838\\0.178\\0.943\\0.892\\0.683\end{tabular}}%
\ifdefined\tabsuppcfLdTRgwF\else\newsavebox{\tabsuppcfLdTRgwF}\fi\sbox{\tabsuppcfLdTRgwF}{\begin{tabular}{@{}c@{}}ACC@0.05 $\uparrow$\\0.980\\0.820\\0.977\\0.944\\0.634\\\underline{0.989}\\\textbf{0.990}\\0.979\\0.988\\0.974\\0.973\\0.425\\0.971\\0.969\\0.964\end{tabular}}%
\ifdefined\tabsuppcfLdTRgwG\else\newsavebox{\tabsuppcfLdTRgwG}\fi\sbox{\tabsuppcfLdTRgwG}{\begin{tabular}{@{}c@{}}FVD $\downarrow$\\359.4\\274.7\\286.3\\355.6\\296.3\\376.9\\343.0\\314.3\\397.4\\366.1\\348.4\\\textbf{191.8}\\292.9\\263.7\\\underline{254.7}\end{tabular}}%
\ifdefined\tabsuppcfLdTRgwH\else\newsavebox{\tabsuppcfLdTRgwH}\fi\sbox{\tabsuppcfLdTRgwH}{\begin{tabular}{@{}c@{}}FID $\downarrow$\\55.3\\47.7\\50.2\\\underline{45.8}\\48.1\\49.3\\49.3\\49.7\\50.9\\50.1\\49.9\\\textbf{41.2}\\47.3\\46.9\\46.1\end{tabular}}%
\ifdefined\tabsuppcfLdTRgwI\else\newsavebox{\tabsuppcfLdTRgwI}\fi\sbox{\tabsuppcfLdTRgwI}{\begin{tabular}{@{}c@{}}Sync-C $\uparrow$\\--\\--\\--\\--\\--\\--\\--\\--\\--\\--\\--\\\underline{4.832}\\4.671\\\textbf{4.840}\\4.628\end{tabular}}%
\ifdefined\tabsuppcfLdTRgwJ\else\newsavebox{\tabsuppcfLdTRgwJ}\fi\sbox{\tabsuppcfLdTRgwJ}{\begin{tabular}{@{}c@{}}Sync-D $\downarrow$\\--\\--\\--\\--\\--\\--\\--\\--\\--\\--\\--\\\underline{9.175}\\9.404\\\textbf{9.174}\\9.260\end{tabular}}%
\begin{tabular}{llc|ccc|cc|cc}
\toprule
Method & Foundation model & $r$ & EPE $\downarrow$ & ACC@0.01 $\uparrow$ & ACC@0.05 $\uparrow$ & FVD $\downarrow$ & FID $\downarrow$ & Sync-C $\uparrow$ & Sync-D $\downarrow$ \\
\midrule
\multicolumn{10}{l}{\textit{IT2V (no audio input)}} \\
ATI & Wan2.1-I2V-14B & -- & 6.0 & 0.913 & 0.980 & 359.4 & 55.3 & -- & -- \\
FlexTraj & Wan2.2-TI2V-5B & -- & 25.7 & 0.615 & 0.820 & 274.7 & 47.7 & -- & -- \\
Wan-Move & Wan2.1-I2V-14B & -- & 11.8 & 0.494 & 0.977 & 286.3 & 50.2 & -- & -- \\
GWTT & Wan2.2-T2V-A14B & -- & 10.0 & 0.915 & 0.944 & 355.6 & \underline{45.8} & -- & -- \\
AVControl & LTX-2.3 (22B) & -- & 54.9 & 0.400 & 0.634 & 296.3 & 48.1 & -- & -- \\
\graycell{\tabsuppcfLdTRgwA}{l}{Ours (LTX)} & \graycell{\tabsuppcfLdTRgwB}{l}{LTX-2.3 (22B)} & \graycell{\tabsuppcfLdTRgwC}{c}{0} & \graycell{\tabsuppcfLdTRgwD}{c}{\underline{2.9}} & \graycell{\tabsuppcfLdTRgwE}{c}{\underline{0.971}} & \graycell{\tabsuppcfLdTRgwF}{c}{\underline{0.989}} & \graycell{\tabsuppcfLdTRgwG}{c}{376.9} & \graycell{\tabsuppcfLdTRgwH}{c}{49.3} & \graycell{\tabsuppcfLdTRgwI}{c}{--} & \graycell{\tabsuppcfLdTRgwJ}{c}{--} \\
\bottomrule
\end{tabular}}
\end{table*}

\begin{table*}[t]
\centering
\caption{Counterfactual control on T7, Level~4 (Move-and-hold) with translation. (\textbf{Best}, \underline{second best}).}
\label{tab:supp_cf_L4-TR}
\resizebox{\textwidth}{!}{%
\setlength{\fboxsep}{0pt}%
\providecommand{\graycell}[3]{\hspace{-\tabcolsep}\colorbox{gray!15}{\hspace{\tabcolsep}\makebox[\wd#1][#2]{\strut #3}\hspace{\tabcolsep}}\hspace{-\tabcolsep}}%
\ifdefined\tabsuppcfLeTRgwA\else\newsavebox{\tabsuppcfLeTRgwA}\fi\sbox{\tabsuppcfLeTRgwA}{\begin{tabular}{@{}l@{}}Method\\ATI\\FlexTraj\\Wan-Move\\GWTT\\AVControl\\Ours (LTX)\\\\\\Ours (Wan)\\\\\\AVControl\\Ours (LTX)\\\\\end{tabular}}%
\ifdefined\tabsuppcfLeTRgwB\else\newsavebox{\tabsuppcfLeTRgwB}\fi\sbox{\tabsuppcfLeTRgwB}{\begin{tabular}{@{}l@{}}Foundation model\\Wan2.1-I2V-14B\\Wan2.2-TI2V-5B\\Wan2.1-I2V-14B\\Wan2.2-T2V-A14B\\LTX-2.3 (22B)\\LTX-2.3 (22B)\\\\\\Wan2.2-TI2V-5B\\\\\\LTX-2.3 (22B)\\LTX-2.3 (22B)\\\\\end{tabular}}%
\ifdefined\tabsuppcfLeTRgwC\else\newsavebox{\tabsuppcfLeTRgwC}\fi\sbox{\tabsuppcfLeTRgwC}{\begin{tabular}{@{}c@{}}$r$\\--\\--\\--\\--\\--\\0\\8\\16\\0\\8\\16\\--\\0\\8\\16\end{tabular}}%
\ifdefined\tabsuppcfLeTRgwD\else\newsavebox{\tabsuppcfLeTRgwD}\fi\sbox{\tabsuppcfLeTRgwD}{\begin{tabular}{@{}c@{}}EPE $\downarrow$\\5.1\\19.4\\12.8\\3.1\\26.2\\\underline{1.4}\\4.1\\7.3\\\textbf{1.3}\\3.8\\5.4\\43.7\\3.3\\5.3\\9.3\end{tabular}}%
\ifdefined\tabsuppcfLeTRgwE\else\newsavebox{\tabsuppcfLeTRgwE}\fi\sbox{\tabsuppcfLeTRgwE}{\begin{tabular}{@{}c@{}}ACC@0.01 $\uparrow$\\0.884\\0.603\\0.437\\0.952\\0.432\\\underline{0.974}\\0.946\\0.821\\\textbf{0.977}\\0.958\\0.895\\0.275\\0.965\\0.939\\0.776\end{tabular}}%
\ifdefined\tabsuppcfLeTRgwF\else\newsavebox{\tabsuppcfLeTRgwF}\fi\sbox{\tabsuppcfLeTRgwF}{\begin{tabular}{@{}c@{}}ACC@0.05 $\uparrow$\\0.991\\0.873\\0.976\\0.983\\0.788\\\textbf{0.999}\\0.991\\0.982\\\underline{0.995}\\0.992\\0.992\\0.596\\0.986\\0.983\\0.966\end{tabular}}%
\ifdefined\tabsuppcfLeTRgwG\else\newsavebox{\tabsuppcfLeTRgwG}\fi\sbox{\tabsuppcfLeTRgwG}{\begin{tabular}{@{}c@{}}FVD $\downarrow$\\317.6\\222.9\\232.0\\376.0\\284.0\\340.4\\268.1\\255.5\\386.9\\327.8\\320.8\\\textbf{193.1}\\256.2\\219.0\\\underline{212.9}\end{tabular}}%
\ifdefined\tabsuppcfLeTRgwH\else\newsavebox{\tabsuppcfLeTRgwH}\fi\sbox{\tabsuppcfLeTRgwH}{\begin{tabular}{@{}c@{}}FID $\downarrow$\\57.0\\47.8\\51.4\\50.5\\50.9\\53.5\\49.8\\48.5\\56.4\\54.5\\53.4\\\textbf{42.1}\\48.0\\44.5\\\underline{44.2}\end{tabular}}%
\ifdefined\tabsuppcfLeTRgwI\else\newsavebox{\tabsuppcfLeTRgwI}\fi\sbox{\tabsuppcfLeTRgwI}{\begin{tabular}{@{}c@{}}Sync-C $\uparrow$\\--\\--\\--\\--\\--\\--\\--\\--\\--\\--\\--\\4.821\\4.480\\\textbf{4.889}\\\underline{4.863}\end{tabular}}%
\ifdefined\tabsuppcfLeTRgwJ\else\newsavebox{\tabsuppcfLeTRgwJ}\fi\sbox{\tabsuppcfLeTRgwJ}{\begin{tabular}{@{}c@{}}Sync-D $\downarrow$\\--\\--\\--\\--\\--\\--\\--\\--\\--\\--\\--\\\textbf{9.104}\\9.756\\9.155\\\underline{9.108}\end{tabular}}%
\begin{tabular}{llc|ccc|cc|cc}
\toprule
Method & Foundation model & $r$ & EPE $\downarrow$ & ACC@0.01 $\uparrow$ & ACC@0.05 $\uparrow$ & FVD $\downarrow$ & FID $\downarrow$ & Sync-C $\uparrow$ & Sync-D $\downarrow$ \\
\midrule
\multicolumn{10}{l}{\textit{IT2V (no audio input)}} \\
ATI & Wan2.1-I2V-14B & -- & 5.1 & 0.884 & 0.991 & 317.6 & 57.0 & -- & -- \\
FlexTraj & Wan2.2-TI2V-5B & -- & 19.4 & 0.603 & 0.873 & 222.9 & 47.8 & -- & -- \\
Wan-Move & Wan2.1-I2V-14B & -- & 12.8 & 0.437 & 0.976 & 232.0 & 51.4 & -- & -- \\
GWTT & Wan2.2-T2V-A14B & -- & 3.1 & 0.952 & 0.983 & 376.0 & 50.5 & -- & -- \\
AVControl & LTX-2.3 (22B) & -- & 26.2 & 0.432 & 0.788 & 284.0 & 50.9 & -- & -- \\
\graycell{\tabsuppcfLeTRgwA}{l}{Ours (LTX)} & \graycell{\tabsuppcfLeTRgwB}{l}{LTX-2.3 (22B)} & \graycell{\tabsuppcfLeTRgwC}{c}{0} & \graycell{\tabsuppcfLeTRgwD}{c}{\underline{1.4}} & \graycell{\tabsuppcfLeTRgwE}{c}{\underline{0.974}} & \graycell{\tabsuppcfLeTRgwF}{c}{\textbf{0.999}} & \graycell{\tabsuppcfLeTRgwG}{c}{340.4} & \graycell{\tabsuppcfLeTRgwH}{c}{53.5} & \graycell{\tabsuppcfLeTRgwI}{c}{--} & \graycell{\tabsuppcfLeTRgwJ}{c}{--} \\
\bottomrule
\end{tabular}}
\end{table*}

\begin{table*}[t]
\centering
\caption{Counterfactual control on T8, Level~1 (Editing) with head rotation. (\textbf{Best}, \underline{second best}).}
\label{tab:supp_cf_L1-RO}
\resizebox{\textwidth}{!}{%
\setlength{\fboxsep}{0pt}%
\providecommand{\graycell}[3]{\hspace{-\tabcolsep}\colorbox{gray!15}{\hspace{\tabcolsep}\makebox[\wd#1][#2]{\strut #3}\hspace{\tabcolsep}}\hspace{-\tabcolsep}}%
\ifdefined\tabsuppcfLbROgwA\else\newsavebox{\tabsuppcfLbROgwA}\fi\sbox{\tabsuppcfLbROgwA}{\begin{tabular}{@{}l@{}}Method\\ATI\\FlexTraj\\Wan-Move\\GWTT\\AVControl\\Ours (LTX)\\\\\\Ours (Wan)\\\\\\AVControl\\Ours (LTX)\\\\\end{tabular}}%
\ifdefined\tabsuppcfLbROgwB\else\newsavebox{\tabsuppcfLbROgwB}\fi\sbox{\tabsuppcfLbROgwB}{\begin{tabular}{@{}l@{}}Foundation model\\Wan2.1-I2V-14B\\Wan2.2-TI2V-5B\\Wan2.1-I2V-14B\\Wan2.2-T2V-A14B\\LTX-2.3 (22B)\\LTX-2.3 (22B)\\\\\\Wan2.2-TI2V-5B\\\\\\LTX-2.3 (22B)\\LTX-2.3 (22B)\\\\\end{tabular}}%
\ifdefined\tabsuppcfLbROgwC\else\newsavebox{\tabsuppcfLbROgwC}\fi\sbox{\tabsuppcfLbROgwC}{\begin{tabular}{@{}c@{}}$r$\\--\\--\\--\\--\\--\\0\\8\\16\\0\\8\\16\\--\\0\\8\\16\end{tabular}}%
\ifdefined\tabsuppcfLbROgwD\else\newsavebox{\tabsuppcfLbROgwD}\fi\sbox{\tabsuppcfLbROgwD}{\begin{tabular}{@{}c@{}}EPE $\downarrow$\\6.0\\5.2\\7.8\\3.8\\16.6\\\underline{3.7}\\5.1\\7.2\\\textbf{3.5}\\4.6\\6.1\\16.7\\3.9\\5.2\\7.7\end{tabular}}%
\ifdefined\tabsuppcfLbROgwE\else\newsavebox{\tabsuppcfLbROgwE}\fi\sbox{\tabsuppcfLbROgwE}{\begin{tabular}{@{}c@{}}ACC@0.01 $\uparrow$\\0.743\\0.752\\0.646\\\underline{0.799}\\0.452\\0.793\\0.769\\0.681\\\textbf{0.810}\\0.791\\0.731\\0.424\\0.790\\0.772\\0.672\end{tabular}}%
\ifdefined\tabsuppcfLbROgwF\else\newsavebox{\tabsuppcfLbROgwF}\fi\sbox{\tabsuppcfLbROgwF}{\begin{tabular}{@{}c@{}}ACC@0.05 $\uparrow$\\0.995\\0.993\\0.994\\\underline{0.996}\\0.932\\\underline{0.996}\\\underline{0.996}\\\underline{0.996}\\\textbf{0.997}\\\textbf{0.997}\\\textbf{0.997}\\0.930\\\textbf{0.997}\\\underline{0.996}\\0.993\end{tabular}}%
\ifdefined\tabsuppcfLbROgwG\else\newsavebox{\tabsuppcfLbROgwG}\fi\sbox{\tabsuppcfLbROgwG}{\begin{tabular}{@{}c@{}}FVD $\downarrow$\\280.3\\222.7\\222.9\\284.0\\215.1\\263.3\\242.2\\242.8\\353.7\\307.3\\302.6\\\textbf{189.2}\\215.6\\206.2\\\underline{205.2}\end{tabular}}%
\ifdefined\tabsuppcfLbROgwH\else\newsavebox{\tabsuppcfLbROgwH}\fi\sbox{\tabsuppcfLbROgwH}{\begin{tabular}{@{}c@{}}FID $\downarrow$\\49.0\\46.5\\45.5\\46.7\\45.7\\49.5\\49.0\\48.2\\53.5\\52.1\\50.8\\\textbf{41.2}\\45.2\\44.4\\\underline{42.8}\end{tabular}}%
\ifdefined\tabsuppcfLbROgwI\else\newsavebox{\tabsuppcfLbROgwI}\fi\sbox{\tabsuppcfLbROgwI}{\begin{tabular}{@{}c@{}}Sync-C $\uparrow$\\--\\--\\--\\--\\--\\--\\--\\--\\--\\--\\--\\4.860\\\underline{4.971}\\\textbf{5.071}\\4.966\end{tabular}}%
\ifdefined\tabsuppcfLbROgwJ\else\newsavebox{\tabsuppcfLbROgwJ}\fi\sbox{\tabsuppcfLbROgwJ}{\begin{tabular}{@{}c@{}}Sync-D $\downarrow$\\--\\--\\--\\--\\--\\--\\--\\--\\--\\--\\--\\9.085\\9.155\\\textbf{8.958}\\\underline{9.003}\end{tabular}}%
\begin{tabular}{llc|ccc|cc|cc}
\toprule
Method & Foundation model & $r$ & EPE $\downarrow$ & ACC@0.01 $\uparrow$ & ACC@0.05 $\uparrow$ & FVD $\downarrow$ & FID $\downarrow$ & Sync-C $\uparrow$ & Sync-D $\downarrow$ \\
\midrule
\multicolumn{10}{l}{\textit{IT2V (no audio input)}} \\
ATI & Wan2.1-I2V-14B & -- & 6.0 & 0.743 & 0.995 & 280.3 & 49.0 & -- & -- \\
FlexTraj & Wan2.2-TI2V-5B & -- & 5.2 & 0.752 & 0.993 & 222.7 & 46.5 & -- & -- \\
Wan-Move & Wan2.1-I2V-14B & -- & 7.8 & 0.646 & 0.994 & 222.9 & 45.5 & -- & -- \\
GWTT & Wan2.2-T2V-A14B & -- & 3.8 & \underline{0.799} & \underline{0.996} & 284.0 & 46.7 & -- & -- \\
AVControl & LTX-2.3 (22B) & -- & 16.6 & 0.452 & 0.932 & 215.1 & 45.7 & -- & -- \\
\graycell{\tabsuppcfLbROgwA}{l}{Ours (LTX)} & \graycell{\tabsuppcfLbROgwB}{l}{LTX-2.3 (22B)} & \graycell{\tabsuppcfLbROgwC}{c}{0} & \graycell{\tabsuppcfLbROgwD}{c}{\underline{3.7}} & \graycell{\tabsuppcfLbROgwE}{c}{0.793} & \graycell{\tabsuppcfLbROgwF}{c}{\underline{0.996}} & \graycell{\tabsuppcfLbROgwG}{c}{263.3} & \graycell{\tabsuppcfLbROgwH}{c}{49.5} & \graycell{\tabsuppcfLbROgwI}{c}{--} & \graycell{\tabsuppcfLbROgwJ}{c}{--} \\
\bottomrule
\end{tabular}}
\end{table*}

\begin{table*}[t]
\centering
\caption{Counterfactual control on T9, Level~2 (Oscillation) with head rotation. (\textbf{Best}, \underline{second best}).}
\label{tab:supp_cf_L2-RO}
\resizebox{\textwidth}{!}{%
\setlength{\fboxsep}{0pt}%
\providecommand{\graycell}[3]{\hspace{-\tabcolsep}\colorbox{gray!15}{\hspace{\tabcolsep}\makebox[\wd#1][#2]{\strut #3}\hspace{\tabcolsep}}\hspace{-\tabcolsep}}%
\ifdefined\tabsuppcfLcROgwA\else\newsavebox{\tabsuppcfLcROgwA}\fi\sbox{\tabsuppcfLcROgwA}{\begin{tabular}{@{}l@{}}Method\\ATI\\FlexTraj\\Wan-Move\\GWTT\\AVControl\\Ours (LTX)\\\\\\Ours (Wan)\\\\\\AVControl\\Ours (LTX)\\\\\end{tabular}}%
\ifdefined\tabsuppcfLcROgwB\else\newsavebox{\tabsuppcfLcROgwB}\fi\sbox{\tabsuppcfLcROgwB}{\begin{tabular}{@{}l@{}}Foundation model\\Wan2.1-I2V-14B\\Wan2.2-TI2V-5B\\Wan2.1-I2V-14B\\Wan2.2-T2V-A14B\\LTX-2.3 (22B)\\LTX-2.3 (22B)\\\\\\Wan2.2-TI2V-5B\\\\\\LTX-2.3 (22B)\\LTX-2.3 (22B)\\\\\end{tabular}}%
\ifdefined\tabsuppcfLcROgwC\else\newsavebox{\tabsuppcfLcROgwC}\fi\sbox{\tabsuppcfLcROgwC}{\begin{tabular}{@{}c@{}}$r$\\--\\--\\--\\--\\--\\0\\8\\16\\0\\8\\16\\--\\0\\8\\16\end{tabular}}%
\ifdefined\tabsuppcfLcROgwD\else\newsavebox{\tabsuppcfLcROgwD}\fi\sbox{\tabsuppcfLcROgwD}{\begin{tabular}{@{}c@{}}EPE $\downarrow$\\4.0\\4.0\\5.6\\\underline{2.2}\\12.4\\2.3\\3.6\\6.2\\\textbf{2.1}\\3.4\\4.8\\16.7\\2.3\\3.8\\6.6\end{tabular}}%
\ifdefined\tabsuppcfLcROgwE\else\newsavebox{\tabsuppcfLcROgwE}\fi\sbox{\tabsuppcfLcROgwE}{\begin{tabular}{@{}c@{}}ACC@0.01 $\uparrow$\\0.902\\0.876\\0.824\\\textbf{0.929}\\0.600\\0.917\\0.896\\0.765\\\textbf{0.929}\\0.909\\0.858\\0.473\\\underline{0.918}\\0.903\\0.760\end{tabular}}%
\ifdefined\tabsuppcfLcROgwF\else\newsavebox{\tabsuppcfLcROgwF}\fi\sbox{\tabsuppcfLcROgwF}{\begin{tabular}{@{}c@{}}ACC@0.05 $\uparrow$\\0.996\\\underline{0.998}\\0.997\\\underline{0.998}\\0.958\\\underline{0.998}\\\underline{0.998}\\\underline{0.998}\\\underline{0.998}\\\underline{0.998}\\\textbf{0.999}\\0.930\\\textbf{0.999}\\\textbf{0.999}\\0.997\end{tabular}}%
\ifdefined\tabsuppcfLcROgwG\else\newsavebox{\tabsuppcfLcROgwG}\fi\sbox{\tabsuppcfLcROgwG}{\begin{tabular}{@{}c@{}}FVD $\downarrow$\\306.2\\222.8\\242.4\\405.1\\245.4\\278.6\\249.8\\254.4\\310.4\\283.3\\278.5\\\textbf{206.8}\\242.6\\227.6\\\underline{218.8}\end{tabular}}%
\ifdefined\tabsuppcfLcROgwH\else\newsavebox{\tabsuppcfLcROgwH}\fi\sbox{\tabsuppcfLcROgwH}{\begin{tabular}{@{}c@{}}FID $\downarrow$\\47.0\\42.8\\43.4\\51.7\\47.4\\42.0\\42.0\\41.9\\46.3\\45.2\\44.7\\42.7\\39.3\\\underline{38.9}\\\textbf{38.5}\end{tabular}}%
\ifdefined\tabsuppcfLcROgwI\else\newsavebox{\tabsuppcfLcROgwI}\fi\sbox{\tabsuppcfLcROgwI}{\begin{tabular}{@{}c@{}}Sync-C $\uparrow$\\--\\--\\--\\--\\--\\--\\--\\--\\--\\--\\--\\\underline{4.957}\\4.810\\\textbf{5.012}\\4.924\end{tabular}}%
\ifdefined\tabsuppcfLcROgwJ\else\newsavebox{\tabsuppcfLcROgwJ}\fi\sbox{\tabsuppcfLcROgwJ}{\begin{tabular}{@{}c@{}}Sync-D $\downarrow$\\--\\--\\--\\--\\--\\--\\--\\--\\--\\--\\--\\9.084\\9.203\\\textbf{9.062}\\\underline{9.083}\end{tabular}}%
\begin{tabular}{llc|ccc|cc|cc}
\toprule
Method & Foundation model & $r$ & EPE $\downarrow$ & ACC@0.01 $\uparrow$ & ACC@0.05 $\uparrow$ & FVD $\downarrow$ & FID $\downarrow$ & Sync-C $\uparrow$ & Sync-D $\downarrow$ \\
\midrule
\multicolumn{10}{l}{\textit{IT2V (no audio input)}} \\
ATI & Wan2.1-I2V-14B & -- & 4.0 & 0.902 & 0.996 & 306.2 & 47.0 & -- & -- \\
FlexTraj & Wan2.2-TI2V-5B & -- & 4.0 & 0.876 & \underline{0.998} & 222.8 & 42.8 & -- & -- \\
Wan-Move & Wan2.1-I2V-14B & -- & 5.6 & 0.824 & 0.997 & 242.4 & 43.4 & -- & -- \\
GWTT & Wan2.2-T2V-A14B & -- & \underline{2.2} & \textbf{0.929} & \underline{0.998} & 405.1 & 51.7 & -- & -- \\
AVControl & LTX-2.3 (22B) & -- & 12.4 & 0.600 & 0.958 & 245.4 & 47.4 & -- & -- \\
\graycell{\tabsuppcfLcROgwA}{l}{Ours (LTX)} & \graycell{\tabsuppcfLcROgwB}{l}{LTX-2.3 (22B)} & \graycell{\tabsuppcfLcROgwC}{c}{0} & \graycell{\tabsuppcfLcROgwD}{c}{2.3} & \graycell{\tabsuppcfLcROgwE}{c}{0.917} & \graycell{\tabsuppcfLcROgwF}{c}{\underline{0.998}} & \graycell{\tabsuppcfLcROgwG}{c}{278.6} & \graycell{\tabsuppcfLcROgwH}{c}{42.0} & \graycell{\tabsuppcfLcROgwI}{c}{--} & \graycell{\tabsuppcfLcROgwJ}{c}{--} \\
\bottomrule
\end{tabular}}
\end{table*}

\begin{table*}[t]
\centering
\caption{Counterfactual control on T10, Level~3 (Constant speed) with head rotation. (\textbf{Best}, \underline{second best}).}
\label{tab:supp_cf_L3-RO}
\resizebox{\textwidth}{!}{%
\setlength{\fboxsep}{0pt}%
\providecommand{\graycell}[3]{\hspace{-\tabcolsep}\colorbox{gray!15}{\hspace{\tabcolsep}\makebox[\wd#1][#2]{\strut #3}\hspace{\tabcolsep}}\hspace{-\tabcolsep}}%
\ifdefined\tabsuppcfLdROgwA\else\newsavebox{\tabsuppcfLdROgwA}\fi\sbox{\tabsuppcfLdROgwA}{\begin{tabular}{@{}l@{}}Method\\ATI\\FlexTraj\\Wan-Move\\GWTT\\AVControl\\Ours (LTX)\\\\\\Ours (Wan)\\\\\\AVControl\\Ours (LTX)\\\\\end{tabular}}%
\ifdefined\tabsuppcfLdROgwB\else\newsavebox{\tabsuppcfLdROgwB}\fi\sbox{\tabsuppcfLdROgwB}{\begin{tabular}{@{}l@{}}Foundation model\\Wan2.1-I2V-14B\\Wan2.2-TI2V-5B\\Wan2.1-I2V-14B\\Wan2.2-T2V-A14B\\LTX-2.3 (22B)\\LTX-2.3 (22B)\\\\\\Wan2.2-TI2V-5B\\\\\\LTX-2.3 (22B)\\LTX-2.3 (22B)\\\\\end{tabular}}%
\ifdefined\tabsuppcfLdROgwC\else\newsavebox{\tabsuppcfLdROgwC}\fi\sbox{\tabsuppcfLdROgwC}{\begin{tabular}{@{}c@{}}$r$\\--\\--\\--\\--\\--\\0\\8\\16\\0\\8\\16\\--\\0\\8\\16\end{tabular}}%
\ifdefined\tabsuppcfLdROgwD\else\newsavebox{\tabsuppcfLdROgwD}\fi\sbox{\tabsuppcfLdROgwD}{\begin{tabular}{@{}c@{}}EPE $\downarrow$\\2.9\\3.6\\4.7\\2.3\\15.9\\\underline{1.9}\\3.5\\5.3\\\textbf{1.8}\\2.8\\3.8\\18.8\\2.0\\3.9\\5.7\end{tabular}}%
\ifdefined\tabsuppcfLdROgwE\else\newsavebox{\tabsuppcfLdROgwE}\fi\sbox{\tabsuppcfLdROgwE}{\begin{tabular}{@{}c@{}}ACC@0.01 $\uparrow$\\0.922\\0.888\\0.859\\\underline{0.936}\\0.575\\0.933\\0.912\\0.818\\\textbf{0.940}\\0.931\\0.897\\0.477\\0.932\\0.906\\0.803\end{tabular}}%
\ifdefined\tabsuppcfLdROgwF\else\newsavebox{\tabsuppcfLdROgwF}\fi\sbox{\tabsuppcfLdROgwF}{\begin{tabular}{@{}c@{}}ACC@0.05 $\uparrow$\\\underline{0.999}\\0.998\\\underline{0.999}\\\textbf{1.000}\\0.913\\\textbf{1.000}\\\textbf{1.000}\\\underline{0.999}\\\textbf{1.000}\\\textbf{1.000}\\\textbf{1.000}\\0.893\\\textbf{1.000}\\\textbf{1.000}\\\textbf{1.000}\end{tabular}}%
\ifdefined\tabsuppcfLdROgwG\else\newsavebox{\tabsuppcfLdROgwG}\fi\sbox{\tabsuppcfLdROgwG}{\begin{tabular}{@{}c@{}}FVD $\downarrow$\\402.5\\267.4\\273.5\\459.4\\298.9\\443.0\\274.8\\262.5\\452.2\\332.1\\310.9\\\underline{214.0}\\327.3\\215.6\\\textbf{204.6}\end{tabular}}%
\ifdefined\tabsuppcfLdROgwH\else\newsavebox{\tabsuppcfLdROgwH}\fi\sbox{\tabsuppcfLdROgwH}{\begin{tabular}{@{}c@{}}FID $\downarrow$\\52.0\\45.4\\43.8\\53.1\\50.2\\48.6\\48.4\\47.8\\52.2\\49.0\\49.3\\42.2\\45.4\\\underline{41.8}\\\textbf{41.2}\end{tabular}}%
\ifdefined\tabsuppcfLdROgwI\else\newsavebox{\tabsuppcfLdROgwI}\fi\sbox{\tabsuppcfLdROgwI}{\begin{tabular}{@{}c@{}}Sync-C $\uparrow$\\--\\--\\--\\--\\--\\--\\--\\--\\--\\--\\--\\4.915\\4.024\\\textbf{5.242}\\\underline{5.075}\end{tabular}}%
\ifdefined\tabsuppcfLdROgwJ\else\newsavebox{\tabsuppcfLdROgwJ}\fi\sbox{\tabsuppcfLdROgwJ}{\begin{tabular}{@{}c@{}}Sync-D $\downarrow$\\--\\--\\--\\--\\--\\--\\--\\--\\--\\--\\--\\9.021\\10.360\\\textbf{8.886}\\\underline{9.011}\end{tabular}}%
\begin{tabular}{llc|ccc|cc|cc}
\toprule
Method & Foundation model & $r$ & EPE $\downarrow$ & ACC@0.01 $\uparrow$ & ACC@0.05 $\uparrow$ & FVD $\downarrow$ & FID $\downarrow$ & Sync-C $\uparrow$ & Sync-D $\downarrow$ \\
\midrule
\multicolumn{10}{l}{\textit{IT2V (no audio input)}} \\
ATI & Wan2.1-I2V-14B & -- & 2.9 & 0.922 & \underline{0.999} & 402.5 & 52.0 & -- & -- \\
FlexTraj & Wan2.2-TI2V-5B & -- & 3.6 & 0.888 & 0.998 & 267.4 & 45.4 & -- & -- \\
Wan-Move & Wan2.1-I2V-14B & -- & 4.7 & 0.859 & \underline{0.999} & 273.5 & 43.8 & -- & -- \\
GWTT & Wan2.2-T2V-A14B & -- & 2.3 & \underline{0.936} & \textbf{1.000} & 459.4 & 53.1 & -- & -- \\
AVControl & LTX-2.3 (22B) & -- & 15.9 & 0.575 & 0.913 & 298.9 & 50.2 & -- & -- \\
\graycell{\tabsuppcfLdROgwA}{l}{Ours (LTX)} & \graycell{\tabsuppcfLdROgwB}{l}{LTX-2.3 (22B)} & \graycell{\tabsuppcfLdROgwC}{c}{0} & \graycell{\tabsuppcfLdROgwD}{c}{\underline{1.9}} & \graycell{\tabsuppcfLdROgwE}{c}{0.933} & \graycell{\tabsuppcfLdROgwF}{c}{\textbf{1.000}} & \graycell{\tabsuppcfLdROgwG}{c}{443.0} & \graycell{\tabsuppcfLdROgwH}{c}{48.6} & \graycell{\tabsuppcfLdROgwI}{c}{--} & \graycell{\tabsuppcfLdROgwJ}{c}{--} \\
\bottomrule
\end{tabular}}
\end{table*}

\begin{table*}[t]
\centering
\caption{Counterfactual control on T11, Level~4 (Move-and-hold) with head rotation. (\textbf{Best}, \underline{second best}).}
\label{tab:supp_cf_L4-RO}
\resizebox{\textwidth}{!}{%
\setlength{\fboxsep}{0pt}%
\providecommand{\graycell}[3]{\hspace{-\tabcolsep}\colorbox{gray!15}{\hspace{\tabcolsep}\makebox[\wd#1][#2]{\strut #3}\hspace{\tabcolsep}}\hspace{-\tabcolsep}}%
\ifdefined\tabsuppcfLeROgwA\else\newsavebox{\tabsuppcfLeROgwA}\fi\sbox{\tabsuppcfLeROgwA}{\begin{tabular}{@{}l@{}}Method\\ATI\\FlexTraj\\Wan-Move\\GWTT\\AVControl\\Ours (LTX)\\\\\\Ours (Wan)\\\\\\AVControl\\Ours (LTX)\\\\\end{tabular}}%
\ifdefined\tabsuppcfLeROgwB\else\newsavebox{\tabsuppcfLeROgwB}\fi\sbox{\tabsuppcfLeROgwB}{\begin{tabular}{@{}l@{}}Foundation model\\Wan2.1-I2V-14B\\Wan2.2-TI2V-5B\\Wan2.1-I2V-14B\\Wan2.2-T2V-A14B\\LTX-2.3 (22B)\\LTX-2.3 (22B)\\\\\\Wan2.2-TI2V-5B\\\\\\LTX-2.3 (22B)\\LTX-2.3 (22B)\\\\\end{tabular}}%
\ifdefined\tabsuppcfLeROgwC\else\newsavebox{\tabsuppcfLeROgwC}\fi\sbox{\tabsuppcfLeROgwC}{\begin{tabular}{@{}c@{}}$r$\\--\\--\\--\\--\\--\\0\\8\\16\\0\\8\\16\\--\\0\\8\\16\end{tabular}}%
\ifdefined\tabsuppcfLeROgwD\else\newsavebox{\tabsuppcfLeROgwD}\fi\sbox{\tabsuppcfLeROgwD}{\begin{tabular}{@{}c@{}}EPE $\downarrow$\\5.2\\7.0\\7.6\\3.8\\25.1\\\underline{3.6}\\4.6\\6.1\\\textbf{3.5}\\4.2\\5.3\\25.9\\3.7\\5.2\\7.0\end{tabular}}%
\ifdefined\tabsuppcfLeROgwE\else\newsavebox{\tabsuppcfLeROgwE}\fi\sbox{\tabsuppcfLeROgwE}{\begin{tabular}{@{}c@{}}ACC@0.01 $\uparrow$\\0.770\\0.706\\0.670\\\underline{0.803}\\0.355\\0.796\\0.784\\0.726\\\textbf{0.805}\\0.795\\0.760\\0.320\\0.794\\0.773\\0.694\end{tabular}}%
\ifdefined\tabsuppcfLeROgwF\else\newsavebox{\tabsuppcfLeROgwF}\fi\sbox{\tabsuppcfLeROgwF}{\begin{tabular}{@{}c@{}}ACC@0.05 $\uparrow$\\0.996\\0.986\\0.992\\0.996\\0.855\\0.995\\\underline{0.997}\\0.996\\\textbf{0.998}\\\textbf{0.998}\\\underline{0.997}\\0.841\\0.996\\\underline{0.997}\\\underline{0.997}\end{tabular}}%
\ifdefined\tabsuppcfLeROgwG\else\newsavebox{\tabsuppcfLeROgwG}\fi\sbox{\tabsuppcfLeROgwG}{\begin{tabular}{@{}c@{}}FVD $\downarrow$\\381.3\\272.4\\298.2\\461.6\\252.2\\488.7\\323.5\\304.1\\493.9\\403.8\\364.8\\\textbf{215.5}\\385.7\\233.0\\\underline{219.0}\end{tabular}}%
\ifdefined\tabsuppcfLeROgwH\else\newsavebox{\tabsuppcfLeROgwH}\fi\sbox{\tabsuppcfLeROgwH}{\begin{tabular}{@{}c@{}}FID $\downarrow$\\58.8\\50.0\\49.9\\58.0\\49.2\\65.4\\57.2\\55.1\\66.4\\61.8\\59.4\\\textbf{43.0}\\60.0\\47.8\\\underline{44.7}\end{tabular}}%
\ifdefined\tabsuppcfLeROgwI\else\newsavebox{\tabsuppcfLeROgwI}\fi\sbox{\tabsuppcfLeROgwI}{\begin{tabular}{@{}c@{}}Sync-C $\uparrow$\\--\\--\\--\\--\\--\\--\\--\\--\\--\\--\\--\\4.864\\2.372\\\textbf{5.175}\\\underline{5.117}\end{tabular}}%
\ifdefined\tabsuppcfLeROgwJ\else\newsavebox{\tabsuppcfLeROgwJ}\fi\sbox{\tabsuppcfLeROgwJ}{\begin{tabular}{@{}c@{}}Sync-D $\downarrow$\\--\\--\\--\\--\\--\\--\\--\\--\\--\\--\\--\\9.040\\12.290\\\underline{9.000}\\\textbf{8.963}\end{tabular}}%
\begin{tabular}{llc|ccc|cc|cc}
\toprule
Method & Foundation model & $r$ & EPE $\downarrow$ & ACC@0.01 $\uparrow$ & ACC@0.05 $\uparrow$ & FVD $\downarrow$ & FID $\downarrow$ & Sync-C $\uparrow$ & Sync-D $\downarrow$ \\
\midrule
\multicolumn{10}{l}{\textit{IT2V (no audio input)}} \\
ATI & Wan2.1-I2V-14B & -- & 5.2 & 0.770 & 0.996 & 381.3 & 58.8 & -- & -- \\
FlexTraj & Wan2.2-TI2V-5B & -- & 7.0 & 0.706 & 0.986 & 272.4 & 50.0 & -- & -- \\
Wan-Move & Wan2.1-I2V-14B & -- & 7.6 & 0.670 & 0.992 & 298.2 & 49.9 & -- & -- \\
GWTT & Wan2.2-T2V-A14B & -- & 3.8 & \underline{0.803} & 0.996 & 461.6 & 58.0 & -- & -- \\
AVControl & LTX-2.3 (22B) & -- & 25.1 & 0.355 & 0.855 & 252.2 & 49.2 & -- & -- \\
\graycell{\tabsuppcfLeROgwA}{l}{Ours (LTX)} & \graycell{\tabsuppcfLeROgwB}{l}{LTX-2.3 (22B)} & \graycell{\tabsuppcfLeROgwC}{c}{0} & \graycell{\tabsuppcfLeROgwD}{c}{\underline{3.6}} & \graycell{\tabsuppcfLeROgwE}{c}{0.796} & \graycell{\tabsuppcfLeROgwF}{c}{0.995} & \graycell{\tabsuppcfLeROgwG}{c}{488.7} & \graycell{\tabsuppcfLeROgwH}{c}{65.4} & \graycell{\tabsuppcfLeROgwI}{c}{--} & \graycell{\tabsuppcfLeROgwJ}{c}{--} \\
\bottomrule
\end{tabular}}
\end{table*}

\clearpage%
\section{Perceptual Study Details}
\label{appsec:user_study}

\paragraph{Pairs.}
Each rater compares our LTX-2.3 model ($r = 8$\,px) with a baseline on 20 pairs.
The pairs are drawn from counterfactual SSB tasks.
Each pair shows one scenario of its task on a randomly drawn clip, and the 20 pairs of a rater come from 20 different source videos.
The baseline is also drawn per pair, so that each rater sees two of the baselines seven times and the third six times.
Our model is on the left in exactly 10 of the 20 pairs, and the pair order is shuffled.
We draw 100 such surveys in advance, and each rater is assigned one of them at random.
If a GWTT video shows a visible seam between two of its generation windows, the pair is redrawn on another clip.

\paragraph{Interface.}
The study runs in the browser (LimeSurvey).
Each pair is shown as one looping video with the two generations side by side, labelled A and B.
For translation, the commanded trajectory is drawn on each video as a line, with a dot that moves along it over time.
For head rotation, the commanded head pose is rendered as a head mesh next to the person in each video.
Pairs with AVControl, which also takes speech as input, play the input speech; all other pairs are silent.
For each pair, raters answer two questions.
The first asks ``Which person follows the control better?'' on a four-point scale (A clearly, A slightly, B slightly, B clearly).
The second asks ``Ignoring the control, which person moves more like a real person would?'', with A and B as the only answers, and instructs raters to judge the movement only, not the image quality.
At the end, two optional free-text questions ask what raters paid attention to when judging naturalness, and whether they judged videos with sound differently; we do not analyse these answers.

\paragraph{Raters.}
In total, 27 raters completed the study, giving 540 pairs: 179 against AVControl, 182 against GWTT, and 179 against FlexTraj.
Raters were recruited online.

\paragraph{Statistics.}
For the first question, a pair counts as preferring our model if the rater picks our video, clearly or slightly; the scale has no tie option, so every pair counts.
For each baseline, we test our share against 50\% with an exact two-sided binomial test, treating the 20 answers of a rater as independent, and correct the three $p$-values with Holm's method.
Whiskers in \cref{fig:user_study} are 95\% Wilson score intervals.

\paragraph{When a video follows the control.}
We score every video shown in the study with the benchmark metrics (\cref{sec:bench_metrics}).
A translation video follows the control if its ACC@0.05 exceeds 0.9, \ie, more than 90\% of its tracked points, over all frames, lie within 5\% of the image diagonal of the commanded position.
This is the per-video counterpart of the per-frame rule in \cref{appsec:metrics_caveats}.
For head rotation, ACC@0.05 rarely separates the two videos of a pair: it gives both the same score in 198 of the 270 rated rotation pairs.
We instead refit the FLAME head pose on every generated frame and average the geodesic angle between the refitted and the commanded head pose.
A head-rotation video follows the control if this error is below $15^\circ$, about 3.5 times the median angle between our refit and the annotated head pose on the real clips ($4.3^\circ$).
Videos for which the benchmark's adherence metrics are undefined, because fewer than two of the commanded points can be scored, are not scored; 10 of the 540 pairs, all head-rotation pairs, contain such videos and are left out of the analyses below.
We chose the head-pose error by its agreement with the raters' answers to the first question.
On the 260 scored rotation pairs, the video with the lower error is the one raters judged to follow the control better in 74\% of pairs, and in 95\% of the pairs against AVControl.
With this criterion, our model follows the control in 92\% of its scored videos (489/530), GWTT in 98\% (173/177), FlexTraj in 72\% (128/177), and AVControl in 25\% (44/176).

\paragraph{Naturalness when both videos follow.}
In all 44 pairs where the AVControl video follows the control, our video follows as well.
On these 44 pairs, raters prefer our model for naturalness in 31 (70\%; 95\% CI [56\%, 82\%]; $p = 0.010$, Holm-corrected over the three baselines).
Over all baselines, our model is preferred in 89\% of the pairs where both videos follow (297/333).
We condition on following because the naturalness answers do not reward it: when only one video in a pair follows, raters pick the one that does not as more natural in 52\% of pairs (88/168).

\section{Application Implementations}
\label{appsec:applications}

\begin{figure*}[t]
    \centering
    \includegraphics[width=\textwidth]{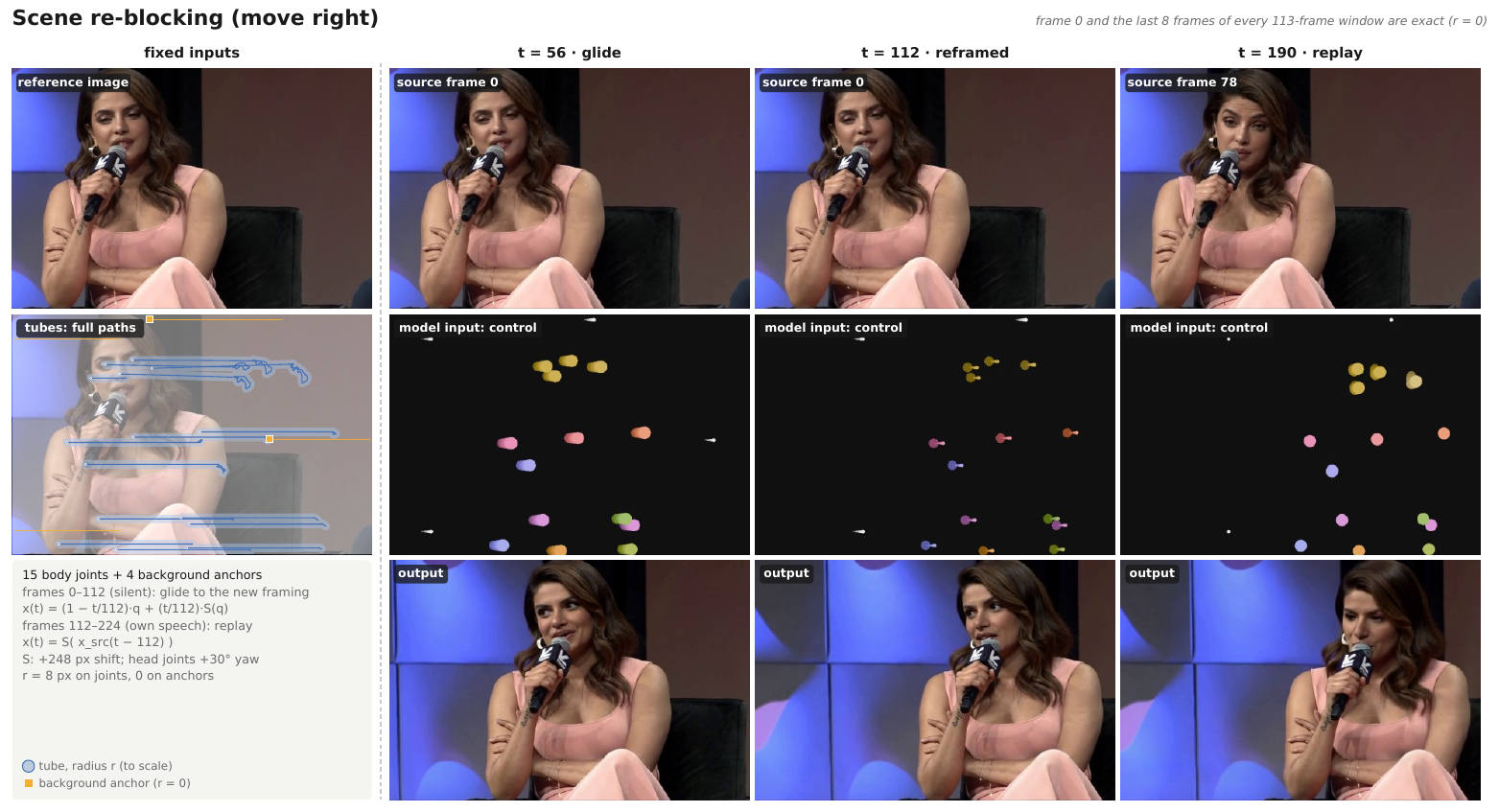}
    \caption{\textbf{Scene re-blocking} (move right). Left: the fixed inputs, \ie, the reference image, every \ours{}'s full path with its radius to scale, and the construction. Right, at three time steps: the original frame the motion is taken from, the rendered control the model receives, and our output. The first window glides to the new framing; the second replays the clip in it.}
    \label{fig:app_reblock}
\end{figure*}

\begin{figure*}[t]
    \centering
    \includegraphics[width=\textwidth]{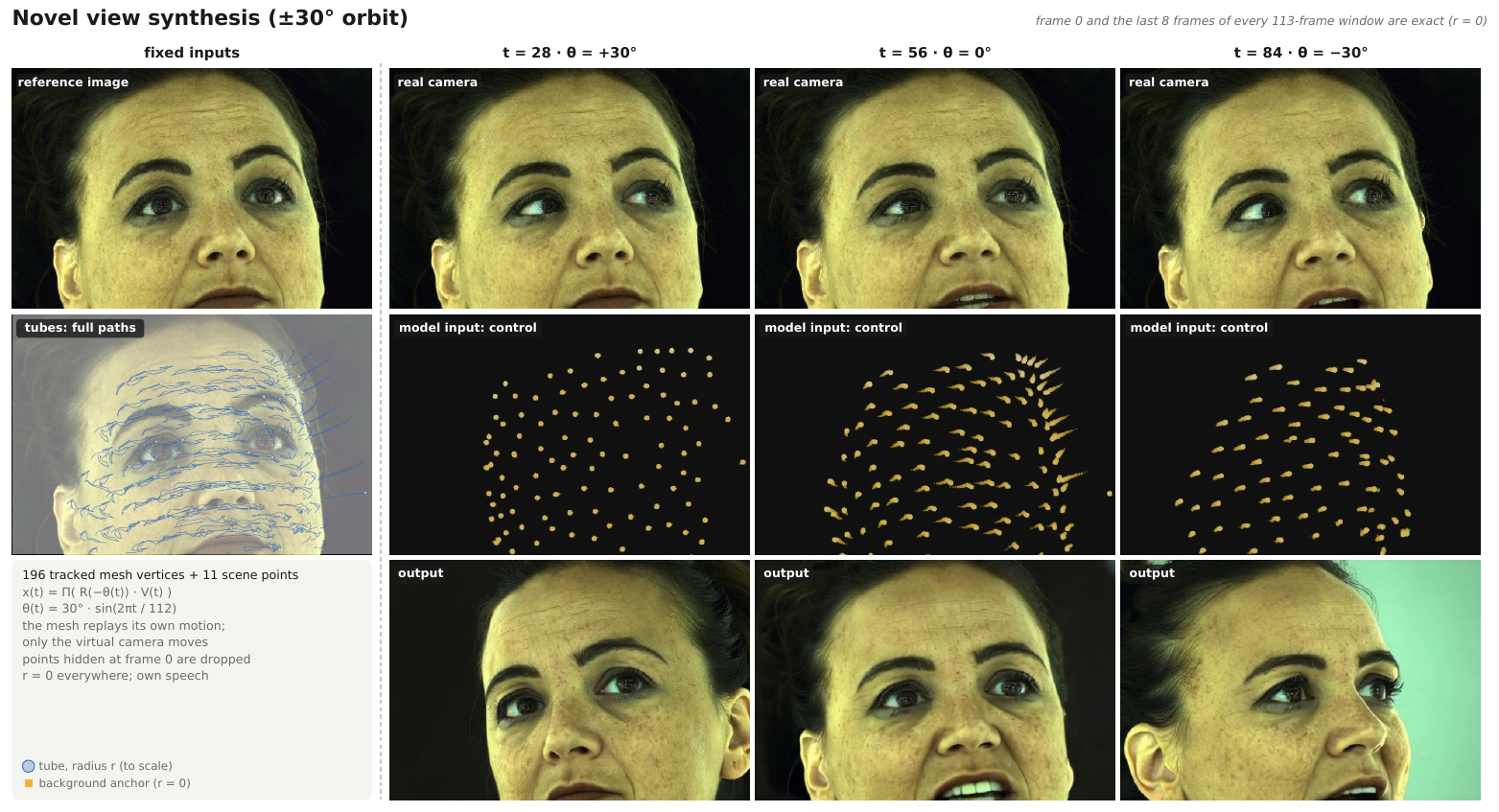}
    \caption{\textbf{Novel view synthesis} ($\pm 30^\circ$ orbit), laid out as in \cref{fig:app_reblock}. Top row: the real camera, whose view the reference image shows. The mesh replays its tracked motion while the virtual camera orbits.}
    \label{fig:app_multiview}
\end{figure*}

\begin{figure*}[t]
    \centering
    \includegraphics[width=\textwidth]{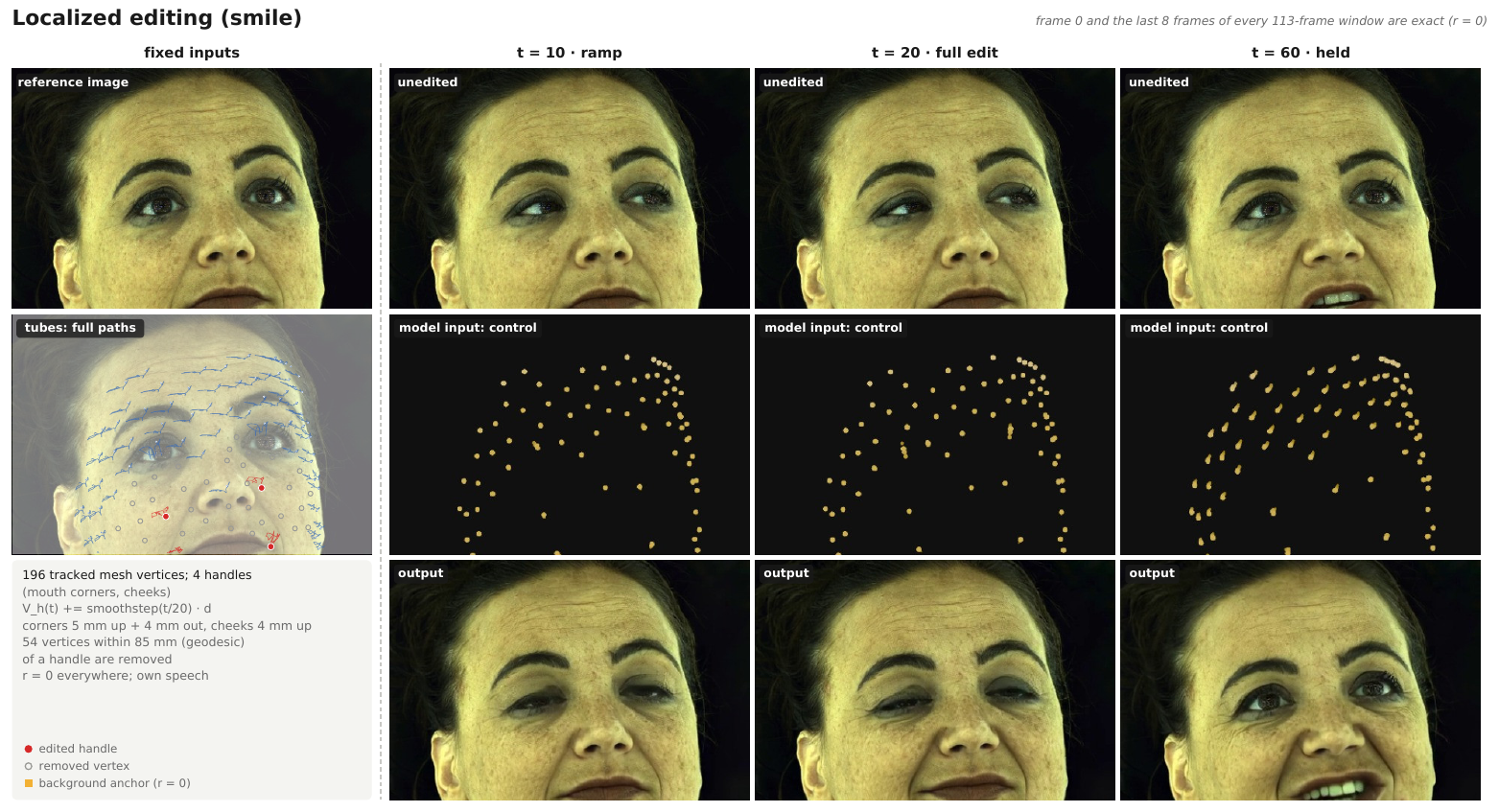}
    \caption{\textbf{Localized editing} (smile), laid out as in \cref{fig:app_reblock}. Top row: the unedited capture. The four handles (red) move, the vertices around them are removed (grey), and all other vertices replay the capture.}
    \label{fig:app_edit}
\end{figure*}

\begin{figure*}[t]
    \centering
    \includegraphics[width=\textwidth]{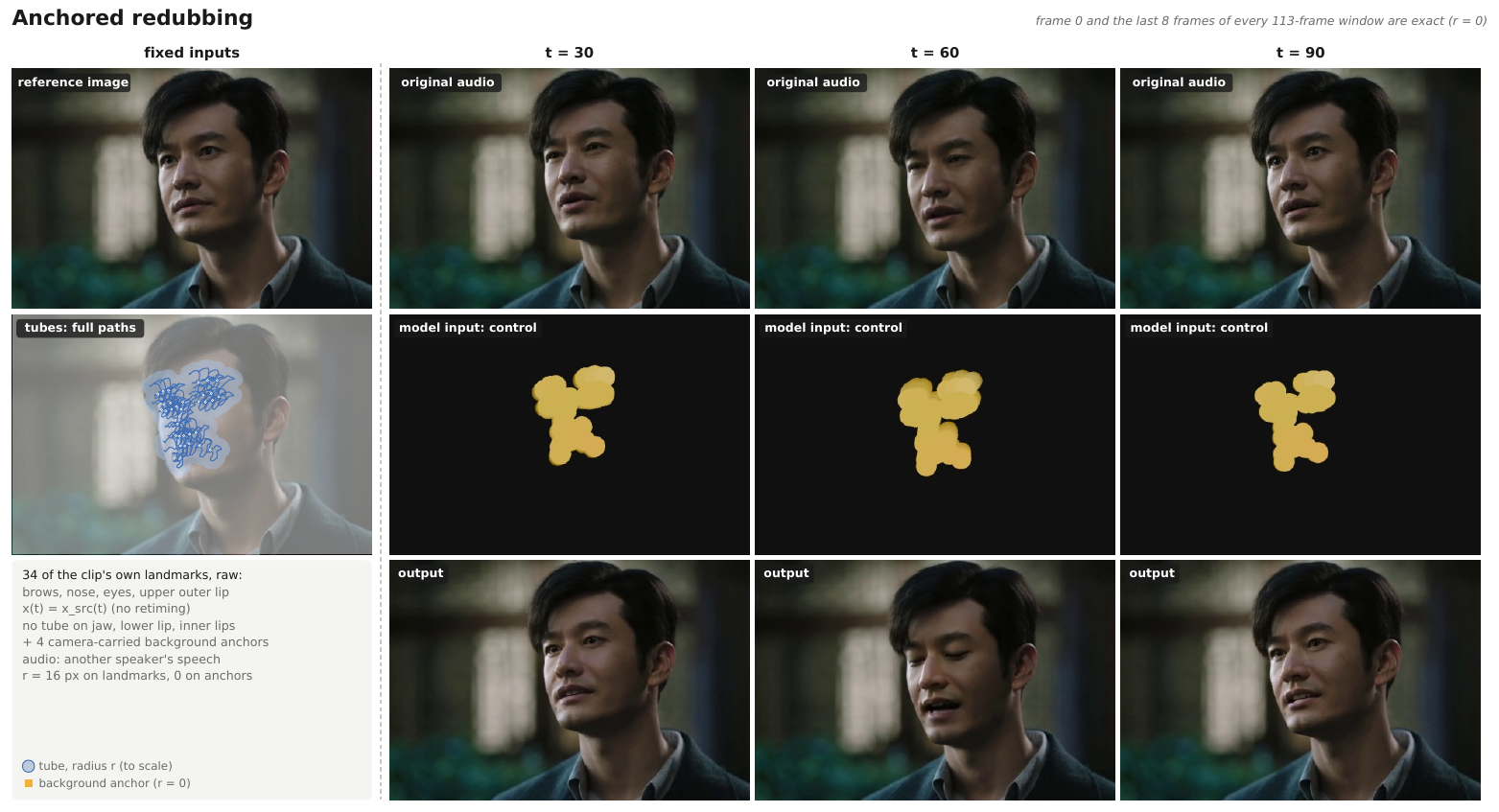}
    \caption{\textbf{Anchored redubbing}, laid out as in \cref{fig:app_reblock}. Top row: the original clip with its own speech. The upper-face landmarks replay the original performance with $r = 16$\,px, while the mouth follows the new speech.}
    \label{fig:app_redub}
\end{figure*}

\begin{figure*}[t]
    \centering
    \includegraphics[width=\textwidth]{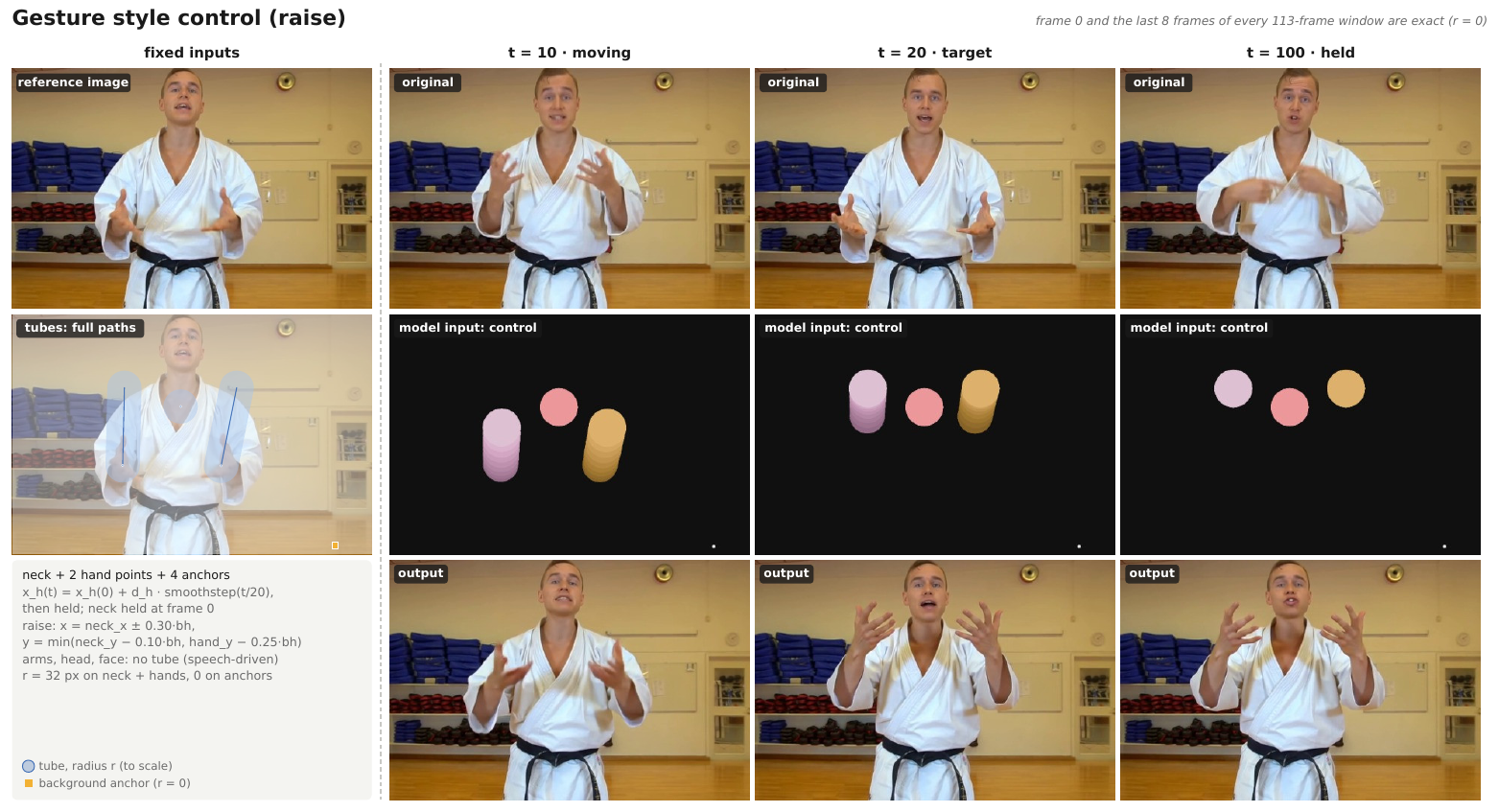}
    \caption{\textbf{Gesture style control} (raise), laid out as in \cref{fig:app_reblock}. Top row: the original clip. The hands move to the target within 20 frames and stay within $r = 32$\,px of it; the arms, head, and face follow the speech.}
    \label{fig:app_gesture}
\end{figure*}

\begin{figure*}[t]
    \centering
    \includegraphics[width=\textwidth]{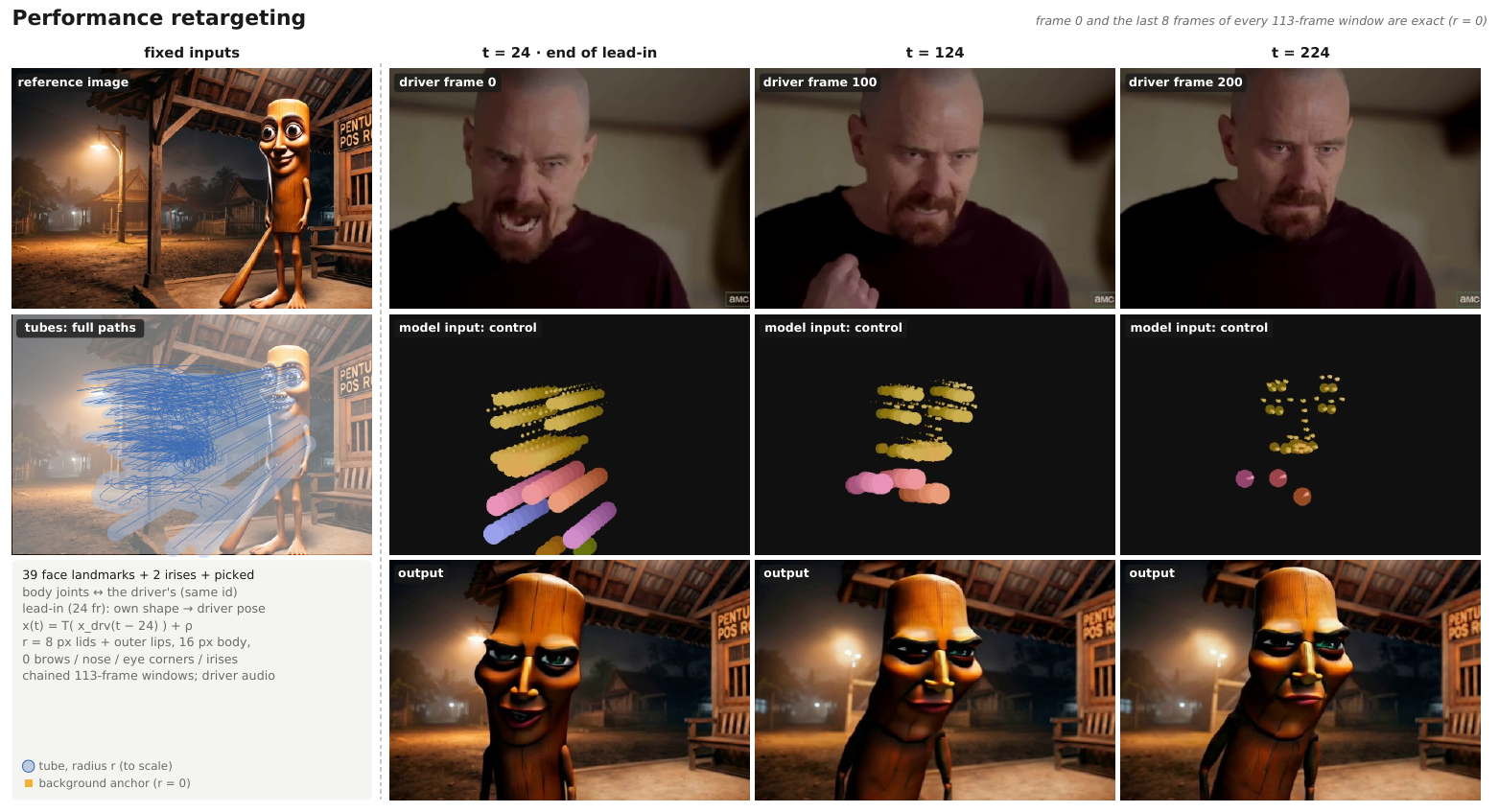}
    \caption{\textbf{Performance retargeting}, laid out as in \cref{fig:app_reblock}. Top row: the driver, mapped onto the canvas. The 24-frame lead-in brings the character's landmarks to the driver's first-frame pose; afterwards they replay the driver's displacements.}
    \label{fig:app_retarget}
\end{figure*}

All applications use our LTX-2.3 model without further training, with the sampling settings of \cref{tab:train_settings} and per-frame rescaling (\cref{appsec:guidance}).
Only the modality guidance weight $w_{m}$ differs between applications (\cref{tab:app_settings}).
Every control is a set of \ours{}s on 113-frame windows at 24\,fps.
As in training, the first and last frames of every window are exact ($r = 0$), and background anchors are always exact.
Longer videos are generated as a chain of windows, each starting from the last generated frame of the previous one.
\Cref{fig:app_reblock,fig:app_multiview,fig:app_edit,fig:app_redub,fig:app_gesture,fig:app_retarget} show one example per application: the fixed inputs, and at three time steps the frame the motion is taken from, the rendered control the model receives (\cref{appsec:appendix_colour}), and our output.

\begin{table}[t]
\centering
\small
\caption{Application settings. bg: background anchors. Frames: length of one video (113 = one window). $w_{m}$: modality guidance weight. Videos: final set on the \projectpage{}.}
\label{tab:app_settings}
\resizebox{\linewidth}{!}{%
\begin{tabular}{@{}lllcccc@{}}
\toprule
Application & Data & Controlled points & $r$ (px) & Frames & $w_{m}$ & Videos \\
\midrule
Scene re-blocking & SSB, 8 clips & 13--16 body joints, 4 bg & 8 & 225 & 1 & 24 \\
Novel view synthesis & Multiface, 6 captures & 196 mesh vertices, 11--12 scene points & 0 & 113 & 1 & 18 \\
Localized editing & Multiface, 6 captures & 142--181 mesh vertices, 4 bg & 0 & 113 & 1 & 42 \\
Anchored redubbing & OpenHumanVid, 9 clips & 34 face landmarks, 4 bg & 16 & 113 & 1 or 3 & 18 \\
Gesture style control & SSB, 8 clips & 1--2 hands (+ neck), 4 bg & 32 & 113 & 3 & 24 \\
Performance retargeting & 18 images, 7 drivers & up to 41 face points, body joints, 4 bg & 8 / 16 & driver & 1 & 126 \\
\bottomrule
\end{tabular}}
\end{table}

\paragraph{Scene re-blocking.}
We use 8 SSB clips (\cref{sec:bench}) with high lip sync and visible hands.
The \ours{}s follow the COCO body joints \cite{yang2023dwpose} visible in the first frame (13--16 per clip, without feet, face, and hands), tracked through the clip with CoTracker3 \cite{karaev2025cotracker3}, plus four background anchors near the frame corners.
A similarity $S$ defines the new framing: zoom in scales by 1.5 about the eye midpoint, and move left or right translates the neck to one or two thirds of the frame width.
The video chains two windows (\cref{fig:app_reblock}).
In the first, which is silent, every point glides linearly from its first-frame position $q$ to the new framing, $x(t) = (1 - t/112)\, q + (t/112)\, S(q)$, and the background anchors follow, which reads as a camera move.
In the second, the points replay the clip's own motion in the new framing, $x(112 + t) = S(x_{\mathrm{src}}(t))$, with the clip's own speech, while the anchors stay fixed.
For eyeline control, the head joints (nose, eyes, and ears) are attached to a FLAME head \cite{li2017flame} fitted to the first frame and turned to a yaw of $\pm 30^\circ$ during the glide, on top of the clip's own head motion.
In principle, re-blocking needs no radius, since the joints replay the clip's own motion.
In practice, the joint tracker is noisy, so all joints use a small radius of $r = 8$\,px to absorb this noise.

\paragraph{Novel view synthesis.}
We use six Multiface \cite{wuu2022multiface} captures, each with one sentence and one near-frontal camera, and resample the tracked mesh from 30 to 24\,fps.
The reference image is the first frame of that camera.
We select 196 face and neck vertices visible in the first frame by farthest-point sampling, and add up to 8 shoulder and 4 background points, lifted to 3D with Depth Anything V2 \cite{yang2024depthanythingv2} aligned to the mesh depth and kept static.
A virtual camera rotates about the head's vertical axis through the face centroid, with yaw $\theta(t) = A \sin(2\pi t / 112)$ for $A \in \{15^\circ, 30^\circ\}$, or $\theta(t) = 360^\circ\, t / 112$ for a full turn, for which we add 48 vertices on the sides and back of the head.
The mesh replays its own tracked motion, and each point is projected into the virtual camera and hidden when it faces away, is occluded by the mesh, or leaves the frame (\cref{fig:app_multiview}).
All \ours{}s are exact ($r = 0$), and the audio is the capture's own speech.
Regions without \ours{}s, such as the background behind the head, are synthesized by the model.

\paragraph{Localized editing.}
We use the same captures and the same 196 mesh vertices, plus four background anchors.
An edit displaces 2--4 handle vertices in head-local coordinates with a smoothstep over the first 20 frames, and holds the offset afterwards (\cref{fig:app_edit}).
The seven edits lower or raise the upper eyelids (by 0.75 or 0.5 of the eyelid gap), raise one brow by 10\,mm, lower both brows by 6\,mm and move them 3\,mm inward, smile (mouth corners 5\,mm up and 4\,mm out, cheeks 4\,mm up), and widen or narrow the mouth by moving its corners 5\,mm.
We remove every vertex within a geodesic distance of 85\,mm of a handle (15--54 vertices), since with these neighbours in place the model ignores a moved handle.
A displaced handle can sink below the mesh surface and appear occluded, so handles keep the visibility of their unedited vertex.
Every remaining vertex replays its tracked motion with $r = 0$, so the rest of the performance is unchanged, and the capture's speech drives the regions left without \ours{}s.

\paragraph{Anchored redubbing.}
We select 9 single-speaker close-ups from OpenHumanVid \cite{li2025openhumanvid} by speech activity, SyncNet confidence \cite{chung2016syncnet}, and aesthetic score, and dub each with the speech of a different speaker taken from SSB.
The \ours{}s replay 34 of the clip's own facial landmarks \cite{yang2023dwpose}, unsmoothed and not retimed: brows, nose, eyes, and the upper outer lip (\cref{fig:app_redub}).
The jaw and the lower and inner lips have no \ours{}s, so the mouth is free to follow the new speech.
All landmarks use $r = 16$\,px, within which the upper face and head can also move with the new speech.
Four background anchors follow the original camera motion, estimated by a similarity fit to the optical flow of the background.

\paragraph{Gesture style control.}
We use 8 SSB clips in which the hands and neck are visible in the first frame, with the clip's own speech.
The \ours{}s move one point per visible hand, placed at the centroid of that hand's keypoints, and hold four background anchors; in \cref{fig:application}C and \cref{fig:app_gesture}, they also hold the neck at its first-frame position.
Each hand point moves to a target with a smoothstep over the first 20 frames and stays there (\cref{fig:app_gesture}).
Targets are set relative to the neck in units of the person's bounding-box height $h$: \emph{raise} moves the hand $0.3h$ outward from the neck and at least $0.1h$ above it, \emph{out} moves it $0.35h$ outward and $0.1h$ up, and \emph{in} brings it to the body's midline, $0.3h$ below the neck.
The hands and neck use $r = 32$\,px, and the arms, head, and face have no \ours{}s, so they follow the speech.

\paragraph{Performance retargeting.}
We drive 18 character images (10 cartoon and 8 human) with 7 film clips.
On the driver, we detect 39 facial landmarks per frame \cite{yang2023dwpose} (brows, nose, eyes, and outer lips) and both irises \cite{lugaresi2019mediapipe}, unsmoothed.
On the character, we detect the same landmarks, place them by hand where the detector fails on stylized faces, and select the visible body joints (shoulders, neck, and optionally elbows and hips).
The reference image is never warped.
Instead, as in scene re-blocking, the first 24 frames form a silent lead-in, in which the character's own landmarks move to the driver's first-frame head position, scale, and rotation, estimated by a weak-perspective fit, and the model reposes the character (\cref{fig:app_retarget}).
For the 8 human characters, we instead fit a face mesh \cite{lugaresi2019mediapipe} to the character and place its 3D landmarks in the driver's first-frame head pose.
Body joints are lifted to 3D with Video Depth Anything \cite{chen2025videodepthanything} and move rigidly with the head during the lead-in.
Afterwards, each point replays the driver's screen-space displacement, $x(24 + t) = T(x_{\mathrm{drv}}(t)) + \rho$, where $T$ is a fixed scale mapping the driver frame onto the canvas and $\rho$ is a per-point offset that keeps the trajectory continuous at the end of the lead-in.
For the 10 non-human characters, we draw only the top and the tip of the nose, since the other nose landmarks rarely fit a non-human nose.
For these characters, we also split each driver frame into a head similarity transform, fitted on the nose and eye corners, and a residual expression displacement, and apply both to the character's own landmarks with the displacement scaled to its face size, which preserves its face proportions when the driver moves toward the camera.
The iris is placed in the character's eye at the driver's iris position, expressed in mean-value coordinates of the eye outline.
For human characters, displacements are measured from the driver's median pose.
The eyelids and outer lips use $r = 8$\,px, so that differences in face geometry are absorbed while the eyes still close and the lips follow the speech; the body joints use $r = 16$\,px; and the brows, nose, eye corners, and irises are exact.
Four background anchors follow the driver's camera motion, and the audio is the driver's speech after one second of silence.
GWTT \cite{namekata2026gwtt} receives face, iris, joints, and background trajectories with the same lead-in, but no radius.
Wan-Animate \cite{cheng2025WanAnimateUnified} and Wan-S2V (with pose) \cite{gao2025wans2v} receive the driver's whole-body skeleton in the driver's framing, preceded by the same one-second lead-in mapped onto the character by a 2D face similarity; Wan-Animate additionally receives the driver's face crops.

\paragraph{Non-speech examples.}
The preliminary study of \cref{fig:beyond_speech} uses the same LTX-2.3 model as our evaluation, without further training.
It covers five examples, whose reference images were collected online, and uses silent audio and the fixed text prompt of \cref{appsec:implementation_details}.
Each example is driven by a single \ours{} whose trajectory is a straight line traversed at constant velocity.
We generate it once with $r = 0$ and once with $r = 64$\,px, the largest radius seen in training (\cref{appsec:residual_distribution}).

\clearpage%

\end{document}